\RequirePackage{fix-cm}
\documentclass[10pt,letterpaper]{arxiv_preprint}
\ifdefined\pdfsuppressptexinfo
\fi
\usepackage{arxiv_compat}
\usepackage{arxiv_floats10}

\usepackage{array}
\usepackage{colortbl}
\usepackage{pifont}
\usepackage{tabularx}

\providecommand{\SRSI}{Spatial-RSI\xspace}

\usepackage{etoc}
\newif\ifsupptoc \supptocfalse
\newcommand{\supptocstart}{\global\supptoctrue}
\makeatletter
\newcommand{\suppfloatstop}{\setlength{\@fptop}{0pt}\setlength{\@fpsep}{16pt}}
\makeatother

\providecommand{\tbna}{--}
\providecommand{\tbbest}[1]{\textbf{#1}}
\providecommand{\tbsecond}[1]{\underline{#1}}
\providecommand{\tbind}{\textsuperscript{\textdagger}}
\providecommand{\tbrep}{\textsuperscript{\S}}
\providecommand{\tbcite}[1]{\cite{#1}}
\providecommand{\tbblock}[2]{\multicolumn{#1}{@{}l@{}}{\cellcolor{TbGroupBg}\textit{#2}}}
\providecommand{\tbcat}[2]{\multicolumn{#1}{@{}l@{}}{\cellcolor{TbGroupBg}\textbf{\textit{#2}}}}
\providecommand{\tboursname}{\textbf{\textsc{\SRSI}}}
\providecommand{\tbyes}{\ding{51}}
\providecommand{\tbno}{\ding{55}}

\usepackage{arxiv_mint}

\title{Spatial-RSI: Recursive Harness Evolution\texorpdfstring{\\}{ }for Agentic Spatial Reasoning}

\author[1,*]{Yi Ge}
\author[1,*]{Junru Lin}
\author[2]{Yinyi Luo}
\author[1]{Xirui Li}
\author[3]{Zhaolong Su}
\author[1]{Jia-Bin Huang}
\author[1]{Heng Huang}
\newcommand{\affiliationformat}[2][]{{\fontsize{9.35pt}{11.5pt}\selectfont $^{#1}$#2}}
\affiliation[1]{University of Maryland, College Park}
\affiliation[2]{Carnegie Mellon University}
\affiliation[3]{Cornell University}

\newcommand{\authorcontacts}{\href{mailto:yige@umd.edu}{\texttt{yige@umd.edu}},\,
  \href{mailto:junru@umd.edu}{\texttt{junru@umd.edu}}}
\newcommand{\projectaddress}{\href{https://spatial-rsi.github.io}{\nolinkurl{https://spatial-rsi.github.io}}}
\newcommand{\codeaddress}{\href{https://github.com/EllenYiGe/Spatial-RSI}{\nolinkurl{https://github.com/EllenYiGe/Spatial-RSI}}}
\newcommand{\inlinecontacts}{\begingroup
  \fmsffamily\fontsize{8.9pt}{11.45pt}\selectfont\color{MintInk}\setlength{\parskip}{0pt}
  \noindent\makebox[65.6bp][l]{\textbf{Code:}}\codeaddress\par
  \noindent\makebox[65.6bp][l]{\textbf{Project Page:}}\projectaddress\par
  \noindent\makebox[65.6bp][l]{\textbf{Author E-mails:}}\authorcontacts\par
  \endgroup}

\newcommand{\universityrow}{\noindent\hbox to \linewidth{\rule[-11.875bp]{0pt}{23.75bp}\makebox[161bp][c]{\arxivlogo{\includegraphics[height=13.9bp]{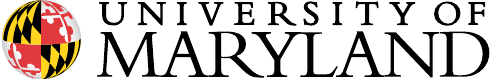}}}\hfil
   \raisebox{0.25bp}{\arxivlogo{\includegraphics[width=127bp]{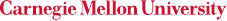}}}\hfil
   \makebox[161bp][c]{\arxivlogo{\includegraphics[height=19.85bp]{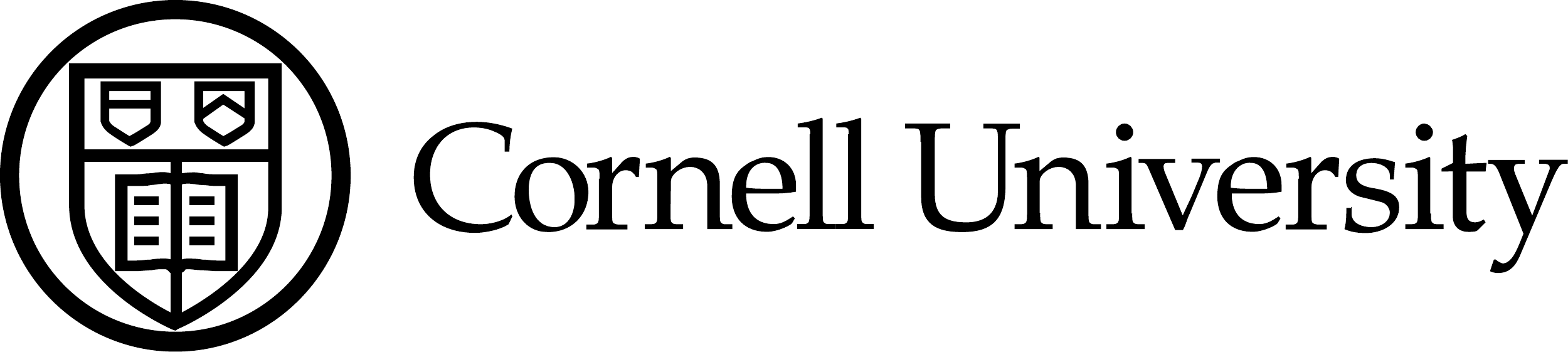}}}}}

\begin{document}
\setlength{\parskip}{0pt}
\setlength{\parindent}{0pt}
\begin{mintfront}
  \maketitle
  \begin{abstract}
Humans reason about space by abstracting a scene into a mental model, forming conjectures within it, and building on what has worked before.
Existing spatial agents, by contrast, answer each question with a pre-composed workflow over a set of perception tools.
These tools cover many capabilities, from grounding objects to recovering depth and motion. Which of them a given question needs is hard to tell, so a designer fixes the choice by hand.
Once the workflow runs, nothing checks whether a step was right, and the experience it carries across remains unchecked. Recursive self-improvement could address these gaps.
In spatial reasoning, however, an agent that rewrites itself has no ground truth to tell improvement from drift.
We present Spatial-RSI, a spatial harness that evolves itself while the underlying model stays fixed.
Like human reasoning, this harness rests on three ideas: abstraction, conjecture, and recursion.
Through abstraction, Spatial-RSI maps each query to a spatial problem it can test.
Through conjecture, the harness treats every change to its workflow as a hypothesis and keeps the change after a test confirms it.
Our simulator, SimSpace, supplies these tests by building simple scenes that pose the spatial problem and computing their answers from geometry.
Through recursion, experience accumulates as tested structure that later revisions build on. Across nine spatial reasoning benchmarks spanning four domains, Spatial-RSI consistently improves the Gemma-4-31B backbone by 16.4 points on average, outperforms the strongest spatial agent by 5.1 points, and generalizes across backbones of different scales. Our further analysis of SimSpace and the self-evolving process shows that geometric feedback provides a solid foundation for harness self-improvement in agentic spatial reasoning.
\end{abstract}

\end{mintfront}
\begingroup
\renewcommand{\thefootnote}{\fnsymbol{footnote}}\footnotetext[1]{\,Equal contribution.}\endgroup
\vspace{10pt}
\noindent\begin{minipage}{\textwidth}
  \arxivfloatsizes\normalsize
  \captionsetup{type=figure}
  \centering
  \includegraphics[width=\linewidth]{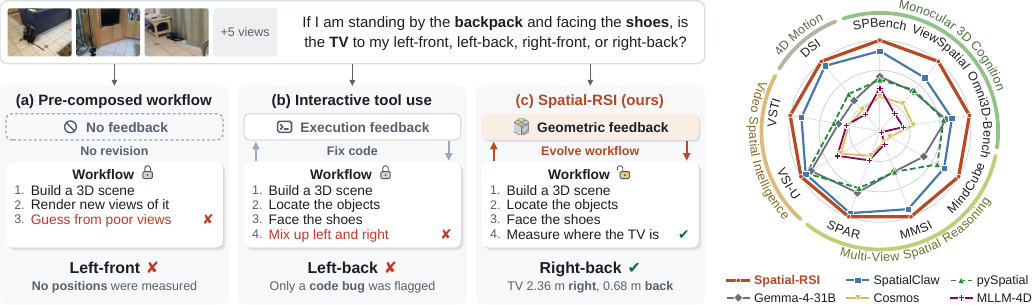}
  \vspace{-1pt}
  \caption{\textbf{Geometric feedback corrects a spatial agent's workflow.}
        \emph{Left:} Three agents answer one question.
        (a) A pre-composed workflow (e.g., pySpatial~\citep{luo2026pySpatial}) receives no feedback and guesses without measuring positions.
        (b) Interactive tool use (e.g., SpatialClaw~\citep{cho2026spatialclaw}) receives execution feedback, which flags a bug but misses the left-right mix-up.
        (c) Spatial-RSI receives geometric feedback on simulated scenes. It exposes the mix-up, and the revised workflow answers correctly.
        \emph{Right:} Spatial-RSI scores highest on nine benchmarks.}
  \label{fig:teaser}
\end{minipage}

\vfill
\mintbody
\section{Introduction}
\label{sec:intro}

A person walking into a living room can tell at a glance whether the piano stands left or right of the fireplace.
Behind this glance lies a \emph{small-scale model} of the room in the mind, as Craik proposed~\citep{craik1943nature,johnsonlaird1983mental}.
Studies of behavior and of the hippocampus call it a \emph{cognitive map}~\citep{tolman1948cognitive,okeefe1978hippocampus}.
First, the mind keeps where a few objects stand relative to a viewpoint and stays agnostic to their category and texture~\citep{tversky2003structures}.
Then, the person moves objects or the viewpoint in mind to foresee the result before acting~\citep{shepard1971mental,hegarty2004mechanical}.
If the piano and the fireplace traded places, the answer would reverse.
Further, the person refines this \emph{map} while exploring new scenes~\citep{piaget1952origins,bartlett1932remembering}.
Spatial reasoning refers to this ability to judge distances, directions, and motion from what one sees~\citep{yang2025thinking,yin2025mindcube,yang2025mmsi}.
Can a machine reason about space in this way and improve with experience?

Spatial agents bring part of this ability to machines.
For example, to answer the piano question above, an agent calls perception tools, such as segmentation and 3D reconstruction, to locate the two objects and then computes their relation.
The agent follows a \emph{workflow}, a written procedure that specifies which tools to call and how to turn their outputs into an answer.
The tools and the workflow together form the agent's \emph{harness}~\citep{xu2026harness2,xia2026rrsiregularizedrecursiveselfimprovement,zheng2026dreamrsi,wei2026harnessrsi}.
Spatial agents build such harnesses for versatile spatial queries ~\citep{marsili2025visual,luo2026pySpatial,chen2026spacetools,zhang2026think3d,chen2026seekandviewreasoningmultiviewspatial,mmsi_gca,cho2026spatialclaw,gong2026sagent2,wu2026retac}, and these tools boost their reasoning ability~\citep{luo2026pySpatial,cho2026spatialclaw}. In practice, a spatial workflow composes heterogeneous steps,
so when errors occur, it is hard to distinguish where they came from.
Further, many agents follow a pre-composed workflow, which is hard to change according to different queries (\cref{fig:teaser}a).
Other agents mainly use execution feedback that can only tackle errors or bugs at intermediate steps of their workflow (\cref{fig:teaser}b).
To improve and evolve over time, some agents consolidate and learn from past experience.
They store tools, procedures, and skills from past executions~\citep{wu2025tvp,li2026skill3d,yu2026evospatialexperiencedrivenskilltool,zhou2026spatialbrainspatialintelligencegrowing,li2026himeco}, and they revise their harness through recursive self-improvement (RSI), with later revisions building on earlier ones~\citep{xia2026rrsiregularizedrecursiveselfimprovement,zhang2026dgm,xu2026harness2,zheng2026dreamrsi,wei2026harnessrsi,xu2026videoharnessrsirecursiveharnessselfimprovement,luo2026video}.
However, reliably evaluating a revised spatial workflow remains both challenging and costly~\citep{sun2026reasoningfailurescomposablevideo,luo2026video,zheng2026dreamrsi}. Moreover, although these agents learn from execution, therefore knowing how to fix errors and memorize certain skills, whether their harnesses also learn the underlying geometric information remains open.
Taken together, these observations motivate a key question:
\textbf{\emph{How can a spatial agent improve its harness recursively with prompt, efficient, and reliable feedback that is grounded in geometry?}}

Recall how a person imagines a change on the \emph{small-scale model} in mind and infers its outcome from the geometry.
A spatial agent requires the same ability to check a workflow against the geometry of a scene. We define this missing signal as \emph{geometric feedback}, a comparison between the outputs of a workflow and the results that known geometry determines.
With geometric feedback, an agent can evaluate a revised workflow before adopting it.

\begin{figure*}[t]
  \centering
  \includegraphics[width=\textwidth]{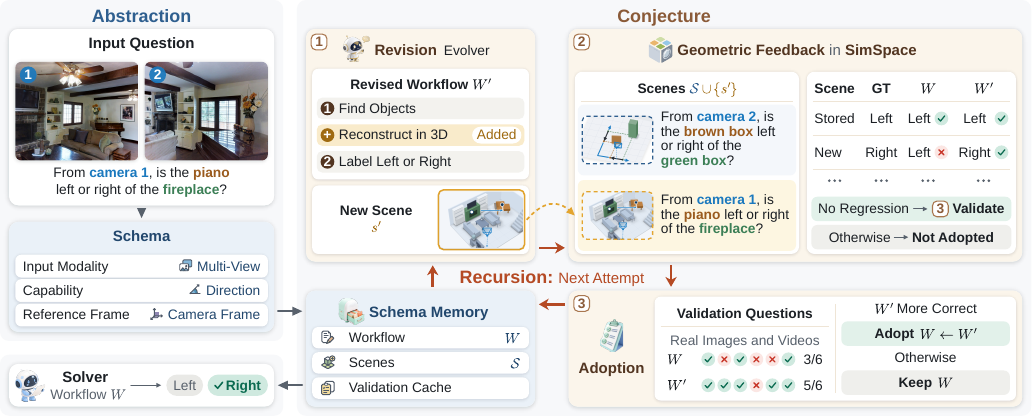}
  \vspace{-5pt}
  \caption{\textbf{Overview of \SRSI.}
  \emph{Left:} Abstraction assigns the input question a spatial schema, and the solver answers it by following the workflow $W$ in the memory of that schema.
  \emph{Right:} (1) The evolver writes a revised workflow $W'$ and requests a new scene $s'$.
  (2) The harness runs $W'$ on scenes from $\mathcal S \cup \{s'\}$ and compares its answers with the answers that SimSpace computes (GT).
  (3) A revision without regression is validated on labeled questions about real images and videos.
  Recursion starts the next attempt from the updated memory.
  In this example, adopting $W'$ changes the solver's answer from Left to Right.}
  \label{fig:harness}
  \label{fig:overview}
\end{figure*}

  Building on these insights, we present \textbf{Spatial-RSI}, a spatial harness that improves itself through geometric feedback
  (\cref{fig:overview}).
  In order to evolve the harness and obtain a reliable evaluation of each revision, Spatial-RSI pairs a \emph{solver}, which answers a query
  by following a workflow over spatial tools, with an \emph{evolver}, a model that rewrites the workflow, and grounds this evaluation in
  \textbf{SimSpace}, an abstract and operable mapping of real scenes.
  Through \textbf{\emph{(1)~abstraction}}, we map different queries to corresponding \emph{spatial schemas} according to their modality,
  capability, and reference frame, and construct the corresponding scene space in SimSpace, which stays agnostic to details such as color,
  texture, and object category and captures the core spatial capability of each schema.
  Because this scene space is abstract, we can keep editing it, for example by scaling a room, mirroring it, or exchanging two objects, and
  each edit probes a different capability that a workflow needs.
  Building on this, \textbf{\emph{(2)~conjecture}} lets the evolver propose a revised workflow, and SimSpace evaluates it, so its geometric
  feedback informs whether we adopt the revision.
  As a further complement, we construct a validation pool that shares the capability mapping, adds the empirical validation that a
  revision needs, and makes the harness more robust in visual perception and spatial reasoning.
  Finally, through \textbf{\emph{(3)~recursion}}, Spatial-RSI further enhances its early experience.
  We keep the updated workflows and their SimSpace scenes in memory, where later revisions reuse and replay them according to the knowledge
  gathered during harness evolution. Together, SimSpace guides the evolution of the harness by providing geometric feedback, and the experience in memory keeps growing as the
  agent evolves.

\begin{figure*}[t]
  \centering
  \input{figures/latex_panels/simspace}
  \caption{\textbf{SimSpace builds simple spatial scenes to evaluate an agent's workflow.}
    (a) Example scenes for a query of a room based on the input video. Each pairs a question with the poses and sizes of its objects and cameras, from which SimSpace computes the answer (GT).
    (b) Distribution of SimSpace's scenes.}
  \label{fig:simspace}
\end{figure*}

We evaluate Spatial-RSI on nine benchmarks spanning monocular 3D cognition, multi-view spatial reasoning, video spatial intelligence, and 4D motion. With Gemma-4-31B, Spatial-RSI raises the average score from 51.0 to 67.4 and outperforms the strongest prior spatial agent, SpatialClaw, by 5.1 points. Ablation studies further show that SimSpace contributes most to our performance.

Our contributions are as follows:
\begin{itemize}
    \item
    We present \textbf{Spatial-RSI}, a harness that evolves recursively for agentic spatial reasoning through prompt and efficient geometric feedback.
    \item
    We introduce \textbf{SimSpace}, a simulator mapping real-world scenes into abstract ones reflecting versatile spatial capabilities. SimSpace is operable and editable, so it can pose versatile spatial situations, and it provides a general foundation for harness evolution in spatial reasoning.
    \item
    Across nine benchmarks in four domains, Spatial-RSI reaches the highest score among spatial agents. Further experiments assess generalization across backbones and scales, the contribution of SimSpace, cost efficiency, and workflow revision behavior during self-improvement.
\end{itemize}

\section{Related Work}
\label{sec:related_work}

\paragraph{Agentic Spatial Reasoning.}
Spatial agents use reconstruction, viewpoint exploration, and geometric tools to measure scenes and reason in explicit reference frames~\citep{marsili2025visual,luo2026pySpatial,chen2026spacetools,zhang2026think3d,chen2026seekandviewreasoningmultiviewspatial,mmsi_gca,sun2026reasoningfailurescomposablevideo}.
Interactive agents go a step further: they inspect intermediate results and use execution feedback to plan or revise subsequent steps~\citep{cho2026spatialclaw,gong2026sagent2,wu2026retac}.
Beyond individual queries, recent methods extract reusable tools, procedures, and reasoning experience from past executions~\citep{wu2025tvp,li2026skill3d,yu2026evospatialexperiencedrivenskilltool,zhou2026spatialbrainspatialintelligencegrowing,li2026himeco}.
These approaches improve how agents use spatial evidence. In contrast, Spatial-RSI evaluates harness revisions on simple scenes with known geometry.
To this end, SimSpace abstracts the spatial structure of a question into manipulable scenes that provide geometric feedback for harness improvement.

\paragraph{Recursive Harness Evolution.}
An agent's harness comprises its instructions, tools, and execution logic.  Several recent methods pursue recursive self-improvement by revising the agent’s harness while keeping model parameters fixed~\citep{xia2026rrsiregularizedrecursiveselfimprovement,zhang2026dgm,xu2026harness2,zheng2026dreamrsi,wei2026harnessrsi}.
To assess a revision, these methods rely on executable tests, comparisons of alternative executions, or replays of previous searches~\citep{zhang2026dgm,xu2026harness2,zheng2026dreamrsi,shawn2026pace,tang2026adahvla,hu2026embodiedturing}.
Harness$^2$~\citep{xu2026harness2}, for example, compares alternative executions and retains lessons from them for later harness edits.
In the visual domain, video agents apply harness evolution to selecting and processing visual evidence~\citep{xu2026videoharnessrsirecursiveharnessselfimprovement,luo2026video}. However, feedback on visual tasks may not reveal whether an agent misperceives the scene or reasons incorrectly about its geometry.

\section{Spatial-RSI}
\label{sec:method}

Spatial-RSI evolves a spatial agent's harness through geometric feedback from SimSpace.
An incoming query identifies the spatial relation to examine. To evaluate how a workflow handles this relation, SimSpace creates manipulable scenes with known geometry and computes their reference answers.
We organize this process into \emph{abstraction}, \emph{conjecture}, and \emph{recursion} (\cref{fig:harness}): represent the problem (\cref{sec:schemas}), evaluate a workflow revision (\cref{sec:simspace}), and retain experience for subsequent revisions (\cref{sec:stream}).

\paragraph{Problem Setup.}
Given a visual query $q$ comprising images or video and a question, a VLM \emph{solver} $\Psi$ follows workflow $W$ using spatial tools $\mathcal T$ and returns the answer $\hat y_W(q)=\Psi(q;W,\mathcal T)$.
The workflow specifies which tools to call and how to interpret their outputs, including coordinate and unit conventions.
An \emph{evolver} $\Phi$ revises these instructions while we keep the model parameters and tools fixed.
Our harness evaluates each revision in SimSpace and on labeled validation queries to decide whether to adopt it.

\subsection{Representing Spatial Problems in SimSpace}
\label{sec:schemas}

Consider the query in \cref{fig:harness}: \emph{from camera 1, is the piano left or right of the fireplace?}
The answer depends on the objects' positions in the camera's frame. Two boxes at the same positions would give the same answer.
Abstraction captures this spatial problem so that SimSpace can evaluate the workflow on a simpler scene.

\paragraph{Spatial Schemas.}
A \emph{spatial schema} $\sigma$ records the input modality, requested capability, and reference frame, which defines directions relative to a camera, an object, or the cardinal directions.
The spatial reasoning query has the schema (multiple views, direction and relative position, camera frame).
Queries with this schema share a workflow across different objects and layouts.
We assign schemas from the query text, options, and input format, using rules and a text classifier over 23 capabilities (\cref{sec:appendix_schemas}, \cref{tab:capabilities}).

\paragraph{Scenes and Tools.}
While a schema specifies what to compute, a \emph{scene} $s=(\mathbf{x},u)$ supplies the geometry and the question.
Here, $\mathbf{x}$ holds object and camera positions, sizes, and poses; $u$ specifies the question, object roles, reference frame, and measurement conventions.
SimSpace computes the reference answer $y(s)$ from these two parts.

The solver writes programs that call tools to estimate geometry: for example, \texttt{segment} returns object masks, and \texttt{reconstruct} recovers 3D points and camera poses (\cref{tab:operators}).
In SimSpace, it receives rendered views and the question, while the same tool interfaces return outputs from the known scene state.
We denote the solver's answer by $\hat y_W(s)$. This shared interface lets SimSpace evaluate the workflow's interpretation of geometry.
Workflows can also include example programs from correct validation runs.

\subsection{Revising Workflows with Geometric Feedback}
\label{sec:simspace}
\label{sec:tests}

A workflow revision is a \emph{conjecture} about how to solve a spatial problem better.
We first evaluate its reasoning in SimSpace, then examine perception and computation together on real inputs.

\paragraph{Workflow Revision.}
For schema $\sigma$, $W_\sigma^{(k)}$ denotes the current workflow at attempt $k$, and $W_\sigma^{\mathrm{def}}$ the default, a handwritten template that serves as a fixed comparison reference.
The current workflow can be the default or an adopted revision; $k$ counts attempts, including those that keep it.
We omit $\sigma$ below for a single schema.
The evolver $\Phi$ proposes $W'$ by editing the current instructions, for example adding a step or changing a coordinate convention (\cref{fig:revision}).
Correct validation runs of $W^{\mathrm{def}}$ provide examples; its errors on scenes identify computations to revisit.
The evolver can also request a scene $s'$ for the revised step, specifying the question, transformations, and measurement conventions, such as distance from an object's center or nearest point.
SimSpace builds $s'$ and computes answers where these conventions determine them.

\paragraph{Geometric Feedback.}
\label{sec:geometric_feedback}
To examine how a workflow handles changes to a spatial problem, SimSpace varies geometry and object roles.
For the piano query, swapping the object roles in $u$ while fixing $\mathbf{x}$ reverses the answer; uniformly scaling $\mathbf{x}$ instead preserves it.
A workflow that keeps the same direction after the exchange therefore answers one scene incorrectly.
These variations examine whether the workflow follows the requested relation (\cref{fig:simspace,tab:checks}).
The harness evaluates $W'$ on selected scenes from the retained collection $\mathcal S^{(k)}$, the proposed scene, and their transformed versions.

For a completed evaluation, loss $\ell(W;s)\in\{0,1\}$ is zero when $\hat y_W(s)$ is valid and matches $y(s)$ under the scene's answer rule and numerical tolerance, and one otherwise.
Among the scenes evaluated in this attempt, $\mathcal S_+^{(k)}$ contains those with a recorded pass by $W^{\mathrm{def}}$ or $W^{(k)}$.
To preserve this demonstrated performance, we require
\begin{equation}
  \ell(W';s)=0,\qquad \forall s\in\mathcal S_+^{(k)}.
  \label{eq:pass}
\end{equation}
Other scenes also inform revisions. When an adopted workflow answers them correctly, we can include them in subsequent checks.
Geometric feedback thus informs revision, while \cref{eq:pass} checks whether the candidate retains previously successful behavior.

\paragraph{Empirical Validation and Adoption.}
\label{sec:acceptance}
To evaluate how the workflow handles estimated geometry, we use labeled validation queries $\mathcal V$ from the same benchmark or datasets with compatible question templates, held apart from evaluation queries.
We compute net wins $\Delta(W_a,W_b)=\sum_{q\in\mathcal V_{ab}}d_q(W_a,W_b)$ over queries $\mathcal V_{ab}\subset\mathcal V$ with shared, valid results.
Using the benchmark's scorer and our comparison tolerance, we set $d_q$ to $+1$, $0$, or $-1$ when $W_a$ scores higher, ties, or scores lower.
With $m$ the number of net wins that we require, we adopt a procedure revision when
\begin{equation}
  \begin{aligned}
    \ell(W';s)&=0,\quad \forall s\in\mathcal S_+^{(k)},\\
    \Delta(W',W^{\mathrm{def}})&\ge m,\qquad
    \Delta(W',W^{(k)})\ge0.
  \end{aligned}
  \label{eq:accept}
\end{equation}
The default provides a common reference with cached validation runs; comparison with the current workflow checks whether the candidate retains earlier gains.

\subsection{Recursive Evolution of Workflows and Scenes}
\label{sec:stream}
\providecolor{TbGroupBg}{HTML}{EDEDE8}
\providecolor{TbAvgBg}{HTML}{EDF0F6}
\providecolor{TbMonoBg}{HTML}{DDEBD3}
\providecolor{TbMultiBg}{HTML}{EAEDCB}
\providecolor{TbVideoBg}{HTML}{F5EDCC}
\providecolor{TbFourDBg}{HTML}{E3E4DE}

\definecolor{TbAvgSep}{HTML}{B8BDB4}
\definecolor{TbSep0}{HTML}{727870}
\definecolor{TbSep1}{HTML}{727870}
\definecolor{TbSep2}{HTML}{727870}
\definecolor{TbSep3}{HTML}{727870}

\begin{table*}[t]
\arxivtablefont
\centering
\caption{\textbf{Main results on nine spatial reasoning benchmarks.}
Domain Avg. averages the benchmarks in each domain; final Avg. averages all benchmarks.
\SRSI reports mean $\pm$ std.\ over three runs.
\tbind{}: In-domain training.
\textbf{Bold} and \underline{underlined} scores denote the best and second best within each group.
All spatial agents use Gemma-4-31B as backbone.}
\label{tab:main_benchmarks}
\begingroup
\footnotesize
\setlength{\tabcolsep}{2.8pt}
\renewcommand{\arraystretch}{1.06}
\colorlet{TbMonoAvg}{TbMonoBg!38}
\colorlet{TbMultiAvg}{TbMultiBg!38}
\colorlet{TbVideoAvg}{TbVideoBg!38}
\renewcommand{\tbcat}[2]{\multicolumn{#1}{c}{\cellcolor{TbGroupBg}\textit{#2}}}
\newcommand{\TbDomain}[1]{{\fontsize{7}{8}\selectfont\itshape #1}}
\newcommand{\TbStd}[2]{\begin{tabular}[c]{@{}c@{}}\textbf{#1}\\[-2pt]{\fontsize{6}{7}\selectfont$\pm$\,#2}\end{tabular}}
\ifdefined\TbColW\else\newlength{\TbColW}\fi
\newcommand{\TbTabular}{\begin{tabular}{@{}l>{\centering\arraybackslash}m{\TbColW}>{\centering\arraybackslash}m{\TbColW}>{\centering\arraybackslash}m{\TbColW}!{\color{TbAvgSep}\vrule width .4pt}>{\columncolor{TbMonoAvg}\centering\arraybackslash}m{\TbColW}!{\color{TbSep0}\vrule width .55pt}>{\centering\arraybackslash}m{\TbColW}>{\centering\arraybackslash}m{\TbColW}>{\centering\arraybackslash}m{\TbColW}!{\color{TbAvgSep}\vrule width .4pt}>{\columncolor{TbMultiAvg}\centering\arraybackslash}m{\TbColW}!{\color{TbSep1}\vrule width .55pt}>{\centering\arraybackslash}m{\TbColW}>{\centering\arraybackslash}m{\TbColW}!{\color{TbAvgSep}\vrule width .4pt}>{\columncolor{TbVideoAvg}\centering\arraybackslash}m{\TbColW}!{\color{TbSep2}\vrule width .55pt}>{\centering\arraybackslash}m{\TbColW}!{\color{TbSep3}\vrule width .55pt}>{\columncolor{TbAvgBg}[\tabcolsep][0pt]\centering\arraybackslash}m{\TbColW}@{}}
\toprule
 & \multicolumn{4}{c!{\color{TbSep0}\vrule width .55pt}}{\cellcolor{TbMonoBg}\TbDomain{Monocular 3D Cognition}} & \multicolumn{4}{c!{\color{TbSep1}\vrule width .55pt}}{\cellcolor{TbMultiBg}\TbDomain{Multi-View Spatial Reasoning}} & \multicolumn{3}{c!{\color{TbSep2}\vrule width .55pt}}{\cellcolor{TbVideoBg}\TbDomain{Video Spatial Intelligence}} & \multicolumn{1}{c!{\color{TbSep3}\vrule width .55pt}}{\cellcolor{TbFourDBg}\TbDomain{4D}} & \\
Method & SPB. & View. & Omni. & Avg. & Mind. & MMSI & SPAR & Avg. & VSI-U & VSTI & Avg. & DSI & \multirow{-2}{*}{Avg.} \\
\midrule
\tbcat{14}{Proprietary Foundation Models}\\
GPT-6 Astra~\cite{openai2026gpt6astra} & \tbsecond{60.8} & \tbbest{61.8} & 57.8 & \tbsecond{60.1} & \tbsecond{90.3} & \tbbest{71.4} & \tbbest{67.4} & \tbbest{76.4} & \tbsecond{67.3} & \tbbest{72.5} & \tbbest{69.9} & \tbbest{77.3} & \tbbest{69.6} \\
GPT-5.6 Sol~\cite{openai2026gpt56sol} & 59.1 & 57.3 & \tbsecond{61.3} & 59.2 & 68.3 & 53.8 & 60.6 & 60.9 & 61.6 & 66.7 & 64.2 & 61.7 & 61.2 \\
Claude Opus 5.5~\cite{anthropic2026opus55} & \tbbest{61.8} & \tbsecond{61.0} & \tbbest{69.6} & \tbbest{64.1} & \tbbest{90.7} & \tbsecond{60.3} & \tbsecond{65.0} & \tbsecond{72.0} & \tbbest{68.3} & \tbsecond{70.0} & \tbsecond{69.2} & \tbsecond{64.0} & \tbsecond{67.9} \\
Grok-4.6~\cite{xai2026grok46} & 57.1 & 58.8 & 55.1 & 57.0 & 84.5 & 52.0 & 62.1 & 66.2 & 59.2 & 61.2 & 60.2 & 57.9 & 60.9 \\
\tbcat{14}{Open-source VLMs}\\
Gemma-4-31B~\cite{gemma4} & \tbbest{55.5} & 51.5 & 50.3 & 52.4 & \tbbest{58.3} & 37.3 & \tbbest{56.0} & \tbbest{50.5} & 49.1 & 57.2 & 53.2 & 43.6 & 51.0 \\
Qwen3.6-27B~\cite{qwen3.6-27b} & \tbsecond{55.0} & \tbbest{54.0} & \tbbest{52.7} & \tbbest{53.9} & \tbsecond{50.0} & \tbbest{42.7} & \tbsecond{54.7} & \tbsecond{49.1} & \tbsecond{53.7} & \tbbest{60.5} & \tbsecond{57.1} & \tbbest{49.1} & \tbbest{52.5} \\
Qwen3.6-35B-A3B~\cite{qwen36_35b_a3b} & 52.9 & 51.1 & 50.0 & 51.3 & 47.2 & 37.8 & 51.5 & 45.5 & 52.6 & 59.4 & 56.0 & 48.2 & 50.1 \\
Qwen3.5-122B-A10B~\cite{qwen3.5} & 53.4 & \tbsecond{52.9} & \tbsecond{52.5} & \tbsecond{52.9} & 49.5 & \tbsecond{40.8} & 54.5 & 48.3 & \tbbest{54.5} & \tbsecond{60.1} & \tbbest{57.3} & \tbsecond{48.9} & \tbsecond{51.9} \\
Qwen3-VL-8B~\cite{bai2025qwen3vl} & 49.5 & 46.4 & 36.7 & 44.2 & 39.3 & 30.5 & 44.4 & 38.1 & 43.0 & 53.0 & 48.0 & 40.6 & 42.6 \\
InternVL3.5-8B~\cite{wang2025internvl35} & 51.8 & 40.1 & 30.9 & 40.9 & 36.7 & 29.5 & 44.6 & 36.9 & 43.3 & 52.0 & 47.7 & 36.7 & 40.6 \\
InternVL3.5-38B~\cite{wang2025internvl35} & 52.5 & 45.2 & 35.0 & 44.2 & 39.0 & 28.0 & 45.9 & 37.6 & 46.3 & 53.1 & 49.7 & 39.4 & 42.7 \\
\tbcat{14}{Spatial Reasoning Models}\\
RoboBrain 2.5-8B~\cite{tan2026robobrain25} & 47.5\tbind & 41.3 & 32.2 & 40.3 & 35.6 & 27.3 & \tbsecond{43.3} & \tbsecond{35.4} & 37.4\tbind & 48.4\tbind & 42.9 & 33.5 & 38.5 \\
MLLM-4D~\cite{yin2026mllm4dvisualbasedspatialtemporalintelligence} & 50.0 & 38.3 & 33.3 & 40.5 & 32.8 & 26.9 & 40.7 & 33.5 & 38.5 & 52.6 & 45.6 & 35.9 & 38.8 \\
ACE-Brain-0.5-8B~\cite{acebrain2026acebrain05} & \tbbest{62.3\tbind} & \tbbest{44.6} & 26.4 & \tbbest{44.4} & \tbbest{96.6\tbind} & \tbbest{35.4} & \tbbest{43.8} & \tbbest{58.6} & \tbbest{56.8\tbind} & \tbbest{60.6\tbind} & \tbbest{58.7} & \tbbest{40.0} & \tbbest{51.8} \\
SpatialThinker-30B~\cite{batra2026spatialthinkerreinforcingscenegraphgrounded} & \tbsecond{50.6} & 43.2 & \tbsecond{36.3} & \tbsecond{43.4} & 32.6 & \tbsecond{28.1} & 42.0 & 34.2 & \tbsecond{41.8} & \tbsecond{55.8} & \tbsecond{48.8} & 36.2 & \tbsecond{40.7} \\
Cosmos-Reason2-32B~\cite{nvidia2025cosmosreason2} & 45.8 & \tbsecond{44.2} & \tbbest{37.2} & 42.4 & \tbsecond{37.9} & 26.1 & 38.5 & 34.2 & 37.1 & 51.3 & 44.2 & \tbsecond{38.2} & 39.6 \\
\tbcat{14}{Spatial Agents}\\
GCA~\cite{mmsi_gca} & 63.4 & 49.4 & 48.9 & 53.9 & \tbsecond{75.9} & \tbsecond{53.9} & 57.2 & 62.3 & 50.5 & 55.1 & 52.8 & 47.5 & 55.8 \\
SpaceTools~\cite{chen2026spacetools} & 44.0 & 52.5 & 49.1 & 48.5 & 51.2 & 32.9 & 50.4 & 44.8 & 42.0 & 60.3 & 51.2 & 45.7 & 47.6 \\
Think3D~\cite{zhang2026think3d} & 53.5 & 51.9 & 52.5 & 52.6 & 59.0 & 36.9 & 52.6 & 49.5 & 49.0 & 59.2 & 54.1 & 45.8 & 51.2 \\
pySpatial~\cite{luo2026pySpatial} & 54.0 & 52.3 & 49.3 & 51.9 & 66.5 & 37.4 & 53.8 & 52.6 & 50.9 & 59.8 & 55.4 & 47.3 & 52.4 \\
Vantage~\cite{chen2026seekandviewreasoningmultiviewspatial} & 56.5 & 51.2 & \tbsecond{54.2} & 54.0 & 60.1 & 36.7 & 50.6 & 49.1 & 47.0 & 58.8 & 52.9 & 42.0 & 50.8 \\
SpatialClaw~\cite{cho2026spatialclaw} & \tbsecond{67.8} & \tbsecond{59.7} & 52.6 & \tbsecond{60.0} & 70.6 & 51.7 & \tbsecond{65.6} & \tbsecond{62.6} & \tbsecond{51.3} & \tbsecond{78.1} & \tbsecond{64.7} & \tbsecond{63.2} & \tbsecond{62.3} \\
\tboursname & \TbStd{73.0}{0.32} & \TbStd{69.4}{0.64} & \TbStd{59.6}{0.90} & \TbStd{67.3}{0.49} & \TbStd{79.4}{0.40} & \TbStd{54.6}{0.46} & \TbStd{67.3}{0.51} & \TbStd{67.1}{0.24} & \TbStd{53.2}{0.68} & \TbStd{84.5}{1.15} & \TbStd{68.9}{0.43} & \TbStd{65.7}{0.45} & \TbStd{67.4}{0.11} \\

\bottomrule
\end{tabular}}\def\TbScalePct{92}\setlength{\TbColW}{22pt}\setbox0=\hbox{\TbTabular}\addtolength{\TbColW}{\dimexpr(\textwidth*100/\TbScalePct-\wd0)/13\relax}\setbox0=\hbox{\TbTabular}\leavevmode\resizebox{\textwidth}{!}{\box0}
\endgroup
\end{table*}

\begin{figure*}[t]
  \centering
  \input{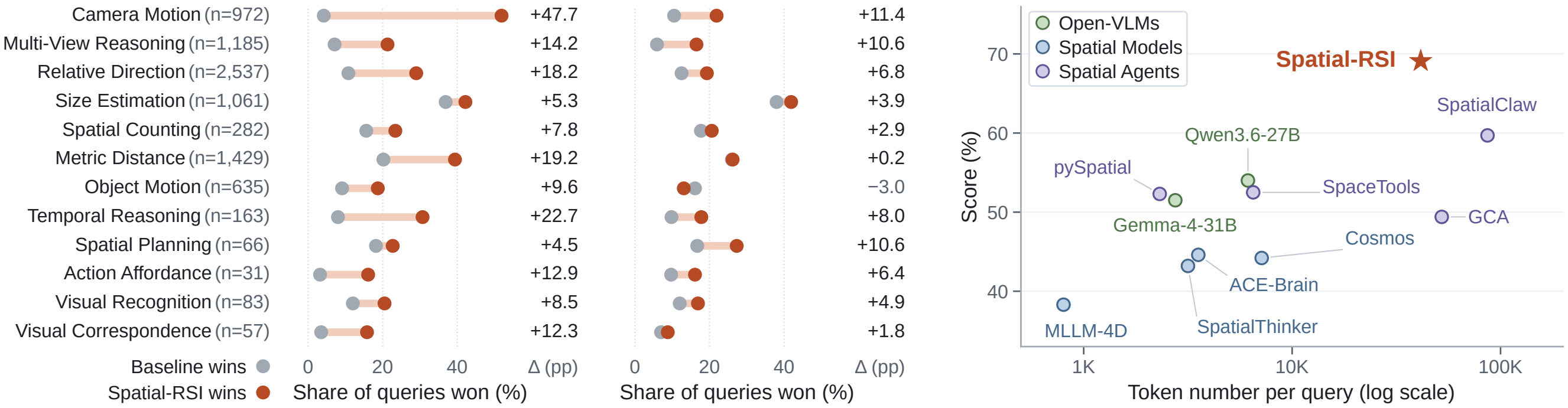}
  \caption{\textbf{Comparison with baselines.}
    (a, b) Pairwise outcomes against pySpatial and SpatialClaw in 12 meta-categories.
    Dots give the share of queries on which each method scores higher, $n$ the query count, and $\Delta$ the difference in percentage points.
    (c) Performance on ViewSpatial versus the token number per query (log scale).}
  \label{fig:baseline_comparison}
\end{figure*}

Recursion retains workflows and scenes so that later revisions can build on earlier solutions and evaluations (\cref{fig:harness}, memory and return arrow).

\paragraph{Memory Update.}
For each schema and benchmark, we retain the current workflow, scene collection, and validation execution experience:
\begin{equation}
  \mathcal M_\sigma^{(k)}=
  \big(W_\sigma^{(k)},\mathcal S_\sigma^{(k)},\mathcal E_\sigma^{(k)}\big).
  \label{eq:memory}
\end{equation}
We update the workflow and scenes separately:
\begin{equation}
  \begin{aligned}
    W^{(k+1)}&=
      \begin{cases}
        W' & \text{if adopted},\\
        W^{(k)} & \text{otherwise},
      \end{cases}\\
    \mathcal S^{(k+1)}&=
      \begin{cases}
        \mathcal S^{(k)}\cup\{s'\} & \text{if }s'\text{ is retained},\\
        \mathcal S^{(k)} & \text{otherwise}.
      \end{cases}
  \end{aligned}
  \label{eq:update}
\end{equation}
Even when a revision fails, the agent can retain the scene that exposed its error and use it to evaluate future revisions.
We add validation runs to $\mathcal E^{(k)}$ for subsequent proposals and comparisons, while keeping evaluation answers and traces outside persistent memory.

\paragraph{Subsequent Revisions.}
Each schema starts with an initial scene collection and a default or previously adopted workflow.
After a warm-up on validation queries, the solver retrieves the current workflow for each incoming query.
Within a fixed budget, further attempts revisit schemas that still use the default or respond to execution problems, such as a missing answer.
Because adoption uses a small validation subset, we revalidate an adopted workflow on fresh validation queries after it serves further inputs and restore the default when the comparison favors it by the specified margin (\cref{sec:appendix_acceptance}).
For queries with an evolved workflow, we run both workflows and return the current answer unless it is invalid or the default run alone makes a geometric measurement.

\definecolor{FindingInk}{HTML}{42484D}
\definecolor{FindingPaper}{HTML}{F4F5F5}
\providecommand{\expfinding}[2]{\begin{tcolorbox}[enhanced,noparskip,box align=center,frame hidden,boxrule=0pt,
 colback=FindingPaper,arc=1.3pt,boxsep=0pt,left=7pt,right=7pt,top=7pt,bottom=7pt,
 fontupper={\small\raggedright\hyphenpenalty=10000\exhyphenpenalty=10000}]
 \textcolor{FindingInk}{\textbf{Finding #1.}}\enspace #2\end{tcolorbox}}

\newpage
\setstretch{1.069}
\setlength{\parskip}{4.9pt}
\section{Experiments}
\label{sec:experiments}

To test whether geometric feedback helps a spatial agent refine its harness, we evaluate \SRSI on nine spatial reasoning benchmarks.
We first compare \SRSI with other spatial agents on the same backbone.
We then examine whether these improvements generalize across domains and model scales.
We further trace how spatial agents evolve their workflows through geometric feedback and how the experience they accumulate benefits subsequent tasks.

\subsection{Experimental Setup}
\label{sec:exp_setup}
\ColumnFloatsStart[t]{figure*}
\providecolor{TbGroupBg}{HTML}{EDEDE8}
\providecolor{TbAvgBg}{HTML}{EDF0F6}
\providecolor{TbMonoBg}{HTML}{DDEBD3}
\providecolor{TbMultiBg}{HTML}{EAEDCB}
\providecolor{TbVideoBg}{HTML}{F5EDCC}
\providecolor{TbFourDBg}{HTML}{E3E4DE}

\begin{table}[t]
\arxivtablefont
\centering
\caption{\textbf{\SRSI{} across backbones.} \tbrep{}: from SpatialClaw.}
\label{tab:backbone_ablation}
\scriptsize
\setlength{\tabcolsep}{5pt}
\renewcommand{\arraystretch}{1.1}
\begingroup
\renewcommand{\tbblock}[2]{\multicolumn{#1}{@{}>{\columncolor{TbGroupBg}[0pt][0pt]}l@{}}{\textit{#2}}}\newcommand{\TbTabTwo}{\begin{tabular}{@{}>{\columncolor{white}[0pt][\tabcolsep]}l*{4}{c}>{\columncolor{white}[\tabcolsep][0pt]}c@{}}
\toprule
Method & SPBench & MindCube & VSI-U & DSI & Avg. \\
\midrule
\tbblock{6}{Gemma-4-31B~\cite{gemma4}}\\
\quad No-tool & 55.5 & 58.3 & 49.1 & 43.6 & 51.6 \\
\quad SpaceTools~\tbcite{chen2026spacetools} & 44.0 & 51.2 & 42.0 & 45.7 & 45.7 \\
\quad pySpatial~\tbcite{luo2026pySpatial} & 54.0 & 66.5 & 50.9 & 47.3 & 54.7 \\
\quad SpatialClaw~\tbcite{cho2026spatialclaw} & \tbsecond{67.8} & \tbsecond{70.6} & \tbsecond{51.3} & \tbsecond{63.2} & \tbsecond{63.2} \\
\quad \tboursname & \tbbest{73.4} & \tbbest{79.8} & \tbbest{54.0} & \tbbest{66.2} & \tbbest{68.4} \\
\tbblock{6}{Qwen3.6-27B~\cite{qwen3.6-27b}}\\
\quad No-tool\tbrep & 58.0 & 51.2 & 55.4 & 48.0 & 53.2 \\
\quad SpatialClaw\tbrep & \tbsecond{64.8} & \tbsecond{70.1} & \tbsecond{57.9} & \tbbest{68.1} & \tbsecond{65.2} \\
\quad \tboursname & \tbbest{73.5} & \tbbest{72.6} & \tbbest{59.2} & \tbsecond{63.7} & \tbbest{67.3} \\
\tbblock{6}{Qwen3.6-35B-A3B~\cite{qwen36_35b_a3b}}\\
\quad No-tool\tbrep & 52.4 & 45.4 & \tbsecond{54.2} & 47.2 & 49.8 \\
\quad SpatialClaw\tbrep & \tbsecond{63.0} & \tbsecond{61.9} & 51.7 & \tbsecond{64.1} & \tbsecond{60.2} \\
\quad \tboursname & \tbbest{69.4} & \tbbest{66.1} & \tbbest{54.7} & \tbbest{64.7} & \tbbest{63.7} \\
\tbblock{6}{Qwen3.5-122B-A10B~\cite{qwen3.5}}\\
\quad No-tool\tbrep & 52.2 & 49.7 & \tbbest{55.7} & 47.5 & 51.3 \\
\quad SpatialClaw\tbrep & \tbsecond{63.6} & \tbsecond{61.0} & 50.6 & \tbsecond{66.4} & \tbsecond{60.4} \\
\quad \tboursname & \tbbest{72.2} & \tbbest{61.3} & \tbsecond{53.5} & \tbbest{67.2} & \tbbest{63.6} \\
\bottomrule
\end{tabular}}\setbox0=\hbox{\TbTabTwo}\ifdim\wd0<\columnwidth\addtolength{\tabcolsep}{\dimexpr(\columnwidth-\wd0)/10\relax}\setbox0=\hbox{\TbTabTwo}\fi
\ifdim\wd0>\columnwidth\resizebox{\columnwidth}{!}{\box0}\else\box0\fi\endgroup
\end{table}

\begin{figure}[t]
  \centering
  \input{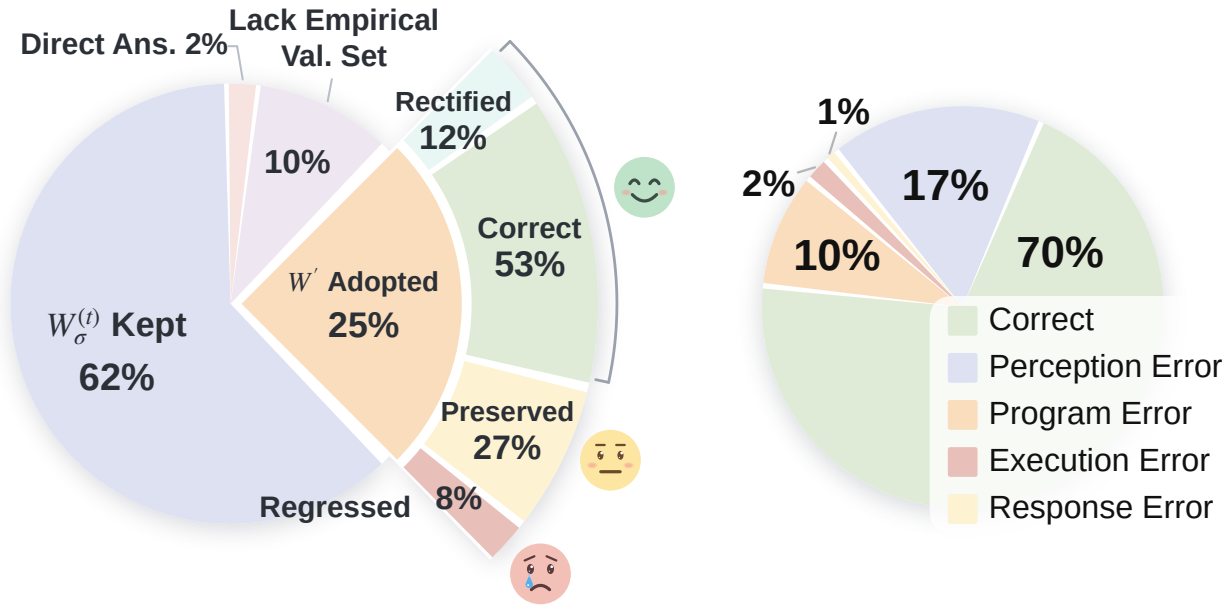}
  \caption{
    (a) Workflows behind the answers and effects of adopted revisions relative to $W_\sigma^{\mathrm{def}}$.
    (b) Error sources.}
  \label{fig:self_improvement_failure}
\end{figure}
\ColumnFloatsStop

\paragraph{Benchmarks and metrics.}
Our benchmarks cover four domains (\cref{tab:main_benchmarks}).
For monocular 3D cognition, we use SPBench (SPB.)~\cite{li2026spatialladder}, ViewSpatial (View.)~\cite{li2025viewspatial}, and Omni3D-Bench (Omni.)~\cite{marsili2025visual}.
For multi-view spatial reasoning, we use MindCube (Mind.)~\cite{yin2025mindcube}, MMSI-Bench (MMSI)~\cite{yang2025mmsi}, and SPAR-Bench (SPAR)~\cite{zhang2025from}.
We also evaluate video spatial intelligence on VSI-U~\cite{brown2025shortcuts} and the corrected VSTI-Bench (VSTI)~\cite{fan2025vlm}, and 4D motion on DSI-Bench (DSI)~\cite{zhang2025dsibench}.
Following \mbox{SpatialClaw}~\cite{cho2026spatialclaw}, we use up to 1{,}000 questions per benchmark, \mbox{for a total of 8{,}501.}
We use each benchmark's metrics, including accuracy for categorical answers and mean relative accuracy for numerical estimates.
We report scores as percentages and compute the unweighted mean across benchmarks.

\paragraph{Baselines.}
To place \SRSI among current approaches, we compare it with proprietary foundation models, open-source VLMs, spatial reasoning models, and spatial agents.
We reproduce each result in \cref{tab:main_benchmarks} on the same evaluation questions.
The spatial agents are GCA~\cite{mmsi_gca}, SpaceTools~\cite{chen2026spacetools}, Think3D~\cite{zhang2026think3d}, pySpatial~\cite{luo2026pySpatial}, Vantage~\cite{chen2026seekandviewreasoningmultiviewspatial}, and SpatialClaw~\cite{cho2026spatialclaw}.
We use Gemma-4-31B~\cite{gemma4} as the common backbone for all spatial agents.

\paragraph{Implementation details.}
We deploy vLLM on H200 GPUs and set the sampling temperature to 0.6.
For empirical validation, we use a separate pool of labeled queries (\cref{sec:appendix_validation}).
\Cref{tab:schedule} lists the revision settings.
\Cref{tab:main_benchmarks} reports the mean and sample standard deviation of \SRSI over three runs.
\hyperref[sec:appendix_setup]{App.~\ref*{sec:appendix_setup}} provides further details on model configurations and prompts.

\subsection{Benchmark Results}
\label{sec:exp_main}
\noindent\textit{Does a harness that evolves with geometric feedback improve spatial reasoning across domains and model scales?}

\paragraph{Comparison with spatial agents.}
As shown in \Cref{tab:main_benchmarks}, \SRSI raises Gemma's average score from 51.0 to 67.4 and ranks first among spatial agents on each benchmark.
It also outperforms all proprietary models in our comparison on SPBench, ViewSpatial, and VSTI-Bench.

\paragraph{Generalization across domains and model scales.}
\label{sec:exp_backbones}
We extend the comparison to Qwen backbones of different sizes (\Cref{tab:backbone_ablation}).
\SRSI achieves the highest average score with each backbone.

Replacing the general workflow (\emph{+\,Tools}) with a pre-composed workflow for each spatial schema (\emph{Default}) raises the score by 3.5~points.
\SRSI refines these workflows through geometric feedback from SimSpace and empirical validation.
It outperforms \emph{Default} by 5.4~points (\Cref{tab:ablation_all}).

\subsection{Analysis and Insights}
\label{sec:exp_analysis}
\providecolor{TbGroupBg}{HTML}{EDEDE8}
\providecolor{TbMultiBg}{HTML}{EAEDCB}
\providecolor{TbVideoBg}{HTML}{F5EDCC}
\begin{table*}[t]
\arxivtablefont
\centering
\caption{\textbf{Ablation Study of \SRSI{} with backbone Gemma-4-31B.} Geo.\ FB: geometric feedback (\cref{sec:geometric_feedback}). Val.: empirical validation (\cref{sec:acceptance}). Rot., Among and Around are the MindCube settings.}
\label{tab:ablation}
\scriptsize
\setlength{\tabcolsep}{3.4pt}
\renewcommand{\arraystretch}{1.1}
\begingroup
\renewcommand{\tbblock}[2]{\multicolumn{#1}{@{}>{\columncolor{TbGroupBg}[0pt][0pt]}l@{}}{\textit{#2}}}\setbox0=\hbox{\begin{tabular}{@{}l cc @{\hspace{8pt}} cccc @{\hspace{8pt}} c cccc cccc@{}}
\toprule
 & & & \multicolumn{4}{c}{\cellcolor{TbMultiBg}MindCube} & \multicolumn{9}{c}{\cellcolor{TbVideoBg}VSI-U} \\
Method & Geo.\ FB & Val. & All & Rot. & Among & Around & All & Obj.\ Count & Abs.\ Dist. & Obj.\ Size & Room Size & Rel.\ Dist. & Rel.\ Dir. & Route & Appr.\ Order \\
\midrule
No-tool & \tbna & \tbna & 58.3 & \textbf{85.5} & 54.5 & 74.8 & 49.1 & 39.4 & 30.4 & \textbf{56.8} & 53.0 & \textbf{58.5} & 49.7 & 41.1 & \textbf{63.5} \\
+\,Tools & \tbna & \tbna & 65.6 & \textbf{85.5} & 62.4 & 81.6 & 50.2 & 45.0 & 35.0 & 54.0 & 58.0 & 55.1 & 51.7 & 44.6 & 60.1 \\
\tbblock{16}{Recursive Evolution}\\
\quad Empirical Validation & \tbno & \tbyes & 74.8 & \textbf{85.5} & 72.9 & 84.5 & 50.8 & 45.0 & 46.0 & 51.0 & 65.1 & 44.1 & 59.2 & 39.3 & 52.7 \\
\quad Geometric Feedback & \tbyes & \tbno & 77.1 & \textbf{85.5} & 75.5 & 85.4 & 52.3 & 46.0 & 50.0 & 50.5 & 66.0 & 43.2 & \textbf{63.3} & 42.9 & 52.7 \\
\quad \textbf{Full \SRSI} & \tbyes & \tbyes & \textbf{79.8} & 83.6 & \textbf{78.3} & \textbf{90.3} & \textbf{54.0} & \textbf{47.2} & \textbf{52.6} & 53.4 & \textbf{70.2} & 43.2 & 55.8 & \textbf{51.8} & 58.8 \\
\bottomrule
\end{tabular}}\resizebox{\textwidth}{!}{\box0}\endgroup
\end{table*}

\noindent\textit{Which spatial tasks benefit most from Spatial-RSI, and how do its workflows evolve with experience?}

\paragraph{Spatial-RSI tailors its geometric computations to the spatial relation.}
\label{sec:exp_capabilities}
Among the 12 meta-categories, \SRSI{} achieves its largest win--loss margin on camera motion against both baselines (Figs.~\ref{fig:baseline_comparison}a and~\ref{fig:baseline_comparison}b).
We also observe substantial improvements in multi-view reasoning and relative direction.
These tasks often require the agent to reason across viewpoints or identify the appropriate reference frame.
As \Cref{fig:teaser}b illustrates, an agent can correct a coding error with execution feedback and still confuse left and right. \SRSI{} detects the reversal through geometric feedback from SimSpace (\Cref{fig:teaser}c).

For instance, a car can approach the camera by driving forward or backing up.
In \Cref{fig:revision}, the initial workflow mistakes a decrease in depth for backward motion. To resolve this ambiguity, the revised workflow projects the car's displacement onto its initial heading. The positive projection indicates forward motion.

Since rotation preserves Euclidean distance, the evolver removes the gravity alignment step in the SPAR-Bench example (\Cref{fig:case_F2b_remove_replace}, top).
\SRSI obtains the same estimate of 3.20~m with one fewer tool call.

\arxivkeepfloatorder

\expfinding{1}{Evolving the harness with geometric feedback yields a larger improvement in spatial reasoning than tailoring the initial workflow to each spatial schema.}

\paragraph{Geometric feedback plays a central role in recursive harness evolution.}
\label{sec:exp_ablation}
Suppose a workflow places the piano on the wrong side of the fireplace (\cref{fig:harness}).
The solver may have located the objects incorrectly or subtracted their positions in the wrong order.
To distinguish errors in geometric reasoning from those in visual perception, we test the workflow in SimSpace.
Its tools return the exact positions of both objects, so we can check whether the workflow still confuses left and right.

Does geometric feedback improve spatial reasoning beyond empirical validation alone?
To find out, we keep the initialization, tools, and proposal budget fixed (\cref{sec:appendix_ablation}).
As demonstrated by the ablation in \cref{tab:ablation}, adding geometric feedback to empirical validation raises the score from 74.8 to 79.8 on MindCube and from 50.8 to 54.0 on VSI-U.
The mean improvement is 4.1 points (\cref{tab:ablation_all}).

Empirical validation also improves the average score by 1.3 points.
Its effect, however, varies by question type.
On VSI-U, for instance, accuracy increases by 8.9 percentage points on route planning but decreases by 7.5 points on relative direction.

\expfinding{2}{A spatial agent can improve its reasoning on real images and videos by testing its workflows in abstract scenes that capture the underlying spatial relations.}

\paragraph{Accumulated experience refines how the solver \mbox{measures}.}
\label{sec:exp_rsi}
\begin{figure*}[!t]
  \centering
  \includegraphics[width=\textwidth]{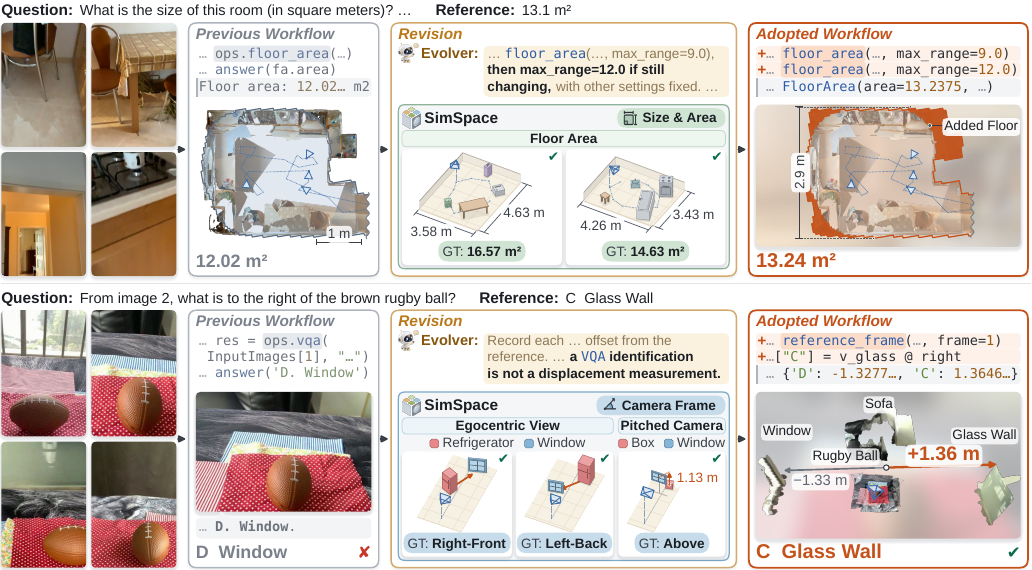}
  \caption{\textbf{Case studies of workflow revision.}
  \SRSI refines workflows for room area (top) and direction in a camera frame (bottom).
  Each row shows the query, the previous workflow, the revision with geometric feedback from SimSpace, and the adopted workflow with its measurements.
  SimSpace groups the scenes by class.}
  \label{fig:case_study_simspace_classes}
\end{figure*}

We further investigate whether revisions that pass SimSpace's geometric checks and empirical validation generalize to new queries.
In a paired comparison, the adopted workflows outperform their default counterparts by 3.8 points (\cref{fig:self_improvement_failure}a).

For room area estimation, the revised workflow adapts the measurement range to avoid missing parts of the floor (\cref{fig:case_study_simspace_classes}, top).
Specifically, the solver extends the range if the estimated area has yet to stabilize.

Can the agent also reuse experience across benchmarks?
We compare the sequence in \cref{tab:main_benchmarks} with one that reverses the order of benchmarks within each domain (\cref{tab:rsi_experience_fixed}).
In both settings, retaining memory across benchmarks improves the mean score by approximately 0.9 points.
Interestingly, MindCube and SPAR-Bench each achieve higher scores when they appear last in their domain.

\expfinding{3}{Through accumulated experience, Spatial-RSI refines its workflows to adapt geometric measurements to new scenes, from selecting the appropriate reference frame to adjusting the measurement range.}

\paragraph{Failure analysis.}
To understand the failure behavior, we draw a stratified sample of 120 incorrect answers.
Two model annotators label the answers independently (Cohen's $\kappa=0.84$), and an adjudicator resolves disagreements (\cref{sec:appendix_failure}).
We attribute an estimated 57.9\% of errors to perception and 31.5\% to the program (\cref{fig:self_improvement_failure}b).
In the example shown in \cref{fig:case_F2c_failure}, the solver overlooks the part of a table behind a pillar and underestimates its length.

\paragraph{Efficiency analysis.}
\label{sec:exp_efficiency}
\SRSI consistently outperforms SpatialClaw while using 26.7\% to 55.5\% fewer tokens per query (Figs.~\ref{fig:baseline_comparison}c and~\ref{fig:supp_cost}).
The savings come primarily from fewer model calls.
On ViewSpatial, \SRSI and SpatialClaw use a similar number of tokens per call, yet \SRSI averages 2.8 calls per query compared with 6.1 for SpatialClaw.
The largest reduction occurs on VSI-U, where \SRSI saves approximately 100K~tokens per query.

\newpage
\subsection{Case Study: Evolving a Workflow with~Geometric~Feedback}
\label{sec:exp_case}
\setlength{\parskip}{5pt}
\setstretch{1.1}
\noindent\textit{When execution feedback alone cannot reveal a spatial reasoning error, how does \SRSI determine what to revise in its workflow?}

Consider the MindCube validation query in \cref{fig:case_F2d_two_revisions}, which asks what lies to the left of a black waist bag.
The default workflow selects the window through visual question answering.
The evolver first introduces a geometric measurement in the specified camera frame.
Candidate~1 passes the Egocentric View check in SimSpace.
On the validation query, however, the solver correctly places the window to the right of the bag yet still selects it.

A closer look reveals that the solver measures an option it has already selected.
The evolver therefore revises the workflow so that geometric measurements determine the answer.
Specifically, Candidate~2 compares the horizontal offsets of all options from the bag and correctly identifies the black sofa as the only object to its left.
Candidate~2 also passes the Pitched Camera check in SimSpace.
Following empirical validation, \SRSI adopts both changes together and retains the revised workflow in memory.

\newpage
As illustrated in \cref{fig:case_study_simspace_classes} (bottom), the solver subsequently applies the revised workflow to determine what lies to the right of a rugby ball.
Here, the reference object establishes the origin, while the requested viewpoint defines the horizontal axis.
The solver applies the same geometric comparison and correctly selects the glass wall.
Across MindCube queries with this schema, the adopted workflow improves accuracy by 9.9~percentage points.
\par

\section{Conclusion}
\label{sec:conclusion}

Inspired by how humans test conjectures through mental simulation, we introduce Spatial-RSI, a spatial harness that evolves through geometric feedback.
In SimSpace, the agent abstracts spatial problems into manipulable scenes and evaluates workflow revisions against answers derived from geometry.
Comprehensive experiments demonstrate that evaluating workflows in abstract scenes that preserve the underlying spatial relations improves reasoning on images and videos beyond what empirical validation alone achieves.
As experience accumulates, the agent reuses adopted workflows to solve new problems and retains scenes to evaluate subsequent revisions.

\mintappendix
\appendix
{\normalfont\huge\bfseries Appendix\par}
\addtocontents{toc}{\protect\supptocstart}
\vspace{6pt}

\noindent
We provide implementation details for Spatial-RSI and further analyses of geometric feedback, experience accumulation, and inference efficiency.
We also include evaluation protocols, model settings, prompts, and case studies of workflow evolution.

\par\vspace{9pt}
\noindent\begin{minipage}{\linewidth}
\setstretch{1.03}\small
\noindent\rule{\linewidth}{0.8pt}\par\nointerlineskip
\noindent\parbox[c][25pt][c]{\linewidth}{\large\bfseries Appendix Contents}\par\nointerlineskip
\noindent\rule{\linewidth}{0.35pt}\par\vspace{1pt}
\etocsettocstyle{}{}
\etocsetstyle{section}{}{}
  {\ifsupptoc\par\addvspace{11pt}\noindent
    \hbox to \linewidth{\makebox[15pt][l]{\bfseries\color{linkblue}\etoclink{\etocthenumber}}\parbox[t]{\dimexpr\linewidth-33pt\relax}{\raggedright\bfseries
        \hypersetup{linkcolor=black}\etoclink{\etocthename}}\hfil
      \makebox[17pt][r]{\bfseries\color{linkblue}\etoclink{\etocthepage}}}\par\fi}
  {}
\etocsetstyle{subsection}{}{}
  {\ifsupptoc\par\addvspace{5.6pt}\noindent
    \hbox to \linewidth{\hskip 7pt\makebox[22pt][l]{\color{linkblue}\etoclink{\etocthenumber}}\parbox[t]{\dimexpr\linewidth-47pt\relax}{\raggedright
        \hypersetup{linkcolor=black}\etoclink{\etocthename}}\hfil
      \makebox[17pt][r]{\hypersetup{linkcolor=black}\etoclink{\etocthepage}}}\par\fi}
  {}
\etocsetnexttocdepth{subsection}
\tableofcontents
\vspace{8pt}
\noindent\rule{\linewidth}{0.8pt}
\end{minipage}
\par
\newpage

\section{Details of Abstraction, Conjecture, and Recursion}
\label{sec:appendix_method}
\providecommand{\deployed}[1]{\ensuremath{\hat{y}(#1)}}
\providecommand{\ans}[2]{\ensuremath{\hat{y}_{#1}(#2)}}
\providecommand{\schema}{\ensuremath{\sigma}}
\providecommand{\Ops}{\ensuremath{\mathcal{T}}}
\providecommand{\op}[1]{\texttt{#1}}
\providecommand{\wfbase}{\ensuremath{W_{\sigma}^{\mathrm{def}}}}
\providecommand{\wfprop}{\ensuremath{W'}}
\providecommand{\truth}[1]{\ensuremath{y(#1)}}
\providecommand{\net}{\ensuremath{\Delta}}
\providecommand{\Opsgeo}{\ensuremath{\mathcal{T}^{\mathrm{geo}}}}
\providecommand{\Opsof}[2]{\ensuremath{\mathcal{T}_{#1}(#2)}}
\providecolor{TbGroupBg}{HTML}{EDEDE8}
\providecolor{TbMonoBg}{HTML}{DDEBD3}
\providecolor{TbMultiBg}{HTML}{EAEDCB}
\providecolor{TbVideoBg}{HTML}{F5EDCC}
\providecolor{TbFourDBg}{HTML}{E3E4DE}

We provide implementation details for the spatial tools, schema assignment, and workflow evolution described in \cref{sec:method}.

\subsection{Estimating Geometry with Spatial Tools}
\label{sec:appendix_operators}

\begin{table*}[t]
  \centering
  \caption{\textbf{The spatial tools of \SRSI.}}
  \label{tab:operators}
  \footnotesize
  \setlength{\tabcolsep}{5pt}
  \renewcommand{\arraystretch}{1.13}
  \begin{tabular}{@{}>{\raggedright\arraybackslash}p{0.23\textwidth}>{\raggedright\arraybackslash}p{0.40\textwidth}>{\raggedright\arraybackslash}p{0.32\textwidth}@{}}
    \toprule
    Group & Tools & Returns \\
    \midrule
    \multicolumn{3}{@{}>{\columncolor{TbGroupBg}[0pt][0pt]}l@{}}{\textit{Perception}} \\
    \quad Grounding and Segmentation & \op{segment}, \op{ground}, \op{find\_object}, \op{detect}, \op{ground\_per\_view}, \op{fuse\_masks} & Pixel boxes and object masks per view, one object's mask fused over views \\
    \quad Reconstruction and Tracking & \op{reconstruct}, \op{align\_gravity}, \op{sample\_frames}, \op{track\_points} & Metric point maps with depth and camera poses, the same maps leveled on the floor, evenly spread frames, point tracks with visibility \\
    \quad Visual and Language Queries & \op{vqa}, \op{mark\_then\_judge}, \op{facing\_direction}, \op{category\_word}, \op{option\_of} & A text answer, a chosen mark, a facing angle with a confidence, a category word, an option key \\
    \midrule
    Reference Frames & \op{reference\_frame}, \op{relative\_direction}, \op{label\_direction}, \op{option\_to\_position}, \op{assign\_options}, \op{match\_fields} & Frame axes and origin, a direction label or option key, an option's 3D position, an assignment of options, the option that matches each computed relation \\
    \midrule
    Measurement & \op{mask\_to\_points}, \op{fuse\_centroid}, \op{distance}, \op{extent}, \op{fit\_box3d}, \op{room\_extent}, \op{floor\_area}, \op{confidence}, \op{rescale\_with\_given\_depth}, \op{point\_depth\_order} & Object points and centers, distances and sizes in meters, upright 3D boxes, room extent and floor area, the confidence of a reconstruction, a rescaled reconstruction, a depth order of points \\
    \midrule
    Counting & \op{instances\_per\_view}, \op{cluster\_instances}, \op{count} & Instances located in 3D, instances merged across views, a count \\
    \midrule
    Motion & \op{track\_object}, \op{track\_2d}, \op{displacement}, \op{label\_motion}, \op{count\_reversals}, \op{ego\_motion}, \op{decompose\_rotation}, \op{event\_frame}, \op{initial\_heading}, \op{turn\_angle} & Object tracks in the world and in the image, a displacement, a motion label, a reversal count, the camera's motion and its yaw, pitch, and roll, a frame index, an initial heading, a heading change \\
    \bottomrule
  \end{tabular}
\end{table*}

The solver calls the spatial tools $\Ops$ of \cref{tab:operators} (\cref{sec:appendix_tools}) from its programs to estimate geometry.
We use Depth Anything~3 to reconstruct a single image and Pi3X to reconstruct multiple views or video frames.
SAM~3 provides masks, CoTracker3 provides point tracks, and LLMDet-large provides bounding boxes.
The solver itself answers the queries of \op{ground}, \op{vqa}, \op{mark\_then\_judge}, and \op{facing\_direction}.
The other tools compute on these outputs.

\subsection{Spatial Schema Assignment}
\label{sec:appendix_schemas}

\begin{table*}[t]
  \begin{minipage}[t]{0.47\textwidth}
    \captionsetup{type=table}
    \centering
    \caption{\textbf{The capabilities of the spatial schemas.}}
    \label{tab:capabilities}
    \footnotesize
    \setlength{\tabcolsep}{4pt}
    \renewcommand{\arraystretch}{1.13}
    \begin{tabular}{@{}>{\raggedright\arraybackslash}p{0.31\linewidth}>{\raggedright\arraybackslash}p{0.64\linewidth}@{}}
      \toprule
      Group & Capabilities \\
      \midrule
      Direction & Direction and Relative Position \\
      Viewpoint & Camera Motion, Camera Displacement, Heading Arithmetic, Cross-View Correspondence \\
      Distance and Size & Absolute Distance, Relative Distance, Object Size, Room Area, Camera-Object Distance \\
      Configuration & Collinearity, Triangle Type, Contact \\
      Count and Existence & Count, Existence \\
      Time and Events & Appearance Order, Event Count, Event Order, Frame Index \\
      Object Motion & Object Motion, Object Rotation \\
      Navigation & Navigation Path, Approach after a Move \\
      \bottomrule
    \end{tabular}
  \end{minipage}\hfill
  \begin{minipage}[t]{0.47\textwidth}
    \captionsetup{type=table}
    \centering
    \caption{\textbf{Reference answers of transformed scenes.} Direction stands for direction and relative position.}
    \label{tab:checks}
    \footnotesize
    \setlength{\tabcolsep}{3pt}
    \renewcommand{\arraystretch}{1.13}
    \begin{tabular}{@{}>{\raggedright\arraybackslash}p{0.31\linewidth}ccc@{}}
      \toprule
      Capability & Scaling & Reflection & Permutation \\
       & $\times 1.5$ & $x \mapsto -x$ & Target $\leftrightarrow$ Reference \\
      \midrule
      Direction (Camera) & Same & Left $\leftrightarrow$ Right & Reversed \\
      Direction (Object) & Same & Left $\leftrightarrow$ Right & Recomputed \\
      Absolute Distance & $\times 1.5$ & Same & Same \\
      Object Size (Length) & $\times 1.5$ & Same & Not Asked \\
      Room Area & $\times 2.25$ & Same & Not Asked \\
      Count & Same & Same & Not Asked \\
      Appearance Order & Same & Same & Not Asked \\
      Camera Motion & Same & Left $\leftrightarrow$ Right & Not Asked \\
      Object Motion & Same & Left $\leftrightarrow$ Right & Not Asked \\
      Object Rotation & Same & Reversed & Not Asked \\
      \bottomrule
    \end{tabular}
  \end{minipage}
\end{table*}

\begin{table*}[p]
  \centering
  \caption{\textbf{Questions of the benchmarks by capability.} A dash indicates zero evaluation questions in that category for the corresponding benchmark.}
  \label{tab:questions}
  \footnotesize
  \setlength{\tabcolsep}{2.8pt}
  \renewcommand{\arraystretch}{1.17}
  \begin{tabular*}{\textwidth}{@{\extracolsep{\fill}}ll*{10}{c}@{}}
    \toprule
    \multirow{2}{*}{Group} & \multirow{2}{*}{Capability}
     & \multicolumn{3}{c}{\cellcolor{TbMonoBg}{\scriptsize\itshape Monocular 3D Cognition}}
     & \multicolumn{3}{c}{\cellcolor{TbMultiBg}{\scriptsize\itshape Multi-View Spatial Reasoning}}
     & \multicolumn{2}{c}{\cellcolor{TbVideoBg}{\scriptsize\itshape Video Spatial Intelligence}}
     & \cellcolor{TbFourDBg}{\scriptsize\itshape 4D Motion} & \multirow{2}{*}{Total} \\
    \cmidrule(lr){3-5}\cmidrule(lr){6-8}\cmidrule(lr){9-10}\cmidrule(lr){11-11}
     & & SPB. & View. & Omni. & Mind. & MMSI & SPAR & VSI-U & VSTI & DSI & \\
    \midrule
    Direction & Direction and Relative Position & 264 & 1{,}000 & 9 & 412 & 584 & 348 & 147 & 288 & -- & 3{,}052 \\
     & \quad Camera Frame & 226 & 472 & 6 & 364 & 249 & 168 & -- & 288 & -- & 1{,}773 \\
     & \quad Object Frame & 38 & 528 & 1 & 48 & 123 & 180 & 147 & -- & -- & 1{,}065 \\
     & \quad Cardinal Frame & -- & -- & 2 & -- & 212 & -- & -- & -- & -- & 214 \\
    \midrule
    Viewpoint & Camera Motion & -- & -- & -- & 262 & 180 & 113 & -- & 166 & 490 & 1{,}211 \\
     & Camera Displacement & -- & -- & -- & -- & 17 & -- & -- & 160 & -- & 177 \\
     & Heading Arithmetic & -- & -- & -- & 55 & 1 & 1 & -- & -- & -- & 57 \\
     & Cross-View Correspondence & -- & -- & -- & -- & 1 & 56 & -- & -- & -- & 57 \\
    \midrule
    Distance and Size & Absolute Distance & 128 & -- & 2 & -- & 2 & 87 & 178 & -- & -- & 397 \\
     & Relative Distance & 75 & -- & 43 & -- & 4 & 87 & 118 & 239 & -- & 566 \\
     & Object Size & 477 & -- & 273 & -- & 58 & -- & 152 & -- & -- & 960 \\
     & Room Area & -- & -- & -- & -- & 1 & -- & 93 & -- & -- & 94 \\
     & Camera-Object Distance & -- & -- & 11 & -- & -- & 308 & -- & 147 & -- & 466 \\
    \midrule
    Count and Existence & Count & 56 & -- & 105 & -- & 33 & -- & 108 & -- & -- & 302 \\
    \midrule
    Time and Events & Appearance Order & -- & -- & -- & -- & -- & -- & 148 & -- & -- & 148 \\
     & Event Order & -- & -- & -- & -- & 23 & -- & -- & -- & -- & 23 \\
    \midrule
    Object Motion & Object Motion & -- & -- & 2 & -- & 44 & -- & -- & -- & 438 & 484 \\
     & Object Rotation & -- & -- & -- & -- & 12 & -- & -- & -- & -- & 12 \\
    \midrule
    Navigation & Navigation Path & -- & -- & -- & -- & 19 & -- & 56 & -- & -- & 75 \\
     & Approach after a Move & -- & -- & -- & 271 & -- & -- & -- & -- & 72 & 343 \\
    \midrule
    \multicolumn{2}{@{}l}{Without a Capability} & -- & -- & 56 & -- & 21 & -- & -- & -- & -- & 77 \\
    \midrule
    \multicolumn{2}{@{}l}{Total} & 1{,}000 & 1{,}000 & 501 & 1{,}000 & 1{,}000 & 1{,}000 & 1{,}000 & 1{,}000 & 1{,}000 & 8{,}501 \\
    \bottomrule
  \end{tabular*}
\end{table*}

A spatial schema records the input modality, one of the capabilities listed in \cref{tab:capabilities}, and the reference frame (\cref{sec:schemas}).
The input format specifies the modality (a single image, multiple views, or a video), and handwritten rules and a text classifier read the query text and its options to assign the capability and the frame.
\Cref{tab:questions} counts the questions of all the benchmarks by the capability they receive.

\begin{figure*}[p]
  \centering
  \includegraphics[width=\textwidth]{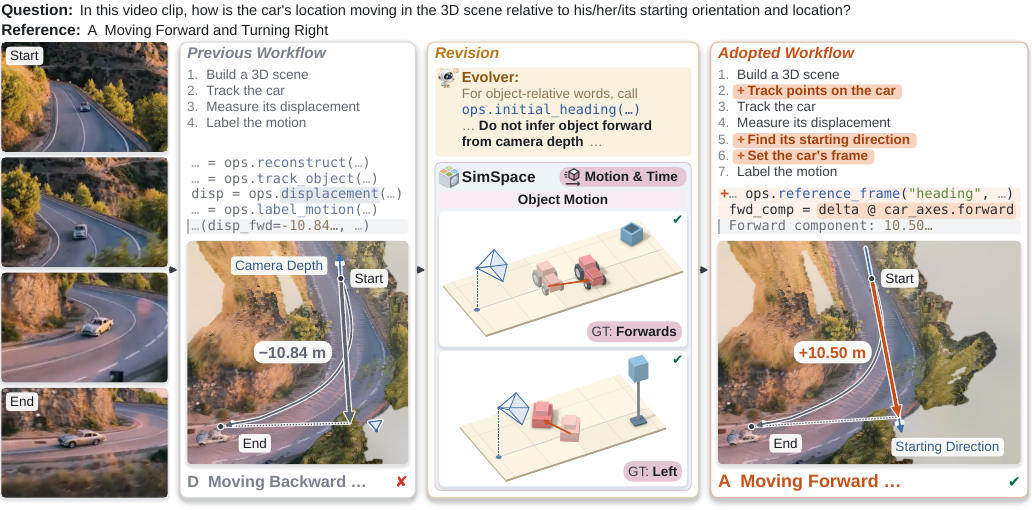}
  \caption{\textbf{Reference frame correction for object motion.}
  On DSI-Bench, the previous workflow measures the car's displacement in the camera frame and reads it as backward, and the revision adds steps ($+$) that measure it in the object frame of the car, so the adopted workflow answers correctly.}
  \label{fig:revision}
\end{figure*}

The default workflow $\wfbase$ is a template that we fill in for each schema.
It provides the solver with the question, its visual input, and the tool specifications, and states the capability, object roles, reference frame, and answer format of the schema.
A revision edits these instructions, and \cref{fig:revision} illustrates one that adds steps to the procedure.

\subsection{Building SimSpace Scenes}
\label{sec:appendix_simspace}

\begin{table*}[t]
  \centering
  \caption{\textbf{The classes of SimSpace scenes and their scene types.}
  The classes and scene types are those of \cref{fig:simspace}b.}
  \label{tab:simspace_classes}
  \footnotesize
  \setlength{\tabcolsep}{6pt}
  \renewcommand{\arraystretch}{1.02}
  \begin{tabular}{@{}>{\raggedright\arraybackslash}p{0.12\textwidth}>{\raggedright\arraybackslash}p{0.18\textwidth}>{\raggedright\arraybackslash}p{0.64\textwidth}@{}}
    \toprule
    Class & Scene Type & What the Scene Asks \\
    \midrule
    Motion \& Time & Camera Motion & The direction in which the camera moves \\
     & Object Motion & The direction in which an object moves \\
     & Motion in Depth & The motion of an object that moves mostly toward or away from the camera \\
    \midrule
    Size \& Area & Longest Edge & The length of the longest edge of an object \\
     & Floor Area & The floor area of the room \\
    \midrule
    Count & Cross-View Count & The number of objects over a walk through the room, each object counted once across frames \\
     & Truncated Objects & The number of objects in the room when the image border cuts some of them \\
     & Distractor Instances & The number of objects in the room, leaving out those of the same category seen through a door \\
    \midrule
    Camera Frame & Egocentric View & The direction of a target from a reference, as seen from the camera \\
     & Specified Viewpoint & The same direction, as seen from the camera of a frame that the question names \\
     & Pitched Camera & Whether a target is above or below a reference, with the camera pitched down \\
    \midrule
    Object Frame & Counter-Aligned Frame & The direction of a target in the frame of a reference object that faces toward the camera \\
     & Aligned Frame & The direction of a target in the frame of a reference object that faces away from the camera \\
    \midrule
    Distance & Closest-Point Distance & The distance between the closest points of two objects \\
     & Centroid Distance & The distance between the centers of two objects \\
    \bottomrule
  \end{tabular}
\end{table*}

To compute reference answers from geometry, SimSpace builds scenes for the capabilities listed in \cref{tab:checks}, each with a scene generator; in the runs of \cref{tab:main_benchmarks}, the generators of Appearance Order and Object Rotation build no scene.
First, a generator sets the scene state $\mathbf{x}$, with the positions, sizes, and poses of the objects and cameras, and a walled room where the question needs one.
For questions about motion or order, an object or the camera moves over the frames of a clip.
Then, the generator poses the question $u$ of its capability.
On such a scene, the solver receives rendered views of objects in flat colors, and the same tool interfaces return outputs from its known scene state, without noise.
There, \op{ground} and \op{mark\_then\_judge} answer from the scene state, and \op{vqa} and \op{facing\_direction} return no answer.

A transformation $g$ changes the geometry $\mathbf{x}$ or the question $u$ of a scene $s$, and geometry determines the reference answer $\truth{g \cdot s}$ of the transformed scene (\cref{tab:checks}).
Scaling multiplies distances and keeps directions, reflection exchanges left and right, and permutation exchanges target and reference in $u$ while $\mathbf{x}$ stays fixed.

With a revision, the evolver can request a scene $s'$ that tests the changed step, naming a scene generator, the transformations, and the measurement conventions of its answer (\cref{sec:simspace}).
SimSpace computes the answers of $s'$ from its scene state, independently of the revision, so $s'$ can join the scenes of its schema as in \cref{eq:update}, whether or not we adopt the revision.

The harness evaluates $\wfprop$ on the initial scenes of its schema and on $s'$, each as built and under its transformations, and on up to three further scenes, as built or transformed, from those proposed earlier.
An answer counts as correct when it equals $\truth{g \cdot s}$, within the numerical tolerance of \cref{tab:schedule} for a number.
\Cref{eq:pass} checks whether a revision preserves correct answers on the evaluated SimSpace scenes.
Empirical validation assesses the revision on real visual inputs (\cref{sec:acceptance}).
When geometric feedback is enabled, adoption requires at least one valid scene comparison with a recorded pass by the default or current workflow; otherwise, we retain the current workflow.

\begin{samepage}
Let B lie to the right of A in a fixed camera frame.
Exchanging target and reference changes the correct answer from right to left.
A candidate that reuses the original displacement can execute successfully yet return right; when the default or current workflow passes this scene, \cref{eq:pass} rejects the revision.\par
\end{samepage}

We form the scene classes of \cref{tab:simspace_classes} after the runs of \cref{tab:main_benchmarks} by grouping the scenes that SimSpace builds in them.
\Cref{fig:simspace}a and \cref{fig:case_F1_simspace} illustrate the scenes that one query can lead to.

Visual unit testing, as in ViUniT~\citep{panagopoulou2025viunit}, evaluates visual programs using generated image--answer pairs.
SimSpace derives reference answers from known geometry and uses the scenes it retains in memory to test the revisions that follow.

\subsection{Workflow Revision Adoption}
\label{sec:appendix_acceptance}

\begin{table}[t]
  \centering
  \caption{\textbf{Settings of workflow adoption and revision attempts.}}
  \label{tab:schedule}
  \footnotesize
  \setlength{\tabcolsep}{3pt}
  \renewcommand{\arraystretch}{1.02}
  \newcommand{\SettingGroup}[1]{\multicolumn{2}{@{}>{\columncolor{TbGroupBg}[0pt][0pt]}l@{}}{\textit{#1}}}
  \begin{tabularx}{\columnwidth}{@{}>{\raggedright\arraybackslash}p{0.30\columnwidth}>{\raggedright\arraybackslash}X@{}}
    \toprule
    Setting & Value \\
    \midrule
    \SettingGroup{Adoption} \\
    \quad Validation Subset & Up to 10 queries, the same for each revision of the schema \\
    \quad Margin $m$ & 2 \\
    \SettingGroup{After Adoption} \\
    \quad Timing & Once, after an evolved workflow has answered 20 queries \\
    \quad Queries & Up to 5 fresh queries of the validation pool \\
    \quad Restoring $\wfbase$ & $\net(W_{\sigma}^{(k)}, \wfbase) \le -2$ \\
    \SettingGroup{Revision Attempts} \\
    \quad Warm-Up & At most 1 per schema \\
    \quad After the Warm-Up & On queries whose schema still uses $\wfbase$ or whose evolved workflow meets an execution problem, such as a missing answer \\
    \quad Budget & After the warm-up, at most 5 per benchmark and schema before an evolved workflow exists, 3 that reach empirical validation after it, and 2 per query \\
    \SettingGroup{Tolerances} \\
    \quad Numerical Answer & Within 10\,\% of $\truth{g \cdot s}$ for a distance, a size, or an area, and 5\,\% for other numbers \\
    \quad Comparison & Scores closer than 0.1 count as a tie in $\net$ \\
    \bottomrule
  \end{tabularx}
\end{table}

As \cref{eq:accept} requires, we compare a revision with $\wfbase$ and with the current workflow on the validation subset of its schema, under the settings and tolerances of \cref{tab:schedule}.
After the warm-up, we adopt a revision that adds program exemplars and leaves the instructions unchanged once it satisfies \cref{eq:pass}, since each exemplar is already a correct run of $\wfbase$ on a validation query.

An evolved workflow remains a conjecture, so once it has answered further queries, we revalidate it against $\wfbase$ on fresh queries of the validation pool.
When $\wfbase$ wins this comparison by the margin of \cref{tab:schedule}, we restore it until we adopt a later revision.

\subsection{Inference with Evolved Workflows}
\label{sec:appendix_serving}

For a query $q$ whose schema $\schema$ has an evolved workflow $W_{\sigma}^{(k)}$, we run both $W_{\sigma}^{(k)}$ and $\wfbase$ and select between their answers as follows.
Let $\Opsgeo \subset \Ops$ be the tools of \cref{tab:operators} that measure geometry, such as \op{reconstruct}, \op{distance}, and \op{ego\_motion}.
Let $\Opsof{W}{q}$ be the tools that the run of a workflow $W$ on $q$ has called when it ends with an answer, and the empty set otherwise.
A run makes a geometric measurement when $\Opsof{W}{q} \cap \Opsgeo \neq \emptyset$, and the answer to $q$ is
\begin{equation}
  \deployed{q} =
  \begin{cases}
    \ans{\wfbase}{q} & \text{if } \Opsof{\wfbase}{q} \cap \Opsgeo \neq \emptyset \text{ and} \\
                     & \phantom{\text{if }} \Opsof{W_{\sigma}^{(k)}}{q} \cap \Opsgeo = \emptyset, \\
    \ans{W_{\sigma}^{(k)}}{q} & \text{otherwise.}
  \end{cases}
  \label{eq:serve}
\end{equation}
We also return $\ans{\wfbase}{q}$ when the current answer is invalid, such as a missing answer.

\providecolor{TbGroupBg}{HTML}{EDEDE8}
\providecolor{TbMonoBg}{HTML}{DDEBD3}
\providecolor{TbMultiBg}{HTML}{EAEDCB}
\providecolor{TbVideoBg}{HTML}{F5EDCC}
\providecolor{TbFourDBg}{HTML}{E3E4DE}
\begin{table*}[!ht]
\centering
\caption{\textbf{Ablation of \SRSI{} on Gemma-4-31B.} Geo.\ FB: geometric feedback; Val.: empirical validation.}
\label{tab:ablation_compact}
\label{tab:ablation_all}
\begingroup
\footnotesize
\setlength{\tabcolsep}{2.8pt}
\renewcommand{\arraystretch}{1.06}
\renewcommand{\tbblock}[2]{\multicolumn{#1}{@{}>{\columncolor{TbGroupBg}[0pt][0pt]}l@{}}{\textit{#2}}}\setbox0=\hbox{\begin{tabular*}{\textwidth}{@{\extracolsep{\fill}}l cc *{10}{c}@{}}
\toprule
\multirow{2}{*}{Method} & \multirow{2}{*}{Geo.\ FB} & \multirow{2}{*}{Val.}
 & \multicolumn{3}{c}{\cellcolor{TbMonoBg}{\scriptsize\itshape Monocular 3D Cognition}}
 & \multicolumn{3}{c}{\cellcolor{TbMultiBg}{\scriptsize\itshape Multi-View Spatial Reasoning}}
 & \multicolumn{2}{c}{\cellcolor{TbVideoBg}{\scriptsize\itshape Video Spatial Intelligence}}
 & \cellcolor{TbFourDBg}{\scriptsize\itshape 4D Motion} & \multirow{2}{*}{Avg.} \\
\cmidrule(lr){4-6}\cmidrule(lr){7-9}\cmidrule(lr){10-11}\cmidrule(lr){12-12}
 & & & SPB. & View. & Omni. & Mind. & MMSI & SPAR & VSI-U & VSTI & DSI & \\
\midrule
No-tool & \tbna & \tbna & 55.5 & 51.5 & 50.3 & 58.3 & 37.3 & 56.0 & 49.1 & 57.2 & 43.6 & 51.0 \\
+\,Tools & \tbna & \tbna & 63.2 & 58.4 & 55.2 & 65.6 & 42.1 & 61.8 & 50.2 & 76.1 & 54.7 & 58.6 \\
Default & \tbno & \tbno & 66.7 & 61.9 & 57.8 & 72.3 & 46.8 & 63.6 & 50.5 & 78.2 & 60.9 & 62.1 \\
\tbblock{13}{Recursive Evolution}\\
\quad Empirical Validation & \tbno & \tbyes & 68.6 & 64.8 & 58.3 & 74.8 & 48.3 & 64.3 & 50.8 & 79.4 & 61.1 & 63.4 \\
\quad Geometric Feedback & \tbyes & \tbno & 72.1 & 68.8 & 58.6 & 77.1 & 53.4 & 66.0 & 52.3 & 82.5 & 64.8 & 66.2 \\
\quad \tboursname & \tbyes & \tbyes & \textbf{73.4} & \textbf{69.1} & \textbf{59.1} & \textbf{79.8} & \textbf{54.5} & \textbf{67.7} & \textbf{54.0} & \textbf{83.8} & \textbf{66.2} & \textbf{67.5} \\
\bottomrule
\end{tabular*}}\makebox[\textwidth][c]{\ifdim\wd0>\textwidth\resizebox{\textwidth}{!}{\box0}\else\box0\fi}
\endgroup
\end{table*}

\suppfloatstop
\section{Further Analysis of Harness Evolution}
\label{sec:appendix_analysis}
We first examine the gains from workflow revision and its feedback, then study experience reuse across tasks and tokens per query.

\subsection{Learning from Geometric Feedback}
\label{sec:appendix_ablation}
We compare the default harness with recursive evolution, then vary its evaluation signals (\cref{tab:ablation_all}).
No-tool uses the backbone directly; +\,Tools adds spatial tools with a simple prompt and a general workflow.
Default uses the same initial workflows, tools, and memory as \SRSI{}, while keeping workflows and memory fixed throughout evaluation.
It retains tool use and execution feedback within each query.

The three recursive variants share the initial workflows, tools, proposal experience, and proposal budget.
The initial experience includes correct default executions selected using validation labels; each variant subsequently retains feedback from its enabled checks.
The Geometric Feedback setting disables candidate empirical validation and subsequent revalidation.
Its post-adoption budget counts candidates that pass geometric feedback, using the same limit as in \cref{tab:schedule}.

\paragraph{Refinement improves on the initial harness.}
Enabling workflow revision and memory updates raises the average score from 62.1 to 67.5, with larger gains on ViewSpatial, MindCube, and MMSI.
This comparison measures the effect of enabling updates throughout evaluation; \cref{fig:self_improvement_failure}a compares default and adopted answers on a query subset within a Full run.

\paragraph{Geometric feedback supports refinement.}
Removing geometric feedback reduces the average score by 4.1 points, compared with 1.3 points when removing empirical validation.
Geometric feedback checks a revision's geometric computation on scenes with known answers, and empirical validation checks its effect on real visual inputs.

\paragraph{Adopted workflows undergo further revision.}
The evolver proposes further revisions to adopted workflows and adopts four updates across three workflow chains.
Three updates revise the procedure, while one adds exemplars.

\subsection{Experience Accumulation in Recursive Evolution}
\label{sec:appendix_experience}

We carry memory between benchmarks to examine how earlier experience affects subsequent tasks (\cref{tab:rsi_experience_fixed}).
Independent starts each benchmark from its initial memory and reuses the results of \cref{tab:main_benchmarks}.
Domain-wise and Interleaved carry adopted workflows, retained SimSpace scenes, and validation execution experience from one benchmark to the next.
We use Gemma-4-31B and the evaluation questions of \cref{sec:exp_setup} throughout.

\providecolor{RsiMuted}{HTML}{777777}
\providecolor{TbMonoBg}{HTML}{DDEBD3}
\providecolor{TbMultiBg}{HTML}{EAEDCB}
\providecolor{TbVideoBg}{HTML}{F5EDCC}
\providecolor{TbFourDBg}{HTML}{E3E4DE}
\providecolor{RsiAvgSep}{HTML}{BFC4BC}
\providecommand{\RsiAvgRule}{\kern.75pt}
\providecommand{\RsiUseBox}[1]{\leavevmode\hbox to\wd0{\rlap{\usebox0}\kern\dimexpr\wd0-#1-\tabcolsep-.75pt\relax
    {\color{RsiAvgSep}\vrule width .75pt
      height\dimexpr\ht0-\heavyrulewidth\relax
      depth\dimexpr\dp0-\heavyrulewidth\relax}\hss}}
\providecolor{RsiDomainTint}{HTML}{EAF0F7}
\providecolor{RsiDomainInk}{HTML}{49647E}
\providecolor{RsiInterleavedTint}{HTML}{E8F3EF}
\providecolor{RsiInterleavedInk}{HTML}{386B60}
\providecommand{\RsiGroup}[2]{{\color{#1}\itshape\rule[-2.2pt]{0pt}{11.4pt}#2}}
\providecommand{\RsiDomain}[1]{{\fontsize{6.8}{7.8}\selectfont\itshape\shortstack{#1}}}
\providecommand{\RsiScore}[2]{\mbox{#1\kern.3pt\raisebox{-1.25pt}{\fontsize{5.3}{6}\selectfont\color{RsiMuted}\(\pm\)#2}}}

\begin{table*}[t]
  \centering
  \caption{\textbf{Experience accumulation across recursion settings.}
  F and R denote forward and reverse order within each domain, and scores are mean $\pm$ std.\ over three runs.}
  \label{tab:rsi_experience_fixed}
  \begingroup
\fontsize{8}{9.4}\selectfont
\setlength{\tabcolsep}{1.8pt}
\renewcommand{\arraystretch}{1.02}
\setlength{\aboverulesep}{2pt}\setlength{\belowrulesep}{2pt}
\setbox0=\hbox{\begin{tabular}{@{}>{\raggedright\arraybackslash}m{118pt}*{9}{>{\centering\arraybackslash}m{33.4pt}}!{\RsiAvgRule}>{\centering\arraybackslash}m{33.4pt}@{}}
\toprule
\multirow{2}{*}{Recursion Setting}
 & \multicolumn{3}{c}{\cellcolor{TbMonoBg}\RsiDomain{Monocular 3D Cognition}}
 & \multicolumn{3}{c}{\cellcolor{TbMultiBg}\RsiDomain{Multi-View Spatial Reasoning}}
 & \multicolumn{2}{c}{\cellcolor{TbVideoBg}\RsiDomain{Video Spatial Intelligence}}
 & \cellcolor{TbFourDBg}\RsiDomain{4D Motion} & \multirow{2}{*}{Avg.} \\
\cmidrule(lr){2-4}\cmidrule(lr){5-7}\cmidrule(lr){8-9}\cmidrule(lr){10-10}
 & SPB. & View. & Omni. & Mind. & MMSI & SPAR & VSI-U & VSTI & DSI & \\
\midrule
Independent & \RsiScore{73.00}{0.32} & \RsiScore{69.40}{0.64} & \RsiScore{59.60}{0.90} & \RsiScore{79.40}{0.40} & \RsiScore{54.60}{0.46} & \RsiScore{67.30}{0.51} & \RsiScore{53.20}{0.68} & \RsiScore{84.50}{1.15} & \RsiScore{65.70}{0.45} & \RsiScore{67.40}{0.11} \\[1pt]
\addlinespace[2pt]\rowcolor{RsiDomainTint}\multicolumn{10}{c!{\RsiAvgRule}}{\RsiGroup{RsiDomainInk}{Domain-wise}} & \\[2pt]
{\color{RsiDomainInk}M3C\,\(\rightarrow\)\,MSR\,\(\rightarrow\)\,VSI\,\(\rightarrow\)\,4D\enspace(F)} & \RsiScore{73.02}{0.34} & \RsiScore{70.10}{1.04} & \RsiScore{\underline{59.73}}{0.21} & \RsiScore{80.10}{0.44} & \RsiScore{55.57}{1.14} & \RsiScore{\underline{69.08}}{0.10} & \RsiScore{53.71}{0.60} & \RsiScore{\textbf{86.21}}{0.79} & \RsiScore{66.93}{0.38} & \RsiScore{68.27}{0.31} \\[2pt]
{\color{RsiDomainInk}4D\,\(\rightarrow\)\,VSI\,\(\rightarrow\)\,MSR\,\(\rightarrow\)\,M3C\enspace(F)} & \RsiScore{72.98}{0.19} & \RsiScore{69.67}{0.99} & \RsiScore{\textbf{59.83}}{0.27} & \RsiScore{79.67}{1.12} & \RsiScore{55.03}{0.21} & \RsiScore{67.74}{0.22} & \RsiScore{52.25}{0.46} & \RsiScore{84.93}{0.65} & \RsiScore{65.27}{0.50} & \RsiScore{67.48}{0.33} \\[2pt]
{\color{RsiDomainInk}M3C\,\(\rightarrow\)\,MSR\,\(\rightarrow\)\,VSI\,\(\rightarrow\)\,4D\enspace(R)} & \RsiScore{73.91}{0.74} & \RsiScore{\underline{70.70}}{0.95} & \RsiScore{59.55}{0.63} & \RsiScore{\underline{80.63}}{0.42} & \RsiScore{\textbf{56.13}}{0.47} & \RsiScore{67.98}{0.25} & \RsiScore{53.82}{0.47} & \RsiScore{84.40}{0.53} & \RsiScore{\textbf{67.37}}{0.72} & \RsiScore{\underline{68.28}}{0.36} \\[2pt]
\addlinespace[2pt]\rowcolor{RsiInterleavedTint}\multicolumn{10}{c!{\RsiAvgRule}}{\RsiGroup{RsiInterleavedInk}{Interleaved}} & \\[2pt]
{\color{RsiInterleavedInk}Permutation \(\pi_{1}\)} & \RsiScore{\underline{74.14}}{0.61} & \RsiScore{\textbf{71.97}}{0.35} & \RsiScore{59.65}{0.44} & \RsiScore{79.63}{1.11} & \RsiScore{\underline{55.87}}{0.38} & \RsiScore{\textbf{69.60}}{0.42} & \RsiScore{\underline{54.21}}{0.36} & \RsiScore{\underline{85.90}}{0.62} & \RsiScore{\underline{66.97}}{1.80} & \RsiScore{\textbf{68.66}}{0.44} \\[2pt]
{\color{RsiInterleavedInk}Permutation \(\pi_{2}\)} & \RsiScore{\textbf{74.26}}{0.62} & \RsiScore{68.97}{0.65} & \RsiScore{59.65}{0.44} & \RsiScore{\textbf{80.77}}{0.59} & \RsiScore{54.70}{0.66} & \RsiScore{68.35}{0.41} & \RsiScore{53.30}{0.73} & \RsiScore{85.36}{0.42} & \RsiScore{64.97}{0.78} & \RsiScore{67.81}{0.40} \\[2pt]
{\color{RsiInterleavedInk}Permutation \(\pi_{3}\)} & \RsiScore{73.03}{0.15} & \RsiScore{70.40}{1.31} & \RsiScore{59.47}{0.40} & \RsiScore{79.00}{0.30} & \RsiScore{54.17}{0.21} & \RsiScore{66.43}{0.42} & \RsiScore{\textbf{54.54}}{0.61} & \RsiScore{85.09}{0.41} & \RsiScore{64.87}{0.23} & \RsiScore{67.44}{0.10} \\[2pt]
\bottomrule
\end{tabular}}
\RsiUseBox{33.4pt}
\endgroup

\end{table*}

\paragraph{Domain-wise orders.}
We abbreviate Monocular 3D Cognition as M3C, Multi-View Spatial Reasoning as MSR, Video Spatial Intelligence as VSI, and 4D Motion as 4D.
The first sequence follows the table header; the second reverses the domain order, and the third reverses the benchmark order within each domain.

\paragraph{Interleaved permutations.}
We generate benchmark permutations $\pi_1$, $\pi_2$, and $\pi_3$ using order seeds 42, 43, and 44, respectively.
Each permutation orders all benchmarks in one unified sequence, regardless of domain, and carries the evolving memory across it.

\begingroup
\setstretch{1.0}\setlength{\parskip}{2.25pt}
\raggedright
\noindent $\pi_1$: MindCube $\rightarrow$ \mbox{VSI-U} $\rightarrow$ \mbox{VSTI-Bench} $\rightarrow$ \mbox{MMSI-Bench} $\rightarrow$ \mbox{DSI-Bench} $\rightarrow$ \mbox{Omni3D-Bench} $\rightarrow$ \mbox{SPAR-Bench} $\rightarrow$ \mbox{SPBench} $\rightarrow$ ViewSpatial.\par
\noindent $\pi_2$: \mbox{VSI-U} $\rightarrow$ \mbox{DSI-Bench} $\rightarrow$ \mbox{VSTI-Bench} $\rightarrow$ \mbox{Omni3D-Bench} $\rightarrow$ MindCube $\rightarrow$ ViewSpatial $\rightarrow$ \mbox{SPAR-Bench} $\rightarrow$ \mbox{MMSI-Bench} $\rightarrow$ SPBench.\par
\noindent $\pi_3$: \mbox{MMSI-Bench} $\rightarrow$ \mbox{SPAR-Bench} $\rightarrow$ SPBench $\rightarrow$ \mbox{Omni3D-Bench} $\rightarrow$ \mbox{DSI-Bench} $\rightarrow$ MindCube $\rightarrow$ \mbox{VSTI-Bench} $\rightarrow$ ViewSpatial $\rightarrow$ \mbox{VSI-U}.\par
\endgroup

\paragraph{Repeated runs.}
We fix the evaluation questions using sampling seed 42.
We repeat each Domain-wise or Interleaved sequence three times, starting each repetition from the same initial memory.

\paragraph{Accumulated experience can benefit subsequent tasks.}
Domain-wise and Interleaved settings yield higher average scores than Independent, by up to 1.3 points.
SPAR-Bench occupies the same position in $\pi_1$ and $\pi_2$ but achieves different scores, suggesting that the benefit depends on the experience carried forward.

\subsection{Workflow Reuse and Inference Efficiency}
\label{sec:appendix_cost}
\begin{figure*}[t]
  \centering
  \includegraphics[width=\textwidth]{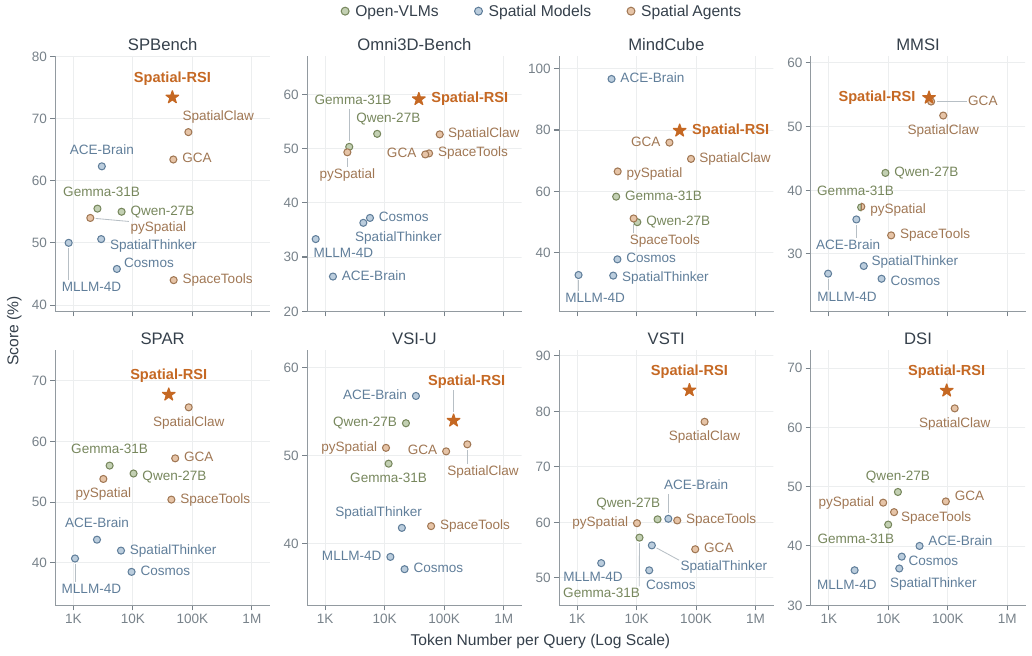}
  \caption{\textbf{Benchmark scores and tokens per query for each method.}
    ViewSpatial is shown in \cref{fig:baseline_comparison}c.}
  \label{fig:supp_cost}
\end{figure*}

For each method, we sum the input and output tokens of all model calls made to solve each query, then average over evaluation queries.
\SRSI achieves higher scores than SpatialClaw with fewer tokens per query (\cref{fig:supp_cost}).
In \cref{fig:supp_cost}, ACE-Brain has in-domain training on SPBench, MindCube, VSI-U, and VSTI-Bench (\cref{tab:main_benchmarks}).

\section{Evaluation Protocol and Validation Pool}
\label{sec:appendix_protocol}
We complete the setup of \cref{sec:exp_setup} with the sampling and scoring of the evaluation questions, the meta-categories of our analysis, and the validation pool.

\subsection{Benchmark Sampling and Scoring}
\label{sec:appendix_benchmarks}
Following SpatialClaw~\cite{cho2026spatialclaw}, we sample 1{,}000 questions with seed 42 from each benchmark containing more than 1{,}000 questions and use the full set otherwise.
All methods answer the same evaluation questions (\cref{tab:supp_benchmarks}).
For VSTI-Bench, the corrected release removes 306 questions, and we apply the same rule to the remaining 5{,}736.
We score each answer with the metric of its benchmark.
\Cref{tab:main_benchmarks} reports the mean and sample standard deviation of \SRSI over three runs on these evaluation questions (\cref{tab:supp_runs}).
In \cref{tab:backbone_ablation}, the unmarked rows are our runs on these questions, and the rows marked \textsuperscript{\S} come from the SpatialClaw paper, which uses the same sampling rule.

\providecolor{TbMonoBg}{HTML}{DDEBD3}
\providecolor{TbMultiBg}{HTML}{EAEDCB}
\providecolor{TbVideoBg}{HTML}{F5EDCC}
\providecolor{TbFourDBg}{HTML}{E3E4DE}
\begin{table*}[t]
\centering
\caption{\textbf{The benchmarks and their evaluation questions.}
Acc denotes accuracy, MRA mean relative accuracy, and VCI the MRA over the view-change axes of SPAR-Bench.}
\label{tab:supp_benchmarks}
\begingroup
\footnotesize
\setlength{\tabcolsep}{4pt}
\renewcommand{\arraystretch}{1.0}
\def\SuppBand#1#2{\multicolumn{5}{@{}>{\columncolor{#1}[0pt][0pt]}l@{}}{\textit{#2}}}\def\SuppHead#1#2{\begin{tabular}[b]{@{}r@{}}#1\\[-1pt]#2\end{tabular}}\begin{tabular*}{\textwidth}{@{\extracolsep{\fill}}l r r l l@{}}
\toprule
Benchmark & \SuppHead{Benchmark}{Size} & \SuppHead{Evaluation}{Questions} & Answer Form & Metric \\
\midrule
\SuppBand{TbMonoBg}{Monocular 3D Cognition}\\
\quad SPBench~\cite{li2026spatialladder} & 1{,}328 & 1{,}000 & Multiple Choice, Numerical & Acc + MRA \\
\quad ViewSpatial~\cite{li2025viewspatial} & 5{,}712 & 1{,}000 & Multiple Choice & Acc \\
\quad Omni3D-Bench~\cite{marsili2025visual} & 501 & 501 & Numerical, Short Text & Acc + MRA \\
\SuppBand{TbMultiBg}{Multi-View Spatial Reasoning}\\
\quad MindCube~\cite{yin2025mindcube} & 21{,}154 & 1{,}000 & Multiple Choice & Acc \\
\quad MMSI-Bench~\cite{yang2025mmsi} & 1{,}000 & 1{,}000 & Multiple Choice & Acc \\
\quad SPAR-Bench~\cite{zhang2025from} & 7{,}211 & 1{,}000 & Multiple Choice, Numerical & Acc + MRA + VCI \\
\SuppBand{TbVideoBg}{Video Spatial Intelligence}\\
\quad VSI-U~\cite{brown2025shortcuts} & 2{,}362 & 1{,}000 & Multiple Choice, Numerical & Acc + MRA \\
\quad VSTI-Bench~\cite{fan2025vlm} & 5{,}736 & 1{,}000 & Multiple Choice, Numerical & Acc + MRA \\
\SuppBand{TbFourDBg}{4D Motion}\\
\quad DSI-Bench~\cite{zhang2025dsibench} & 7{,}076 & 1{,}000 & Multiple Choice & Acc \\
\midrule
Total & & 8{,}501 & & \\
\bottomrule
\end{tabular*}
\endgroup
\end{table*}

\subsection{Meta-Categories}
\label{sec:appendix_meta}
In \cref{fig:baseline_comparison}, we group the question types of the benchmarks into meta-categories (\cref{tab:supp_meta_categories}).
Each of the 8{,}501 evaluation questions belongs to one meta-category.

\begin{table*}[t]
\centering
\caption{\textbf{The meta-categories of \cref{fig:baseline_comparison} and the benchmark question types they group.}}
\label{tab:supp_meta_categories}
\begingroup
\footnotesize
\setlength{\tabcolsep}{6pt}
\renewcommand{\arraystretch}{1.0}
\begin{tabularx}{\textwidth}{@{}l r >{\raggedright\arraybackslash}X@{}}
\toprule
Meta-Category & Questions & Benchmark Question Types \\
\midrule
Camera Motion & 972 & \textit{MMSI-Bench}: Motion (Cam.), MSR; \textit{SPAR-Bench}: \texttt{view\_change\_infer}, \texttt{camera\_motion\_infer}; \textit{VSTI-Bench}: \texttt{camera\_movement\_direction}, \texttt{camera\_displacement}; \textit{DSI-Bench}: Cam: Dynamic Scene, Cam: Static Scene \\
\addlinespace[0.5pt]
Multi-View Reasoning & 1{,}185 & \textit{MindCube}: Among, Around, Rotation; \textit{MMSI-Bench}: MSR; \textit{SPAR-Bench}: \texttt{spatial\_imagination} \\
\addlinespace[0.5pt]
Relative Direction & 2{,}537 & \textit{SPBench}: \texttt{object\_rel\_direction}; \textit{ViewSpatial}: All Tasks; \textit{Omni3D-Bench}; \textit{MMSI-Bench}: Positional Relationship, MSR; \textit{SPAR-Bench}: \texttt{obj\_spatial\_relation}; \textit{VSI-U}: \texttt{object\_rel\_direction}; \textit{VSTI-Bench}: \texttt{obj\_obj\_relative\_pos} \\
\addlinespace[0.5pt]
Size Estimation & 1{,}061 & \textit{SPBench}: \texttt{object\_size\_estimation}; \textit{Omni3D-Bench}; \textit{MMSI-Bench}: Attribute (Meas.), MSR; \textit{VSI-U}: \texttt{object\_size\_estimation}, \texttt{room\_size\_estimation} \\
\addlinespace[0.5pt]
Spatial Counting & 282 & \textit{SPBench}: \texttt{object\_counting}; \textit{Omni3D-Bench}; \textit{MMSI-Bench}: MSR; \textit{VSI-U}: \texttt{object\_counting} \\
\addlinespace[0.5pt]
Metric Distance & 1{,}429 & \textit{SPBench}: \texttt{object\_abs\_distance}, \texttt{object\_rel\_distance}; \textit{Omni3D-Bench}; \textit{MMSI-Bench}: MSR; \textit{SPAR-Bench}: \texttt{depth\_prediction}, \texttt{distance\_prediction}, \texttt{distance\_infer\_center}; \textit{VSI-U}: \texttt{object\_abs\_distance}, \texttt{object\_rel\_distance}; \textit{VSTI-Bench}: \texttt{camera\_obj\_abs\_dist}, \texttt{camera\_obj\_rel\_dist} \\
\addlinespace[0.5pt]
Object Motion & 635 & \textit{Omni3D-Bench}; \textit{MMSI-Bench}: Motion (Obj.), MSR; \textit{DSI-Bench}: Obj: Moving Cam, Obj: Static Cam, Obj-Cam Distance, Obj-Cam Orientation \\
\addlinespace[0.5pt]
Temporal Reasoning & 163 & \textit{MMSI-Bench}: MSR; \textit{VSI-U}: \texttt{obj\_appearance\_order} \\
\addlinespace[0.5pt]
Spatial Planning & 66 & \textit{MMSI-Bench}: MSR; \textit{VSI-U}: \texttt{route\_planning} \\
\addlinespace[0.5pt]
Action Affordance & 31 & \textit{Omni3D-Bench} \\
\addlinespace[0.5pt]
Visual Recognition & 83 & \textit{Omni3D-Bench}; \textit{MMSI-Bench}: Attribute (Appr.) \\
\addlinespace[0.5pt]
Visual Correspondence & 57 & \textit{MMSI-Bench}: MSR; \textit{SPAR-Bench}: \texttt{position\_matching} \\
\midrule
Total & 8{,}501 & \\
\bottomrule
\end{tabularx}
\endgroup
\end{table*}

\subsection{Validation Pool}
\label{sec:appendix_validation}
Empirical validation tests a revision on labeled questions about real images and videos, which we draw from a validation pool.
The pool is disjoint from the evaluation questions of all benchmarks.
It draws on the benchmark questions that we do not use for evaluation and on other public datasets with compatible question templates (\cref{tab:supp_validation_pool}), and we exclude every evaluation question when we build it.
Within each benchmark, validation and evaluation use disjoint scenes for the same question type, but different question types may share scenes.
For each schema, we draw a validation subset of up to ten questions from the pool (\cref{sec:acceptance}).
As in a standard validation set, the labels of the pool guide adoption, and the labels of the evaluation questions serve only for scoring.

\ColumnFloatsStart[t]{table*}
\providecolor{TbPoolBg}{HTML}{ECEDE6}
\begin{table}[t]
\centering
\caption{\textbf{Sources of the validation pool.} The pool is disjoint from all evaluation questions.}
\label{tab:supp_validation_pool}
\begingroup
\footnotesize
\setlength{\tabcolsep}{4pt}
\renewcommand{\arraystretch}{1.0}
\def\SuppBand#1#2{\multicolumn{2}{@{}>{\columncolor{#1}[0pt][0pt]}l@{}}{\textit{#2}}}\begin{tabular*}{\columnwidth}{@{\extracolsep{\fill}}l r@{}}
\toprule
Source & Questions \\
\midrule
\SuppBand{TbPoolBg}{Benchmark Questions Not Used for Evaluation}\\
\quad MindCube & 1{,}101 \\
\quad SPAR-Bench & 683 \\
\quad ViewSpatial & 422 \\
\quad DSI-Bench & 377 \\
\quad VSI-U & 371 \\
\quad VSTI-Bench & 135 \\
\quad SPBench & 2 \\
\SuppBand{TbPoolBg}{Other Public Datasets}\\
\quad SpatialLadder-26k & 1{,}769 \\
\quad VSI-590K & 1{,}194 \\
\quad OST-Bench & 755 \\
\quad Ego3D-Bench & 638 \\
\quad MuirBench & 116 \\
\quad Argoverse 2 (Template Questions) & 58 \\
\quad BLINK & 53 \\
\midrule
Total & 7{,}674 \\
\bottomrule
\end{tabular*}
\endgroup
\end{table}

\begin{table}
  \centering
\caption{\textbf{Multiple runs of \SRSI{} averaged in \cref{tab:main_benchmarks}.} The \SRSI{} scores for Gemma-4-31B in \cref{tab:backbone_ablation,tab:ablation,tab:ablation_all} and \cref{fig:supp_cost} use Run~1.}
\label{tab:supp_runs}
\begingroup
\footnotesize
\setlength{\tabcolsep}{1.5pt}
\renewcommand{\arraystretch}{1.0}
\begin{tabular*}{\columnwidth}{@{\extracolsep{\fill}}l rrrrrrrrr r@{}}
\toprule
 & SPB. & View. & Omni. & Mind. & MMSI & SPAR & VSI-U & VSTI & DSI & Avg. \\
\midrule
Run 1 & 73.4 & 69.1 & 59.1 & 79.8 & 54.5 & 67.7 & 54.0 & 83.8 & 66.2 & 67.5 \\
Run 2 & 72.9 & 70.1 & 60.6 & 79.0 & 54.2 & 67.4 & 53.0 & 83.8 & 65.7 & 67.4 \\
Run 3 & 72.8 & 68.9 & 59.0 & 79.3 & 55.1 & 66.7 & 52.7 & 85.8 & 65.3 & 67.3 \\
\midrule
Mean & 73.0 & 69.4 & 59.6 & 79.4 & 54.6 & 67.3 & 53.2 & 84.5 & 65.7 & 67.4 \\
\bottomrule
\end{tabular*}
\endgroup

  \par\vspace{20pt}
  \captionsetup{type=table}
  \centering
\caption{\textbf{Backbones of \SRSI.}}
\label{tab:supp_backbones}
\begingroup
\footnotesize
\setlength{\tabcolsep}{4pt}
\renewcommand{\arraystretch}{1.12}
\begin{tabular*}{\columnwidth}{@{\extracolsep{\fill}}l c r@{}}
\toprule
Backbone & Precision & Context \\
\midrule
Gemma-4-31B~\cite{gemma4} & BF16 & 262{,}144 \\
Qwen3.6-27B~\cite{qwen3.6-27b} & FP8 & 262{,}144 \\
Qwen3.6-35B-A3B~\cite{qwen36_35b_a3b} & FP8 & 262{,}144 \\
Qwen3.5-122B-A10B~\cite{qwen3.5} & FP8 & 262{,}144 \\
\bottomrule
\end{tabular*}
\endgroup

\end{table}
\ColumnFloatsStop

\setlength{\textfloatsep}{10pt plus 2pt minus 4pt}\setlength{\floatsep}{8pt plus 2pt minus 2pt}
\section{More Details of Experimental Settings}
\label{sec:appendix_setup}
We detail the settings behind \cref{sec:exp_setup}, from the model configuration and the baseline implementations to the solver and evolver prompts.

\subsection{Model Configuration}
\label{sec:appendix_models}
\Cref{tab:supp_backbones} lists the backbones of \SRSI with their precision and context length.
Within each experimental setting, the solver and evolver use the same backbone model.
We serve each backbone with vLLM at temperature 0.6.
Following SpatialClaw~\cite{cho2026spatialclaw}, the solver receives images with a long edge of at most 768 pixels and at most 32 frames per question.

\subsection{Baseline Implementations}
\label{sec:appendix_baselines}
We run the spatial agents of \cref{tab:main_benchmarks} with Gemma-4-31B as their backbone, so the comparison is between harnesses on the same model.
Each agent keeps its own prompts, tools, and reasoning loop, and answers the same evaluation questions as \SRSI.
The SpatialClaw paper~\cite{cho2026spatialclaw} also reports Gemma-4-31B, SpaceTools, pySpatial, and SpatialClaw on eight of our benchmarks.
Our scores are close to the reported ones, with a mean absolute difference of 1.8 points.

\subsection{Solver and Evolver Prompts}
\label{sec:appendix_prompts}
\begingroup
\arxivtablefont
\providecolor{SPrBack}{HTML}{F8F9FA}
\providecolor{SPrRim}{HTML}{D6D9DE}
\providecolor{SPrBar}{HTML}{ECEEF2}
\providecolor{SPrInk}{HTML}{1B1F24}
\providecolor{SPrSolver}{HTML}{3A3F47}
\providecolor{SPrEvolver}{RGB}{185,121,26}
\providecolor{SPrAccent}{HTML}{A3430F}
\providecommand{\SPrCode}[1]{{\fontsize{7.5}{9.5}\selectfont\ttfamily\frenchspacing #1}}
\providecommand{\SPrSlot}[1]{\mbox{\fontsize{7.5}{9.5}\selectfont\ttfamily\color{SPrAccent}\{#1\}}}
\providecommand{\SPrSep}{\hspace{0.7em}}
\providecommand{\SPrField}[2]{\par\noindent{\setlength{\fboxsep}{2.2pt}\textcolor{#1}{\rule[\dimexpr-\dp\strutbox-\fboxsep\relax]{2pt}{\dimexpr\ht\strutbox+\dp\strutbox+2\fboxsep\relax}}\colorbox{SPrBar}{\parbox{\dimexpr\linewidth-2pt-2\fboxsep\relax}{\strut\hspace{2pt}{\fontsize{7.4}{9.2}\selectfont\sffamily\bfseries #2}}}}\par\nobreak\vspace{1.5pt}}
\providecommand{\SPrPart}[1]{\par\vspace{2.2pt}\noindent\textbf{#1.}\hspace{0.5em}\ignorespaces}
\providecommand{\SPrItem}[1]{\par\vspace{0.8pt}\noindent\hangindent=0.85em\hangafter=1 \makebox[0.85em][l]{\raisebox{0.2ex}{\tiny\textbullet}}#1\par}
\providecommand{\SPrGap}{\par\vspace{3.5pt}}
\makeatletter
\@ifundefined{c@suppprompt}{\newcounter{suppprompt}}{}
\makeatother
\tcbset{SPrBox/.style={enhanced, colback=SPrBack, colframe=SPrRim, boxrule=0.5pt, arc=2pt, boxsep=0pt,
    left=5.5pt, right=5.5pt, top=5pt, bottom=5pt, before skip=0pt, after skip=0pt, valign=top,
    equal height group=SPrPair, fuzzy shadow={0pt}{-1.1pt}{0pt}{0.9pt}{black!22},
    fontupper=\fontsize{8}{9.2}\selectfont\color{SPrInk},
    before upper={\fontencoding{T1}\selectfont\raggedright\hyphenpenalty=10000 \exhyphenpenalty=10000 \parindent=0pt\parskip=0pt}}}
\providecommand{\SuppPromptSolverBox}{\begin{tcolorbox}[SPrBox]
\SPrField{SPrSolver}{System Message}
\SPrPart{Role}You answer one spatial question about a video, multiple views or a single image. In each step you reason briefly, then write \emph{one} program. The harness runs it, and the next message tells you what it printed, the error if it raised one and the tools that returned no output.
\SPrPart{Tools}
\SPrItem{\SPrCode{ops}: the spatial tools, specified below.}
\SPrItem{\SPrCode{ops.vqa(images, question)}: a free-form visual query.}
\SPrItem{\SPrCode{show(image)}: look at an image, a crop or a plot yourself.}
\SPrItem{\SPrCode{answer(value, unit=None)}: your final answer.}
\SPrPart{Rules}
\SPrItem{Read the task statement: what is measured, the reference frame, the roles (target, reference), the convention and the answer format.}
\SPrItem{A direction, a distance, a depth, a size, a count within a distance, a speed or a motion in 3D is \emph{computed} with the tools: segment the objects, reconstruct the frames they are on and read the quantity. It is never judged from how the image looks and never from \SPrCode{ops.vqa} queries alone.}
\SPrItem{Left and right of a person, an animal or a vehicle are \emph{its} left and right: when it faces the camera, they are mirrored in the image.}
\SPrItem{When a measured and a visual reading can disagree, get both and settle the disagreement before answering.}
\SPrPart{Conventions}
\SPrItem{Reconstructions are metric (meters), right-handed, with +Y up; the first camera looks along $-$Z.}
\SPrItem{The view that the question names as its reference sets the camera frame: find its frame index and pass it to \SPrCode{ops.reference\_frame}.}
\SPrPart{Tool Specifications}\SPrSlot{tool specifications}
\SPrPart{Evolved Workflow}Start from the workflow of the schema: call its tools where the procedure says, and deviate only when what you observe in \emph{this} question says otherwise. \SPrSlot{evolved workflow}
\SPrGap
\SPrField{SPrSolver}{User Messages}
\SPrPart{Question}\SPrSlot{visual input}\SPrSep \SPrSlot{question}\SPrSep \SPrSlot{task statement and procedure}
\SPrPart{Execution Feedback}\SPrSlot{execution feedback}
\end{tcolorbox}\SPrCaption{fig:supp_prompt_solver}{\textbf{Solver prompt.} The harness fills in the fields in braces, and the Evolved Workflow part appears for a schema that has one.}}

\providecolor{SPrBack}{HTML}{F8F9FA}
\providecolor{SPrRim}{HTML}{D6D9DE}
\providecolor{SPrBar}{HTML}{ECEEF2}
\providecolor{SPrInk}{HTML}{1B1F24}
\providecolor{SPrSolver}{HTML}{3A3F47}
\providecolor{SPrEvolver}{RGB}{185,121,26}
\providecolor{SPrAccent}{HTML}{A3430F}
\providecommand{\SPrCode}[1]{{\fontsize{7.5}{9.5}\selectfont\ttfamily\frenchspacing #1}}
\providecommand{\SPrSlot}[1]{\mbox{\fontsize{7.5}{9.5}\selectfont\ttfamily\color{SPrAccent}\{#1\}}}
\providecommand{\SPrSep}{\hspace{0.7em}}
\providecommand{\SPrField}[2]{\par\noindent{\setlength{\fboxsep}{2.2pt}\textcolor{#1}{\rule[\dimexpr-\dp\strutbox-\fboxsep\relax]{2pt}{\dimexpr\ht\strutbox+\dp\strutbox+2\fboxsep\relax}}\colorbox{SPrBar}{\parbox{\dimexpr\linewidth-2pt-2\fboxsep\relax}{\strut\hspace{2pt}{\fontsize{7.4}{9.2}\selectfont\sffamily\bfseries #2}}}}\par\nobreak\vspace{1.5pt}}
\providecommand{\SPrPart}[1]{\par\vspace{2.2pt}\noindent\textbf{#1.}\hspace{0.5em}\ignorespaces}
\providecommand{\SPrItem}[1]{\par\vspace{0.8pt}\noindent\hangindent=0.85em\hangafter=1 \makebox[0.85em][l]{\raisebox{0.2ex}{\tiny\textbullet}}#1\par}
\providecommand{\SPrGap}{\par\vspace{3.5pt}}
\makeatletter
\@ifundefined{c@suppprompt}{\newcounter{suppprompt}}{}
\makeatother
\tcbset{SPrBox/.style={enhanced, colback=SPrBack, colframe=SPrRim, boxrule=0.5pt, arc=2pt, boxsep=0pt,
    left=5.5pt, right=5.5pt, top=5pt, bottom=5pt, before skip=0pt, after skip=0pt, valign=top,
    equal height group=SPrPair, fuzzy shadow={0pt}{-1.1pt}{0pt}{0.9pt}{black!22},
    fontupper=\fontsize{8}{9.2}\selectfont\color{SPrInk},
    before upper={\fontencoding{T1}\selectfont\raggedright\hyphenpenalty=10000 \exhyphenpenalty=10000 \parindent=0pt\parskip=0pt}}}
\providecommand{\SuppPromptEvolverBox}{\begin{tcolorbox}[SPrBox]
\SPrField{SPrEvolver}{System Message}
\SPrPart{Role}You are the evolver: you write the workflow of the schema.
\SPrGap
\SPrField{SPrEvolver}{User Message}
\SPrPart{Task}The solver answers every question of this schema: at each step it writes \emph{one} program that calls the tools below and reads its output, until it calls \SPrCode{answer(...)}. The tool set is fixed: you write no tool.
\SPrPart{Workflow Format}The solver starts every question of this schema from the workflow. A workflow has these parts.
\SPrItem{\emph{Procedure}: the tools to call, in order; what is checked before the answer; the alternatives when a call returns no output or raises an error.}
\SPrItem{\emph{Conventions}: the reference frame, the measurement defaults, units and rounding, and how a measured value maps to an option.}
\SPrItem{\emph{Exemplars}: whole programs of the correct runs shown below, copied verbatim or with renamed variables, never invented.}
\par\vspace{0.8pt}The workflow serves \emph{every} later question of the schema: never name an object, a room, a scene, a dataset or an identifier.
\SPrPart{Revision}The current workflow is printed below with the record of the run that started this attempt. Write the \emph{next} revision: keep what works; change the procedure, the conventions or the exemplars where the record shows that the workflow breaks; propose a scene that tests the convention or the step you changed.
\SPrPart{Inputs}\SPrSlot{schema}\SPrSep \SPrSlot{tool specifications}\SPrSep \SPrSlot{current workflow}\SPrSep \SPrSlot{run record}
\SPrPart{Proposed Scene}Propose at most one SimSpace scene. A scene is data: a scene generator, a convention and the transformations to apply. SimSpace builds the scene and computes every reference answer. The convention changes the reference answer, not the question text, so the workflow must \emph{read} the convention in the task statement. \SPrSlot{scene generators} The transformations are identity (always), scaling (distances $\times$1.5), reflection (left and right flipped) and permutation (target and reference exchanged).
\SPrPart{Reply Format}Return \emph{one} JSON object and nothing else, with the procedure, the conventions, the exemplars and the proposed scene.
\SPrPart{Experience}\SPrSlot{correct runs of the default workflow}
\end{tcolorbox}\SPrCaption{fig:supp_prompt_evolver}{\textbf{Evolver prompt.} The Proposed Scene part appears for a schema with scene generators, and \SPrSlot{scene generators} also lists what a convention can set and a summary of its scenes.}}
\begin{figure*}[t]
\noindent\begin{minipage}[t]{\arxivcolumnwidth}\vspace{0pt}\refstepcounter{suppprompt}\SuppPromptSolverBox\end{minipage}\hfill
\begin{minipage}[t]{\arxivcolumnwidth}\vspace{0pt}\refstepcounter{suppprompt}\SuppPromptEvolverBox\end{minipage}
\end{figure*}

\endgroup
To show what each role receives, we provide both prompts as condensed templates.

\paragraph{Solver Prompt.}
In Prompt~\ref{fig:supp_prompt_solver}, the system message states the role, rules and conventions, then lists the tool specifications (\cref{sec:appendix_tools}).
The user messages supply the question with the task statement and procedure of the default workflow (\cref{sec:appendix_schemas}), then the execution feedback.

\paragraph{Evolver Prompt.}
In Prompt~\ref{fig:supp_prompt_evolver}, the user message requests a revision.
It states the format of a workflow and of a proposed scene, then supplies the schema, the tool specifications, the current workflow, the run record and correct runs of the default workflow.
When a revision is rejected, the next request also carries its geometric feedback and the outcome of its empirical validation.

\subsection{Tool Specifications}
\label{sec:appendix_tools}
\input{appendix/text/text_D4_tools}

\section{Failure Analysis Protocol}
\label{sec:appendix_failure}
To estimate the sources of error, we draw a stratified random sample of 120 of the 2{,}524 incorrect answers of \SRSI.
Each stratum pairs a benchmark with the way a run ends, and we allocate the 120 answers in proportion to stratum size.
Two model annotators then read the full record of each run and label the sampled answer independently (Cohen's $\kappa = 0.84$), and an adjudicator decides where they differ.
Their rubric follows the error analyses of pySpatial~\cite{luo2026pySpatial} and SpatialClaw~\cite{cho2026spatialclaw}.
We weight each label by the number of incorrect answers it represents in its stratum to estimate the shares reported in \cref{tab:supp_failure_categories}.

\begin{table}[!ht]
  \centering
\captionsetup{justification=raggedright}
\caption{\textbf{Estimated error-category shares \mbox{from stratified sampling.}}}
\label{tab:supp_failure_categories}
\begingroup
\footnotesize
\setlength{\tabcolsep}{4pt}
\renewcommand{\arraystretch}{1.18}
\begin{tabularx}{\columnwidth}{@{}l>{\raggedright\arraybackslash}Xr@{}}
\toprule
Category & Definition & Share \\
\midrule
Perception Error & The scene is perceived incorrectly. & 57.9\% \\
Program Error & The program computes the wrong quantity. & 31.5\% \\
Execution Error & No program result reaches the answer. & 6.9\% \\
Response Error & The answer departs from the program result. & 3.7\% \\
\bottomrule
\end{tabularx}
\endgroup

\end{table}

\onecolumn
\begingroup
\arxivcasestudyspacing
\par
\definecolor{cbInk}{HTML}{1B1F24}\definecolor{cbInkB}{HTML}{3A3F47}\definecolor{cbMut}{HTML}{5F6672}
\definecolor{cbGrey}{HTML}{7B818C}
\definecolor{cbPrev}{HTML}{7B818C}\definecolor{cbEvo}{RGB}{185,121,26}
\definecolor{cbBandEvo}{HTML}{FBF1DF}
\definecolor{cbBandSim}{HTML}{EEF3F9}\definecolor{cbBandOut}{HTML}{ECEEF2}
\definecolor{cbKeyNew}{HTML}{FBDCC8}\definecolor{cbKeyOld}{HTML}{E3E7EC}\definecolor{cbBox}{HTML}{F8F9FA}
\definecolor{cbtxt}{HTML}{2B2F36}\definecolor{cbstr}{HTML}{5B8A3C}\definecolor{cbnum}{HTML}{9A5B13}
\definecolor{cbcall}{HTML}{2F5DA8}
\definecolor{cbout}{HTML}{3A3F47}
\definecolor{cbevo}{HTML}{6B4A12}\definecolor{cbsim}{HTML}{24476B}
\definecolor{cbTagFail}{HTML}{FCE8E5}\definecolor{cbFail}{HTML}{C8372A}
\newcommand{\cbfont}{\fontsize{6.2}{6.6}\selectfont\ttfamily}
\newcommand{\cbsetup}{\arxivtablefont\cbfont\offinterlineskip\parindent=0pt\parskip=0pt}
\newtcolorbox{casebox}{enhanced, noparskip, colback=cbBox, frame hidden, boxrule=0pt, arc=2pt,
  boxsep=0pt, left=6pt, right=6pt, top=5pt, bottom=6pt,
  fuzzy shadow={0.5pt}{-1.4pt}{0.6pt}{0.55pt}{black!50}}
\definecolor{cbRim}{HTML}{D6D9DE}
\newtcolorbox{caseboxT}{enhanced, noparskip, colback=white, colframe=cbRim, boxrule=0.5pt, arc=4pt,
  boxsep=0pt, left=5.5pt, right=5.5pt, top=4.5pt, bottom=5.5pt,
  fuzzy shadow={0pt}{-1.1pt}{0pt}{0.9pt}{black!22}}
\newcommand{\cbfontT}{\fontsize{6.5}{7}\selectfont\ttfamily}
\newcommand{\cbsetupT}{\arxivtablefont\cbfontT\offinterlineskip\parindent=0pt\parskip=0pt\let\cbfont\cbfontT}
\newcommand{\cbtitle}[2]{\hbox to \linewidth{\rule[-2.5pt]{0pt}{10pt}\fontsize{8}{9}\selectfont\sffamily\bfseries
  \textcolor{cbInkB}{#1}\hfill{\fontsize{6.6}{9}\selectfont\mdseries\itshape\textcolor{cbMut}{#2}}}\vspace{3pt}}
\newbox\cbS\newbox\cbL\newbox\cbR\newbox\cbX
\newdimen\cbAvail\newdimen\cbOver\newdimen\cbH\newdimen\cbT\newdimen\cbW\newdimen\cbFull
\newif\ifcbTwo\newif\ifcbFirst
\newlength{\cbMinPart}\setlength{\cbMinPart}{100pt}
\newlength{\cbMinTail}\setlength{\cbMinTail}{60pt}
\newcommand{\cbMinShare}{0.30}
\newif\ifcbShareRule \cbShareRulefalse
\newcommand{\cbok}{\penalty0\relax}
\def\cbFlowTitle{}\def\cbFlowNote{}
\newcommand{\cbflowstart}[3]{\par\cbSrlfalse\cbCapfalse\def\cbFlowTitle{#2}\def\cbFlowNote{#3}\def\cbtmpa{#1}\def\cbtmpb{two}\ifx\cbtmpa\cbtmpb\cbTwotrue\else\cbTwofalse\fi
  \cbW=\linewidth\advance\cbW-12pt\relax\ifcbTwo\advance\cbW-11pt\relax\divide\cbW2\relax\fi
  \setbox\cbS=\vbox\bgroup\hsize=\cbW\linewidth=\cbW\ifcbTwo\cbsetup\else\cbsetupT\fi}
\newcommand{\cbflowstop}{\egroup\cbFirsttrue\cbflowloop}
\newif\ifcbSrl\newif\ifcbCap\newbox\cbC\newdimen\cbCapH
\newcommand{\cbpartbox}[1]{\ifcbSrl\begin{srllisting}#1\end{srllisting}\else
  \ifcbTwo\begin{casebox}\ifx\cbFlowTitle\empty\else\cbtitle{\cbFlowTitle\ifcbFirst\else\ (continued)\fi}{\cbFlowNote}\fi#1\end{casebox}\else
  \begin{caseboxT}\ifx\cbFlowTitle\empty\else\cbtitle{\cbFlowTitle\ifcbFirst\else\ (continued)\fi}{\cbFlowNote}\fi#1\end{caseboxT}\fi\fi}
\newcommand{\cbroom}{\ifdim\pagegoal=\maxdimen\cbAvail=\textheight\else\cbAvail=\pagegoal\advance\cbAvail-\pagetotal
  \advance\cbAvail-\pagedepth\fi\advance\cbAvail-\cbOver}
\newcommand{\cbwhole}{\ifcbTwo\cbT=\ht\cbS\advance\cbT\dp\cbS\divide\cbT2\relax\cbbalstep\else
  \setbox\cbL=\vbox{\unvcopy\cbS}\cbH=\ht\cbL\advance\cbH\dp\cbL\fi}
\def\cbbalstep{\setbox\cbX=\copy\cbS\setbox\cbL=\vsplit\cbX to\cbT\setbox\cbL=\vbox{\unvbox\cbL}\cbH=\ht\cbX\advance\cbH\dp\cbX
  \ifdim\cbH>\cbT\advance\cbT1pt\relax\expandafter\cbbalstep\else
  \setbox\cbR=\vbox{\unvbox\cbX}\cbH=\ht\cbL\advance\cbH\dp\cbL
  \ifdim\cbH<\ht\cbR\cbH=\ht\cbR\fi\fi}
\newcommand{\cbcut}{\setbox\cbX=\copy\cbS\setbox\cbL=\vsplit\cbX to\cbAvail\ifcbTwo\setbox\cbR=\vsplit\cbX to\cbAvail\fi
  \cbH=\ht\cbX\advance\cbH\dp\cbX\ifcbTwo\divide\cbH2\relax\fi
  \ifdim\cbH>0pt\relax\ifdim\cbH<\cbMinTail\advance\cbAvail-\cbMinTail\advance\cbAvail\cbH
    \setbox\cbX=\copy\cbS\setbox\cbL=\vsplit\cbX to\cbAvail\ifcbTwo\setbox\cbR=\vsplit\cbX to\cbAvail\fi\fi\fi
  \setbox\cbS=\box\cbX\setbox\cbL=\vbox{\unvbox\cbL}\ifcbTwo\setbox\cbR=\vbox{\unvbox\cbR}\fi}
\newcommand{\cbemit}{\cbH=\ht\cbL\advance\cbH\dp\cbL\ifcbTwo\ifdim\cbH<\ht\cbR\cbH=\ht\cbR\fi\fi
  \cbpartbox{\ifcbTwo\hbox{\vbox to\cbH{\unvbox\cbL\vss}\hskip11pt\relax\vbox to\cbH{\unvbox\cbR\vss}}\else\box\cbL\fi}\par}
\def\cbflowloop{\par\penalty0\relax
  {\splittopskip=0pt\splitmaxdepth=\maxdimen\vbadness=10000
   \setbox\cbX=\vbox{\hsize=\linewidth\cbpartbox{\hbox{}}}\global\cbOver=\ht\cbX\global\advance\cbOver\dp\cbX
   \global\advance\cbOver4pt\relax}\cbFull=\textheight\advance\cbFull-\cbOver
  \splittopskip=0pt\splitmaxdepth=\maxdimen\vbadness=10000
  \cbroom\cbwhole\ifcbCap\advance\cbH\cbCapH\fi
  \ifdim\cbH>\cbAvail
    \cbT=\cbH\cbT=\cbMinShare\cbT
    \ifdim\cbAvail<\cbMinPart\newpage\cbroom\else
      \ifcbShareRule\ifcbFirst\ifdim\cbAvail<\cbT\ifdim\cbH<\cbFull\newpage\cbroom\fi\fi\fi\fi\fi
  \fi
  \ifdim\cbH>\cbAvail
    \ifcbCap\cbT=\cbH\advance\cbT-\cbCapH\ifdim\cbT>\cbAvail\else\cbAvail=\cbT\advance\cbAvail-\cbMinTail\fi\fi
    \cbcut\cbemit\newpage\cbFirstfalse\expandafter\cbflowloop
  \else\cbemit\ifcbCap\nobreak\box\cbC\par\cbCapfalse\fi\fi}
\newcommand{\cbfigure}[3]{\par\penalty0\relax\noindent\begin{minipage}{\linewidth}\captionsetup{type=figure}\arxivtablefont\centering
  #1\caption{#2}\label{#3}\end{minipage}\par\vspace{7pt}}
\newcommand{\cbneed}[1]{\par\penalty0\relax\ifdim\pagegoal=\maxdimen\else\cbT=\pagegoal\advance\cbT-\pagetotal
  \ifdim\cbT<#1\relax\newpage\fi\fi}
\definecolor{fcKw}{HTML}{6C5B9E}
\def\fcnone{none}
\newcommand{\fcgap}{\vskip4pt}
\newlength{\fpGut}\setlength{\fpGut}{64pt}
\newcommand{\fpLabel}[1]{{\fontsize{6}{8}\selectfont\sffamily\textcolor{cbGrey}{\MakeUppercase{#1}}}}
\newcommand{\fpkern}{\kern1.5pt}
\newcommand{\fpCode}[4]{\def\fcb{#2}\hbox to\linewidth{\fontsize{8}{9.5}\selectfont\rule[-2.7pt]{0pt}{9.5pt}\makebox[\fpGut][l]{\raisebox{0.6pt}{\fpLabel{#1}}}\ifx\fcb\fcnone\else\rlap{\hskip-2pt\textcolor{#2}{\rule[-2.7pt]{\dimexpr\linewidth-\fpGut+2pt\relax}{9.5pt}}}\fi
  \makebox[8pt][l]{#3}{\ttfamily #4}\hss}}
\newcommand{\fpBlock}[2]{\vbox{\kern1.5pt\hbox to\linewidth{\parbox[t]{\fpGut}{\vspace{0pt}\raggedright\fpLabel{#1}}\parbox[t]{\dimexpr\linewidth-\fpGut\relax}{\vspace{0pt}#2}}\kern0pt}}
\newcommand{\fpBlockS}[2]{\vbox{\kern1.5pt\hbox to\linewidth{\parbox[t]{\fpGut}{\vspace{\dimexpr\fboxsep+1.7pt\relax}\raggedright\fpLabel{#1}}\parbox[t]{\dimexpr\linewidth-\fpGut\relax}{\vspace{0pt}#2}}\kern0pt}}
\newcommand{\fpStrip}[3]{\colorbox{#1}{\parbox{\dimexpr\linewidth-2\fboxsep\relax}{\fontsize{8}{9.5}\selectfont\textcolor{#2}{#3}}}}
\newcommand{\fpReason}[1]{{\fontsize{8.5}{10.2}\selectfont\rmfamily\itshape\textcolor{cbMut}{#1}\par}}
\newcommand{\fpEvo}[1]{\colorbox{cbBandEvo}{\parbox{\dimexpr\linewidth-2\fboxsep\relax}{\fontsize{8.5}{10.2}\selectfont\rmfamily\itshape\textcolor{cbevo}{#1}}}}
\newcommand{\fpPlain}[1]{{\fontsize{8.5}{10.2}\selectfont\rmfamily\textcolor{cbInk}{#1}\par}}
\newcommand{\fpAns}[1]{{\fontsize{8.5}{10}\selectfont\sffamily\bfseries\textcolor{cbInk}{#1}\par}}
\newcommand{\fpCard}[2]{\vbox{\kern3pt\hbox to\linewidth{\rule[-2.5pt]{0pt}{11pt}{\fontsize{8.5}{10}\selectfont\sffamily\bfseries\itshape\textcolor{#1}{#2}}\hss}}\nobreak}
\newcommand{\fpStep}[2]{\vbox{\kern2pt\hbox to\linewidth{\rule[-2.5pt]{0pt}{11pt}{\fontsize{8.5}{10}\selectfont\sffamily\bfseries\textcolor{cbInkB}{#1#2}}\hss}}\nobreak}
\definecolor{srltxt}{HTML}{2B2F36}
\definecolor{srlell}{HTML}{9AA0A8}
\definecolor{srlold}{HTML}{6D737D}
\definecolor{srlgut}{HTML}{7B818C}
\definecolor{srladdmark}{RGB}{196,82,26}
\definecolor{srlhead}{HTML}{5F6672}
\newlength{\srlcw}\newlength{\srlrowh}\newlength{\srlrowd}\newlength{\srlgut}\newlength{\srlmark}
\newcommand{\srlfont}{\fontsize{8}{9.5}\selectfont\ttfamily}
\newcommand{\srlgutfont}{\fontsize{6.5}{9.5}\selectfont\sffamily}
\newcommand{\srlsetup}[1]{\srlfont\settowidth{\srlcw}{x}\setlength{\srlrowh}{9.5pt}\setlength{\srlrowd}{2.7pt}\setlength{\srlgut}{#1}\setlength{\srlmark}{2.5\srlcw}\offinterlineskip\parindent=0pt\parskip=0pt}
\newcommand{\srlstrut}{\rule[-\srlrowd]{0pt}{\srlrowh}}
\newcommand{\srlell}{\makebox[3\srlcw][l]{\fontfamily{ptm}\selectfont\ldots}}
\newcommand{\srlrowB}[4]{\hbox to \linewidth{\srlstrut
  \makebox[\srlgut][r]{\srlgutfont\textcolor{srlgut}{#1}\hspace*{3pt}}\srlbandB{#2}\makebox[\srlmark][l]{#3}#4\hss}}
\newcommand{\srlbandB}[1]{}
\newcommand{\srlplus}{\hspace*{0.5\srlcw}\textcolor{srladdmark}{\sffamily\bfseries +}}
\newcommand{\srlminus}{}
\newcommand{\srlhead}[2]{\hbox to \linewidth{\rule[-\srlrowd]{0pt}{\dimexpr\srlrowh+2pt\relax}\hspace*{\srlgut}\makebox[\srlmark][l]{}{\fontsize{8.5}{10}\selectfont\sffamily\bfseries #2}\hss}}
\newcommand{\srlsub}[1]{\vbox{\vskip3.5pt\hbox to \linewidth{\srlstrut\hspace*{\srlgut}\hspace*{\srlmark}{\rmfamily\scshape\fontsize{8.5}{9.5}\selectfont\textcolor{srladdmark}{#1}}\hss}}}
\newtcolorbox{srllisting}{enhanced, noparskip, colback=white, colframe=\srlrim, boxrule=0.5pt, arc=4pt,
  boxsep=0pt, left=6pt, right=6pt, top=5pt, bottom=5pt,
  fuzzy shadow={0pt}{-1.1pt}{0pt}{0.9pt}{black!22}}
\def\srlrim{cbRim}\definecolor{srlAdopRim}{HTML}{E2A98F}

\setlength{\multicolsep}{4pt}
\renewcommand{\cbMinShare}{0.30}
\setlength{\cbMinPart}{68pt}
\cbneed{492pt}

\section{Case Studies of Workflow Evolution}
\label{sec:appendix_cases}

\begin{multicols}{2}
A workflow can improve by adding a missing comparison or removing an unnecessary computation.
The following cases show the scenes that SimSpace builds for one query, how revisions add, remove, or replace steps, the errors that remain, and a comparison with spatial agents.
\end{multicols}

\subsection{Representing Spatial Relations in SimSpace}
\label{sec:case_simspace}
\cbfigure{\includegraphics[width=\linewidth]{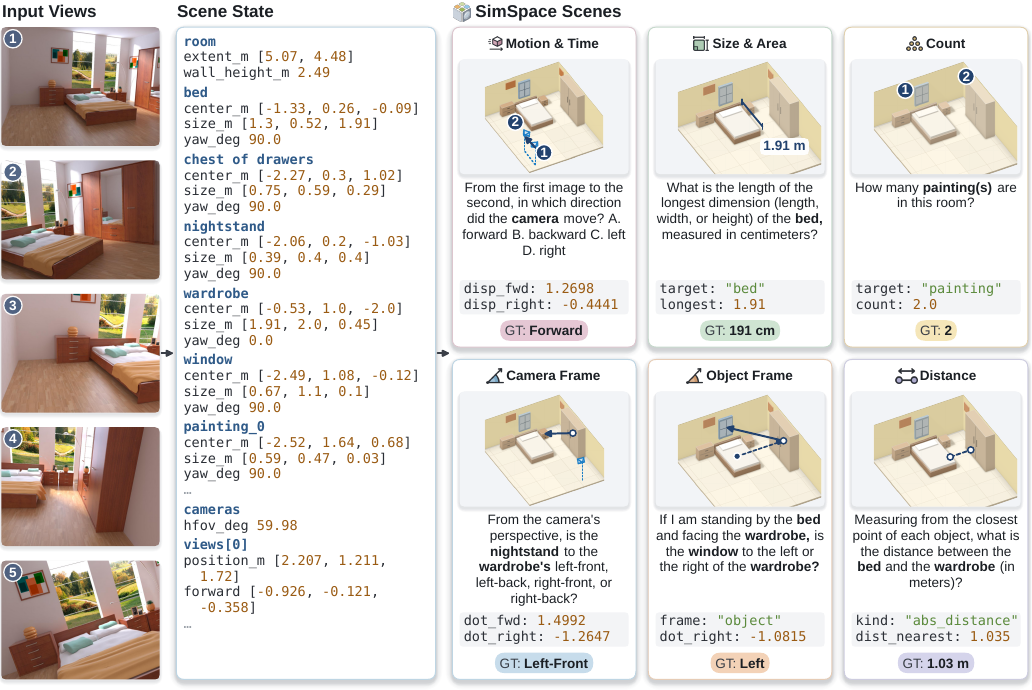}}{\textbf{Representing spatial relations in SimSpace.} A scene state specifies object and camera positions, sizes, and poses for a room based on the input views. SimSpace poses questions about this geometry and computes their reference answers (GT) from the same state.}{fig:case_F1_simspace}
\begingroup
\renewcommand{\fcgap}{\vskip 7pt}
\renewcommand{\fpkern}{\kern 2pt}
\cbflowstart{one}{}{}
\fpCode{Scene State}{none}{}{\textcolor{cbtxt}{room\ \ extent\char95{}m\ [\textcolor{cbnum}{5.07},\ \textcolor{cbnum}{4.48}]\ \ wall\char95{}height\char95{}m\ \textcolor{cbnum}{2.49}}}
\cbok
\fpCode{}{none}{}{\textcolor{cbtxt}{bed\ \ \ \ \ \ \ \ \ \ \ \ \ \ center\char95{}m\ [\textcolor{cbnum}{-1.33},\ \textcolor{cbnum}{0.26},\ \textcolor{cbnum}{-0.09}]\ size\char95{}m\ [\textcolor{cbnum}{1.3},\ \textcolor{cbnum}{0.52},\ \textcolor{cbnum}{1.91}]\ yaw\char95{}deg\ \textcolor{cbnum}{90.0}}}
\cbok
\fpCode{}{none}{}{\textcolor{cbtxt}{chest\ of\ drawers\ center\char95{}m\ [\textcolor{cbnum}{-2.27},\ \textcolor{cbnum}{0.3},\ \textcolor{cbnum}{1.02}]\ size\char95{}m\ [\textcolor{cbnum}{0.75},\ \textcolor{cbnum}{0.59},\ \textcolor{cbnum}{0.29}]\ yaw\char95{}deg\ \textcolor{cbnum}{90.0}}}
\cbok
\fpCode{}{none}{}{\textcolor{cbtxt}{nightstand\ \ \ \ \ \ \ center\char95{}m\ [\textcolor{cbnum}{-2.06},\ \textcolor{cbnum}{0.2},\ \textcolor{cbnum}{-1.03}]\ size\char95{}m\ [\textcolor{cbnum}{0.39},\ \textcolor{cbnum}{0.4},\ \textcolor{cbnum}{0.4}]\ yaw\char95{}deg\ \textcolor{cbnum}{90.0}}}
\cbok
\fpCode{}{none}{}{\textcolor{cbtxt}{wardrobe\ \ \ \ \ \ \ \ \ center\char95{}m\ [\textcolor{cbnum}{-0.53},\ \textcolor{cbnum}{1.0},\ \textcolor{cbnum}{-2.0}]\ size\char95{}m\ [\textcolor{cbnum}{1.91},\ \textcolor{cbnum}{2.0},\ \textcolor{cbnum}{0.45}]\ yaw\char95{}deg\ \textcolor{cbnum}{0.0}}}
\cbok
\fpCode{}{none}{}{\textcolor{cbtxt}{window\ \ \ \ \ \ \ \ \ \ \ center\char95{}m\ [\textcolor{cbnum}{-2.49},\ \textcolor{cbnum}{1.08},\ \textcolor{cbnum}{-0.12}]\ size\char95{}m\ [\textcolor{cbnum}{0.67},\ \textcolor{cbnum}{1.1},\ \textcolor{cbnum}{0.1}]\ yaw\char95{}deg\ \textcolor{cbnum}{90.0}}}
\cbok
\fpCode{}{none}{}{\textcolor{cbtxt}{painting\char95{}0\ \ \ \ \ \ \ center\char95{}m\ [\textcolor{cbnum}{-2.52},\ \textcolor{cbnum}{1.64},\ \textcolor{cbnum}{0.68}]\ size\char95{}m\ [\textcolor{cbnum}{0.59},\ \textcolor{cbnum}{0.47},\ \textcolor{cbnum}{0.03}]\ yaw\char95{}deg\ \textcolor{cbnum}{90.0}}}
\cbok
\fpCode{}{none}{}{\textcolor{cbtxt}{painting\char95{}1\ \ \ \ \ \ \ center\char95{}m\ [\textcolor{cbnum}{-2.21},\ \textcolor{cbnum}{1.53},\ \textcolor{cbnum}{-2.23}]\ size\char95{}m\ [\textcolor{cbnum}{0.45},\ \textcolor{cbnum}{0.48},\ \textcolor{cbnum}{0.03}]\ yaw\char95{}deg\ \textcolor{cbnum}{0.0}}}
\cbok
\fpCode{}{none}{}{\textcolor{cbtxt}{cameras\ \ \textcolor{cbnum}{5}\ views\ \ W\char95{}px\ \textcolor{cbnum}{320}\ \ H\char95{}px\ \textcolor{cbnum}{240}\ \ fx\ \textcolor{cbnum}{277.244}\ \ fy\ \textcolor{cbnum}{276.936}\ \ hfov\char95{}deg\ \textcolor{cbnum}{59.98}}}
\cbok
\fpCode{}{none}{}{\textcolor{cbtxt}{views[\textcolor{cbnum}{0}]\ \ position\char95{}m\ [\textcolor{cbnum}{2.207},\ \textcolor{cbnum}{1.211},\ \textcolor{cbnum}{1.72}]\ \ forward\ [\textcolor{cbnum}{-0.926},\ \textcolor{cbnum}{-0.121},\ \textcolor{cbnum}{-0.358}]}}
\cbok
\fpCode{}{none}{}{\textcolor{cbtxt}{views[\textcolor{cbnum}{1}]\ \ position\char95{}m\ [\textcolor{cbnum}{0.876},\ \textcolor{cbnum}{1.022},\ \textcolor{cbnum}{1.68}]\ \ forward\ [\textcolor{cbnum}{-0.583},\ \textcolor{cbnum}{-0.112},\ \textcolor{cbnum}{-0.804}]}}
\cbok
\fpCode{}{none}{}{\textcolor{cbtxt}{{\fontfamily{ptm}\selectfont\ldots}}}
\cbok
\fpCode{}{none}{}{\textcolor{cbtxt}{views[\textcolor{cbnum}{3}]\ \ position\char95{}m\ [\textcolor{cbnum}{2.119},\ \textcolor{cbnum}{1.238},\ \textcolor{cbnum}{-1.175}]\ \ forward\ [\textcolor{cbnum}{-0.939},\ \textcolor{cbnum}{-0.295},\ \textcolor{cbnum}{-0.178}]}}
\cbok
\fpCode{}{none}{}{\textcolor{cbtxt}{{\fontfamily{ptm}\selectfont\ldots}}}
\fcgap
\fpStep{}{Motion \& Time $\cdot$ From the first image to the second, in \ldots{}}
\nobreak
\fpCode{Task}{none}{}{\textcolor{cbtxt}{kind\ \textcolor{cbstr}{\char34{}camera\char95{}motion\char34{}}}}
\cbok
\fpCode{Quantities}{none}{}{\textcolor{cbtxt}{disp\char95{}fwd\ \textcolor{cbnum}{1.2698}\ \ disp\char95{}right\ \textcolor{cbnum}{-0.4441}\ \ disp\char95{}up\ \textcolor{cbnum}{-0.1882}\ \ dist\ \textcolor{cbnum}{1.3453}\ \ yaw\char95{}deg\ \textcolor{cbnum}{-32.9252}}}
\cbok
\fpCode{GT}{none}{}{\textcolor{cbtxt}{Forward}}
\fcgap
\fpStep{}{Size \& Area $\cdot$ What is the length of the longest dimension \ldots{}}
\nobreak
\fpCode{Task}{none}{}{\textcolor{cbtxt}{kind\ \textcolor{cbstr}{\char34{}size\char34{}}\ \ target\ \textcolor{cbstr}{\char34{}bed\char34{}}\ \ unit\ \textcolor{cbstr}{\char34{}cm\char34{}}}}
\cbok
\fpCode{Quantities}{none}{}{\textcolor{cbtxt}{size\char95{}x\ \textcolor{cbnum}{1.3}\ \ size\char95{}y\ \textcolor{cbnum}{0.52}\ \ size\char95{}z\ \textcolor{cbnum}{1.91}\ \ longest\ \textcolor{cbnum}{1.91}\ \ height\ \textcolor{cbnum}{0.52}\ \ footprint\ \textcolor{cbnum}{2.483}\ }}
\nobreak
\fpCode{}{none}{}{\textcolor{cbtxt}{\ \ \ \ volume\ \textcolor{cbnum}{1.2912}}}
\cbok
\fpCode{GT}{none}{}{\textcolor{cbtxt}{\textcolor{cbnum}{191}\ cm}}
\fcgap
\fpStep{}{Count $\cdot$ How many painting(s) are in this room?}
\nobreak
\fpCode{Task}{none}{}{\textcolor{cbtxt}{kind\ \textcolor{cbstr}{\char34{}count\char34{}}\ \ target\ \textcolor{cbstr}{\char34{}painting\char34{}}\ \ count\char95{}scope\ \textcolor{cbstr}{\char34{}all\char34{}}}}
\cbok
\fpCode{Quantities}{none}{}{\textcolor{cbtxt}{count\ \textcolor{cbnum}{2.0}\ \ count\char95{}scene\ \textcolor{cbnum}{2.0}\ \ min\char95{}visible\char95{}px\ \textcolor{cbnum}{584.0}\ \ count\char95{}room\ \textcolor{cbnum}{2.0}}}
\cbok
\fpCode{GT}{none}{}{\textcolor{cbtxt}{\textcolor{cbnum}{2}}}
\fcgap
\fpStep{}{Camera Frame $\cdot$ From the camera's perspective, is the nightstand to \ldots{}}
\nobreak
\fpCode{Task}{none}{}{\textcolor{cbtxt}{kind\ \textcolor{cbstr}{\char34{}rel\char95{}direction\char34{}}\ \ target\ \textcolor{cbstr}{\char34{}nightstand\char34{}}\ \ reference\ \textcolor{cbstr}{\char34{}wardrobe\char34{}}\ \ frame\ \textcolor{cbstr}{\char34{}camera\char34{}}\ }}
\nobreak
\fpCode{}{none}{}{\textcolor{cbtxt}{\ \ \ \ partition\ \textcolor{cbstr}{\char34{}quadrant\char34{}}}}
\cbok
\fpCode{Quantities}{none}{}{\textcolor{cbtxt}{dot\char95{}fwd\ \textcolor{cbnum}{1.4992}\ \ dot\char95{}right\ \textcolor{cbnum}{-1.2647}\ \ dot\char95{}up\ \textcolor{cbnum}{-0.8}\ \ dist\char95{}3d\ \textcolor{cbnum}{1.9804}}}
\cbok
\fpCode{GT}{none}{}{\textcolor{cbtxt}{Left-Front}}
\fcgap
\fpStep{}{Object Frame $\cdot$ If I am standing by the bed and \ldots{}}
\nobreak
\fpCode{Task}{none}{}{\textcolor{cbtxt}{kind\ \textcolor{cbstr}{\char34{}rel\char95{}direction\char34{}}\ \ target\ \textcolor{cbstr}{\char34{}window\char34{}}\ \ reference\ \textcolor{cbstr}{\char34{}wardrobe\char34{}}\ \ extra\ [\textcolor{cbstr}{\char34{}bed\char34{}},}}
\nobreak
\fpCode{}{none}{}{\textcolor{cbtxt}{\ \ \ \ \textcolor{cbstr}{\char34{}wardrobe\char34{}}]\ \ frame\ \textcolor{cbstr}{\char34{}object\char34{}}\ \ partition\ \textcolor{cbstr}{\char34{}halfplane\char34{}}}}
\cbok
\fpCode{Quantities}{none}{}{\textcolor{cbtxt}{dot\char95{}fwd\ \textcolor{cbnum}{-2.4912}\ \ dot\char95{}right\ \textcolor{cbnum}{-1.0815}\ \ dot\char95{}up\ \textcolor{cbnum}{0.08}\ \ dist\char95{}3d\ \textcolor{cbnum}{2.7171}}}
\cbok
\fpCode{GT}{none}{}{\textcolor{cbtxt}{Left}}
\fcgap
\fpStep{}{Distance $\cdot$ Measuring from the closest point of each object, \ldots{}}
\nobreak
\fpCode{Task}{none}{}{\textcolor{cbtxt}{kind\ \textcolor{cbstr}{\char34{}abs\char95{}distance\char34{}}\ \ target\ \textcolor{cbstr}{\char34{}bed\char34{}}\ \ reference\ \textcolor{cbstr}{\char34{}wardrobe\char34{}}\ \ anchor\ \textcolor{cbstr}{\char34{}nearest\char95{}point\char34{}}\ \ unit}}
\nobreak
\fpCode{}{none}{}{\textcolor{cbtxt}{\ \ \ \ \textcolor{cbstr}{\char34{}m\char34{}}}}
\cbok
\fpCode{Quantities}{none}{}{\textcolor{cbtxt}{dist\char95{}3d\ \textcolor{cbnum}{1.035}\ \ dist\char95{}centroid\ \textcolor{cbnum}{2.199}\ \ dist\char95{}nearest\ \textcolor{cbnum}{1.035}\ \ dist\char95{}xz\ \textcolor{cbnum}{2.0708}}}
\cbok
\fpCode{GT}{none}{}{\textcolor{cbtxt}{\textcolor{cbnum}{1.03}\ m}}
\cbflowstop

\medskip

\cbneed{344pt}\subsection{Refining a Workflow through Geometric Comparison}
\label{sec:case_revisions}
\cbfigure{\includegraphics[width=\linewidth]{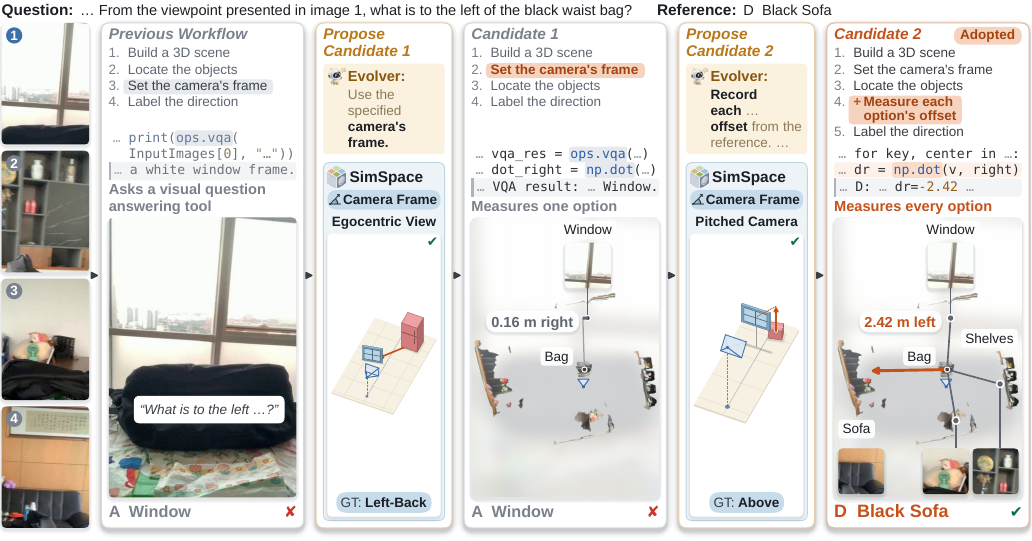}}{\textbf{Refining a workflow through geometric comparison.} On a MindCube validation query, Candidate~1 adds a measurement of the window in the specified camera frame. Candidate~2 builds on Candidate~1 and measures each option for comparison, yielding the correct answer. The agent adopts the combined changes in a single empirical validation decision.}{fig:case_F2d_two_revisions}
\cbflowstart{one}{}{}
\fpCard{cbPrev}{Previous Workflow}
\fcgap
\nobreak
\fpStep{}{Ask a visual question answering tool}
\nobreak
\fpBlock{Reasoning}{\fpReason{I will use VQA to confirm what is to the left of the black waist bag in image 1.}}
\fpkern
\nobreak
\fpCode{Program}{cbKeyOld}{}{\textcolor{cbtxt}{\textcolor{cbcall}{print}(ops.\textcolor{cbcall}{vqa}(InputImages[\textcolor{cbnum}{0}],\ \textcolor{cbstr}{\char34{}What\ is\ to\ the\ left\ of\ the\ black\ waist\ bag\ in\ this}}}
\nobreak
\fpCode{}{cbKeyOld}{}{\textcolor{cbtxt}{\ \ \ \ \textcolor{cbstr}{image?\char34{}}))}}
\nobreak
\fpBlockS{Output}{\fpStrip{cbBandOut}{cbout}{{\ttfamily To\ the\ left\ of\ the\ black\ waist\ bag\ is\ its\ strap\ and\ buckle,\ and\ further\ left\ is\ a}\\{\ttfamily \ \ \ \ white\ window\ frame.}}}
\fpkern
\cbok
\fpBlock{}{\fpAns{Answer: A  Window \ding{55}}}
\fpkern
\fcgap
\fpCard{cbEvo}{Evolver $\cdot$ Propose Candidate 1}
\nobreak
\fpBlockS{Evolver}{\fpEvo{Use the specified camera's frame. \ldots{}}}
\fpkern
\nobreak
\fpBlockS{Geometric Feedback}{\fpStrip{cbBandSim}{cbsim}{{\sffamily Camera Frame $\cdot$ Egocentric View $\cdot$ Candidate 1 Left-Back $\cdot$ GT Left-Back \ding{51}}}}
\fpkern
\fcgap
\fpCard{cbPrev}{Candidate 1}
\fcgap
\nobreak
\fpStep{}{Ask a visual question answering tool}
\nobreak
\fpCode{Program}{none}{}{\textcolor{cbtxt}{vqa\char95{}res\ =\ ops.\textcolor{cbcall}{vqa}(InputImages[\textcolor{cbnum}{0}],\ \textcolor{cbstr}{\char34{}What\ is\ to\ the\ left\ of\ the\ black\ waist\ bag\ in\ this}}}
\nobreak
\fpCode{}{none}{}{\textcolor{cbtxt}{\ \ \ \ \textcolor{cbstr}{image?\ {\fontfamily{ptm}\selectfont\ldots}\char34{}})}}
\cbok
\fpCode{}{none}{}{\textcolor{cbtxt}{{\fontfamily{ptm}\selectfont\ldots}}}
\nobreak
\fpBlockS{Output}{\fpStrip{cbBandOut}{cbout}{{\ttfamily VQA\ result:\ To\ the\ left\ of\ the\ black\ waist\ bag\ is\ a\ Window.}}}
\fpkern
\cbok
\fpStep{\ding{174}\enspace }{Locate the objects}
\nobreak
\fpBlock{Reasoning}{\fpReason{To be precise, I will get the centroids of the bag and the window in image 1}}
\fpkern
\nobreak
\fpCode{Program}{none}{}{\textcolor{cbtxt}{window\char95{}center\ =\ ops.\textcolor{cbcall}{fuse\char95{}centroid}(window\char95{}seg,\ recon)}}
\cbok
\fpCode{}{none}{}{\textcolor{cbtxt}{{\fontfamily{ptm}\selectfont\ldots}}}
\cbok
\fpStep{\ding{173}\enspace }{Set the camera's frame}
\nobreak
\fpCode{Program}{cbKeyNew}{}{\textcolor{cbtxt}{ref\char95{}frame\ =\ ops.\textcolor{cbcall}{reference\char95{}frame}(\textcolor{cbstr}{\char34{}camera\char34{}},\ recon,\ frame=\textcolor{cbnum}{0})}}
\cbok
\fpCode{}{none}{}{\textcolor{cbtxt}{{\fontfamily{ptm}\selectfont\ldots}}}
\cbok
\fpStep{\ding{175}\enspace }{Label the direction}
\nobreak
\fpCode{Program}{none}{}{\textcolor{cbtxt}{dot\char95{}right\ =\ np.\textcolor{cbcall}{dot}(vec\char95{}bag\char95{}to\char95{}window,\ right)}}
\nobreak
\fpBlockS{Output}{\fpStrip{cbBandOut}{cbout}{{\ttfamily Bag\ to\ Window:\ dot\char95{}fwd={\fontfamily{ptm}\selectfont\ldots},\ dot\char95{}right=0.1574{\fontfamily{ptm}\selectfont\ldots}}}}
\fpkern
\cbok
\fpBlock{}{\fpAns{Answer: A  Window \ding{55}}}
\fpkern
\fcgap
\fpCard{cbEvo}{Evolver $\cdot$ Propose Candidate 2}
\nobreak
\fpBlockS{Evolver}{\fpEvo{Record each option's mask frame, position and offset from the reference. \ldots{}}}
\fpkern
\nobreak
\fpBlockS{Geometric Feedback}{\fpStrip{cbBandSim}{cbsim}{{\sffamily Camera Frame $\cdot$ Pitched Camera $\cdot$ Candidate 2 Above $\cdot$ GT Above \ding{51}}}}
\fpkern
\fcgap
\fpCard{srladdmark}{Candidate 2 $\cdot$ Adopted}
\fcgap
\nobreak
\fpStep{\ding{173}\enspace }{Set the camera's frame}
\nobreak
\fpCode{Program}{none}{}{\textcolor{cbtxt}{ref\char95{}frame\ =\ ops.\textcolor{cbcall}{reference\char95{}frame}(\textcolor{cbstr}{\char34{}camera\char34{}},\ recon,\ frame=\textcolor{cbnum}{0})}}
\cbok
\fpCode{}{none}{}{\textcolor{cbtxt}{{\fontfamily{ptm}\selectfont\ldots}}}
\cbok
\fpStep{\textcolor{srladdmark}{$+$}\,\ding{175}\enspace }{Measure each option's offset}
\nobreak
\fpCode{Program}{none}{}{\textcolor{cbtxt}{\textcolor{fcKw}{for}\ key,\ center\ \textcolor{fcKw}{in}\ options\char95{}centers.\textcolor{cbcall}{items}():}}
\cbok
\fpCode{}{none}{}{\textcolor{cbtxt}{{\fontfamily{ptm}\selectfont\ldots}}}
\cbok
\fpCode{}{cbKeyNew}{}{\textcolor{cbtxt}{\ \ \ \ \ \ \ \ dr\ =\ np.\textcolor{cbcall}{dot}(v,\ right)}}
\cbok
\fpStep{\ding{176}\enspace }{Label the direction}
\nobreak
\fpCode{Program}{none}{}{\textcolor{cbtxt}{{\fontfamily{ptm}\selectfont\ldots}}}
\cbok
\fpCode{}{none}{}{\textcolor{cbtxt}{\ \ \ \ \ \ \ \ label\ =\ ops.\textcolor{cbcall}{label\char95{}direction}(df,\ dr,\ convention=TaskSpec[\textcolor{cbstr}{\char34{}convention\char34{}}])}}
\nobreak
\fpBlockS{Output}{\fpStrip{cbBandOut}{cbout}{{\ttfamily Option\ A:\ df=1.51,\ dr=0.16,\ label=right-front}\\{\ttfamily Option\ B:\ df=-1.53,\ dr=0.24,\ label=right-back}\\{\ttfamily Option\ C:\ df=-0.50,\ dr=1.66,\ label=right-back}\\{\ttfamily Option\ D:\ df=0.02,\ dr=-2.42,\ label=inconclusive}}}
\fpkern
\cbok
\fpBlock{}{\fpAns{Answer: D  Black Sofa \ding{51}}}
\fpkern
\cbflowstop

\endgroup
\medskip

\cbneed{568pt}\subsection{Workflow Before and After Revision}
\label{sec:appendix_listings}
\begin{multicols}{2}
The case at the bottom of \cref{fig:case_study_simspace_classes} follows in full. \cref{fig:listing_diff} shows the workflow of its schema before and after the revision, and the box below it presents one complete run of the adopted workflow.
\end{multicols}

\setbox\cbX=\vbox{\noindent\begin{minipage}{\linewidth}\captionsetup{type=figure}
\def\srlrim{cbRim}
\begin{srllisting}
\srlsetup{14.0pt}
\srlhead{\srlminus}{\textcolor{srlhead}{Previous Workflow}}
\srlrowB{}{del}{\srlminus}{\textcolor{srlold}{-{}~practice:~an~object~the~question~ties~to~a~drawn~marker~(a~coloured~point,~box,~arrow,~label}}
\srlrowB{}{del}{\srlminus}{\textcolor{srlell}{~~\srlell{}}}
\srlrowB{}{del}{\srlminus}{\textcolor{srlold}{-{}~the~rel\char95{}direction~chain:~reconstruct~\char123{}\char34{}frames\char34{}:~\char34{}all\char34{}\char125{}~(video~32)~-{}\char62{}~align\char95{}gravity~-{}\char62{}}}
\srlrowB{}{del}{\srlminus}{\textcolor{srlell}{~~\srlell{}}}
\end{srllisting}
\par\medskip
\def\srlrim{srlAdopRim}
\begin{srllisting}
\srlsetup{14.0pt}
\srlhead{\srlplus}{\textcolor{srladdmark}{Adopted Workflow}}
\srlsub{procedure}
\srlrowB{1}{add}{\srlplus}{\textcolor{srltxt}{Read~the~queried~view,~target/reference~roles,~task[\char34{}convention\char34{}]~and~whether~options~name}}
\srlrowB{}{add}{}{~~~~\textcolor{srltxt}{directions~or~objects.~Call~ops.reconstruct(\char34{}all\char34{}),~then~ops.align\char95{}gravity(...);~preserve}}
\srlrowB{}{add}{}{~~~~\textcolor{srltxt}{absolute~frame~indices.}}
\srlrowB{2}{add}{\srlplus}{\textcolor{srltxt}{Call~ops.reference\char95{}frame(\char34{}camera\char34{},~recon=...,~frame=...)~for~the~queried~view.~Its~axes~define}}
\srlrowB{}{add}{}{~~~~\textcolor{srltxt}{orientation;~its~origin~is~the~displacement~anchor~only~for~explicitly~camera-{}relative}}
\srlrowB{}{add}{}{~~~~\textcolor{srltxt}{questions.~Otherwise~measure~the~named~reference.}}
\srlrowB{3}{add}{\srlplus}{\textcolor{srltxt}{Call~ops.find\char95{}object~once~on~the~named~view~for~each~view-{}bound~phrase.~For~unbound~phrases~use}}
\srlrowB{}{add}{}{~~~~\textcolor{srltxt}{ops.ground\char95{}per\char95{}view~on~2-{}4~reconstructed~views.~Check~frame\char95{}indices;~show(...)~uncertain}}
\srlrowB{}{add}{}{~~~~\textcolor{srltxt}{masks.~Keep~a~record~of~touched~views~and~do~not~repeat~their~grounding~ladders.}}
\srlrowB{4}{add}{\srlplus}{\textcolor{srltxt}{On~a~bound~refusal,~use~ops.detect~with~ops.category\char95{}word,~then~show(...)~and}}
\srlrowB{}{add}{}{~~~~\textcolor{srltxt}{ops.mark\char95{}then\char95{}judge~to~select~the~described~instance~for~ops.segment(box,~named\char95{}view).}}
\srlrowB{}{add}{}{~~~~\textcolor{srltxt}{Reject~anchor~or~whole-{}image~boxes.~For~an~unbound~refusal,~try~an~untried~reconstructed}}
\srlrowB{}{add}{}{~~~~\textcolor{srltxt}{view.}}
\srlrowB{5}{add}{\srlplus}{\textcolor{srlell}{\srlell{}}}
\srlrowB{6}{add}{\srlplus}{\textcolor{srltxt}{For~object-{}valued~options,~call~ops.option\char95{}to\char95{}position(mask,~recon,~reference\char95{}position=...)~for}}
\srlrowB{}{add}{}{~~~~\textcolor{srltxt}{every~candidate.~Record~each~option\textquotesingle{}s~mask~frame,~position~and~offset~from~the~reference.}}
\srlrowB{}{add}{}{~~~~\textcolor{srltxt}{Camera-{}facing~similarity~or~a~VQA~identification~is~not~a~displacement~measurement.}}
\srlrowB{7}{add}{\srlplus}{\textcolor{srltxt}{Compute~v~=~target\char95{}position~-{}~reference\char95{}position.~Use~v~@~axes.forward~and~v~@~axes.right}}
\srlrowB{}{add}{}{~~~~\textcolor{srltxt}{without~flattening~the~camera~frame.~For~dot\char95{}up~use~the~levelled~v[1]~when~up\char95{}axis~is}}
\srlrowB{}{add}{}{~~~~\textcolor{srltxt}{world\char95{}y,~and~v~@~axes.up~when~it~is~camera\char95{}up.~Keep~full~precision.}}
\srlrowB{8}{add}{\srlplus}{\textcolor{srlell}{\srlell{}}}
\srlrowB{9}{add}{\srlplus}{\textcolor{srltxt}{For~object~options~call~ops.label\char95{}direction~on~each~offset~without~options,~with~dot\char95{}up~and~the}}
\srlrowB{}{add}{}{~~~~\textcolor{srltxt}{task~convention;~match~the~requested~relation.~Before~answer(...),~require~verified}}
\srlrowB{}{add}{}{~~~~\textcolor{srltxt}{identities,~frame,~anchor,~finite~components~and~one~measured~option~match.~Revisit~ties~or}}
\srlrowB{}{add}{}{~~~~\textcolor{srltxt}{inconclusive~results.}}
\srlrowB{10}{add}{\srlplus}{\textcolor{srlell}{\srlell{}}}
\srlsub{conventions}
\srlrowB{1}{add}{\srlplus}{\textcolor{srltxt}{Image~k~means~absolute~frame~k-{}1;~use~frame~0~only~when~no~view~is~specified.}}
\srlrowB{2}{add}{\srlplus}{\textcolor{srltxt}{Camera~orientation~and~displacement~origin~are~separate:~subtract~the~named~reference~centre}}
\srlrowB{}{add}{}{~~~~\textcolor{srltxt}{unless~the~question~explicitly~places~the~observer~at~the~camera.}}
\srlrowB{3--7}{add}{\srlplus}{\textcolor{srlell}{\srlell{}}}
\srlrowB{8}{add}{\srlplus}{\textcolor{srltxt}{Pass~direction~options~with~the~task\textquotesingle{}s~answer\char95{}format.~Match~object-{}name~options~to~their}}
\srlrowB{}{add}{}{~~~~\textcolor{srltxt}{measured~relations;~never~pass~object~names~as~directional~options~or~resolve~a~tie~by}}
\srlrowB{}{add}{}{~~~~\textcolor{srltxt}{option~order.}}
\srlrowB{}{add}{\srlplus}{\textcolor{srlell}{\srlell{}}}
\srlsub{exemplars}
\srlrowB{1}{add}{\srlplus}{\textcolor{srlell}{\srlell{}}}
\end{srllisting}
\caption{\textbf{Workflow before and after revision.} For the schema of multiple views, direction and relative position, and the camera frame, plus signs mark the lines that the revision adds and ellipses mark rows left out.}\label{fig:listing_diff}
\end{minipage}}
\par\noindent\box\cbX\par
\def\srlrim{cbRim}

\medskip
\cbflowstart{one}{}{}
\fpBlock{Question}{\fpPlain{From the viewpoint presented in image 2, what is to the right of the brown Rugby? A. Black sofa B. Brown chair and table C. Glass wall D. Window}}
\fpkern
\cbok
\fpBlock{}{\fpAns{Reference: C $\cdot$ Answer: C \ding{51}}}
\fpkern
\cbok
\fpCard{cbEvo}{Revision}
\nobreak
\fpBlockS{Geometric Feedback}{\fpStrip{cbBandSim}{cbsim}{{\sffamily Camera Frame $\cdot$ Egocentric View $\cdot$ Revision Right-Front $\cdot$ GT Right-Front \ding{51}}\\{\sffamily Camera Frame $\cdot$ Egocentric View $\cdot$ Revision Left-Back $\cdot$ GT Left-Back \ding{51}}\\{\sffamily Camera Frame $\cdot$ Pitched Camera $\cdot$ Revision Above $\cdot$ GT Above \ding{51}}}}
\fpkern
\cbok
\fpCard{srladdmark}{Adopted Workflow}
\fcgap
\nobreak
\fpStep{\ding{172}\enspace }{Build a 3D scene}
\nobreak
\fpCode{Program}{none}{}{\textcolor{cbtxt}{recon\ =\ ops.\textcolor{cbcall}{reconstruct}(\textcolor{cbstr}{\char34{}all\char34{}})}}
\cbok
\fpCode{}{none}{}{\textcolor{cbtxt}{recon\ =\ ops.\textcolor{cbcall}{align\char95{}gravity}(recon)}}
\fcgap
\fpStep{\ding{173}\enspace }{Set the camera's frame}
\nobreak
\fpBlock{Reasoning}{\fpReason{The question asks ``From the viewpoint presented in image 2'', so we use the camera frame of image 2.}}
\fpkern
\nobreak
\fpCode{Program}{cbKeyNew}{}{\textcolor{cbtxt}{ref\char95{}frame\ =\ ops.\textcolor{cbcall}{reference\char95{}frame}(\textcolor{cbstr}{\char34{}camera\char34{}},\ recon,\ frame=\textcolor{cbnum}{1})}}
\cbok
\fpCode{}{none}{}{\textcolor{cbtxt}{forward\ =\ ref\char95{}frame.forward}}
\cbok
\fpCode{}{cbKeyNew}{}{\textcolor{cbtxt}{right\ =\ ref\char95{}frame.right}}
\cbok
\fpCode{}{none}{}{\textcolor{cbtxt}{origin\ =\ ref\char95{}frame.origin}}
\fcgap
\fpStep{\ding{174}\enspace }{Locate the objects}
\nobreak
\fpCode{Program}{none}{}{\textcolor{cbtxt}{rugby\char95{}seg\ =\ ops.\textcolor{cbcall}{find\char95{}object}(InputImages[\textcolor{cbnum}{1}],\ \textcolor{cbstr}{\char34{}brown\ Rugby\char34{}})}}
\cbok
\fpCode{}{none}{}{\textcolor{cbtxt}{rugby\char95{}center\ =\ ops.\textcolor{cbcall}{fuse\char95{}centroid}(rugby\char95{}seg,\ recon)}}
\cbok
\fpCode{}{none}{}{\textcolor{cbtxt}{sofa\char95{}seg\ =\ ops.\textcolor{cbcall}{find\char95{}object}(InputImages[\textcolor{cbnum}{1}],\ \textcolor{cbstr}{\char34{}black\ sofa\char34{}})}}
\cbok
\fpCode{}{none}{}{\textcolor{cbtxt}{c\char95{}sofa\ =\ ops.\textcolor{cbcall}{fuse\char95{}centroid}(sofa\char95{}seg,\ recon)\ \textcolor{fcKw}{if}\ sofa\char95{}seg\ \textcolor{fcKw}{else}\ \textcolor{fcKw}{None}}}
\cbok
\fpCode{}{none}{}{\textcolor{cbtxt}{{\fontfamily{ptm}\selectfont\ldots}}}
\cbok
\fpCode{}{none}{}{\textcolor{cbtxt}{window\char95{}seg\ =\ ops.\textcolor{cbcall}{find\char95{}object}(InputImages[\textcolor{cbnum}{1}],\ \textcolor{cbstr}{\char34{}window\char34{}})}}
\cbok
\fpCode{}{none}{}{\textcolor{cbtxt}{c\char95{}window\ =\ ops.\textcolor{cbcall}{fuse\char95{}centroid}(window\char95{}seg,\ recon)\ \textcolor{fcKw}{if}\ window\char95{}seg\ \textcolor{fcKw}{else}\ \textcolor{fcKw}{None}}}
\nobreak
\fpBlockS{Output}{\fpStrip{cbBandOut}{cbout}{{\ttfamily [find\char95{}object]\ the\ described\ object\ was\ not\ found\ in\ this\ image\ {\fontfamily{ptm}\selectfont\ldots}}}}
\fpkern
\fcgap
\fpStep{\textcolor{srladdmark}{$+$}\,\ding{175}\enspace }{Measure each option's offset}
\nobreak
\fpCode{Program}{none}{}{\textcolor{cbtxt}{candidates\ =\ \char123{}{\fontfamily{ptm}\selectfont\ldots}\char125{}}}
\cbok
\fpCode{}{none}{}{\textcolor{cbtxt}{results\ =\ \char123{}\char125{}}}
\cbok
\fpCode{}{none}{}{\textcolor{cbtxt}{\textcolor{fcKw}{for}\ key,\ center\ \textcolor{fcKw}{in}\ candidates.\textcolor{cbcall}{items}():}}
\cbok
\fpCode{}{none}{}{\textcolor{cbtxt}{\ \ \ \ \textcolor{fcKw}{if}\ center\ \textcolor{fcKw}{is}\ \textcolor{fcKw}{not}\ \textcolor{fcKw}{None}:}}
\cbok
\fpCode{}{none}{}{\textcolor{cbtxt}{\ \ \ \ \ \ \ \ v\ =\ center\ -\ rugby\char95{}center}}
\cbok
\fpCode{}{cbKeyNew}{}{\textcolor{cbtxt}{\ \ \ \ \ \ \ \ dot\char95{}right\ =\ v\ @\ right}}
\cbok
\fpCode{}{none}{}{\textcolor{cbtxt}{\ \ \ \ \ \ \ \ results[key]\ =\ dot\char95{}right}}
\cbok
\fpCode{}{none}{}{\textcolor{cbtxt}{\ \ \ \ \textcolor{fcKw}{else}:}}
\cbok
\fpCode{}{none}{}{\textcolor{cbtxt}{\ \ \ \ \ \ \ \ results[key]\ =\ \textcolor{fcKw}{None}}}
\cbok
\fpCode{}{none}{}{\textcolor{cbtxt}{\textcolor{cbcall}{print}(\textcolor{cbstr}{f\char34{}Projections\ onto\ right\ axis:\ \char123{}results\char125{}\char34{}})}}
\nobreak
\fpBlockS{Output}{\fpStrip{cbBandOut}{cbout}{{\ttfamily Projections\ onto\ right\ axis:\ \char123{}\textquotesingle{}A\textquotesingle{}:\ -0.1551{\fontfamily{ptm}\selectfont\ldots},\ \textquotesingle{}B\textquotesingle{}:\ None,\ \textquotesingle{}C\textquotesingle{}:\ 0.2984{\fontfamily{ptm}\selectfont\ldots},\ \textquotesingle{}D\textquotesingle{}:\ 0.2979{\fontfamily{ptm}\selectfont\ldots}\char125{}}}}
\fpkern
\fcgap
\fpStep{}{Ask a visual question answering tool}
\nobreak
\fpBlock{Reasoning}{\fpReason{Let's use VQA to identify what is to the right of the brown Rugby in image 2.}}
\fpkern
\nobreak
\fpCode{Program}{none}{}{\textcolor{cbtxt}{vqa\char95{}res\ =\ ops.\textcolor{cbcall}{vqa}(InputImages[\textcolor{cbnum}{1}],\ \textcolor{cbstr}{\char34{}In\ this\ image,\ what\ is\ to\ the\ right\ of\ the\ brown}}}
\nobreak
\fpCode{}{none}{}{\textcolor{cbtxt}{\ \ \ \ \textcolor{cbstr}{Rugby?\ {\fontfamily{ptm}\selectfont\ldots}\char34{}})}}
\cbok
\fpCode{}{none}{}{\textcolor{cbtxt}{vqa\char95{}right\ =\ ops.\textcolor{cbcall}{vqa}(InputImages[\textcolor{cbnum}{1}],\ \textcolor{cbstr}{\char34{}What\ is\ the\ object\ or\ feature\ on\ the\ far\ right}}}
\nobreak
\fpCode{}{none}{}{\textcolor{cbtxt}{\ \ \ \ \textcolor{cbstr}{side\ of\ this\ image?\char34{}})}}
\nobreak
\fpBlockS{Output}{\fpStrip{cbBandOut}{cbout}{{\ttfamily VQA\ result:\ To\ the\ right\ of\ the\ brown\ rugby\ ball,\ in\ the\ background,\ is\ a\ black}\\{\ttfamily \ \ \ \ sofa.}\\{\ttfamily VQA\ right:\ The\ object\ on\ the\ far\ right\ side\ of\ the\ image\ is\ a\ light-colored\ wall.}}}
\fpkern
\fcgap
\fpStep{}{Check the masks}
\nobreak
\fpBlock{Reasoning}{\fpReason{Let's visualize the masks for the candidates to see what is actually on the right of the rugby in Image 2.}}
\fpkern
\nobreak
\fpCode{Program}{none}{}{\textcolor{cbtxt}{\textcolor{cbcall}{show}(InputImages[\textcolor{cbnum}{1}],\ glass\char95{}wall\char95{}seg,\ label=\textcolor{cbstr}{\char34{}Glass\ Wall\ in\ Image\ 2\char34{}})}}
\cbok
\fpCode{}{none}{}{\textcolor{cbtxt}{\textcolor{cbcall}{show}(InputImages[\textcolor{cbnum}{1}],\ window\char95{}seg,\ label=\textcolor{cbstr}{\char34{}Window\ in\ Image\ 2\char34{}})}}
\fcgap
\fpStep{}{Ask a visual question answering tool again}
\nobreak
\fpBlock{Reasoning}{\fpReason{I will use VQA to distinguish between ``Glass wall'' and ``Window'' on the right side of Image 2.}}
\fpkern
\nobreak
\fpCode{Program}{none}{}{\textcolor{cbtxt}{vqa\char95{}right\char95{}detail\ =\ ops.\textcolor{cbcall}{vqa}(InputImages[\textcolor{cbnum}{1}],\ \textcolor{cbstr}{\char34{}On\ the\ right\ side\ of\ the\ image,\ there\ is}}}
\nobreak
\fpCode{}{none}{}{\textcolor{cbtxt}{\ \ \ \ \textcolor{cbstr}{a\ light-colored\ vertical\ surface.\ {\fontfamily{ptm}\selectfont\ldots}\char34{}})}}
\nobreak
\fpBlockS{Output}{\fpStrip{cbBandOut}{cbout}{{\ttfamily VQA\ right\ detail:\ Based\ on\ the\ image,\ the\ light-colored\ vertical\ surface\ on\ the}\\{\ttfamily \ \ \ \ right\ is\ a\ regular\ wall.}}}
\fpkern
\fcgap
\fpStep{}{Locate the objects again}
\nobreak
\fpBlock{Reasoning}{\fpReason{To distinguish between the glass wall and the window, let's segment them in the views where they are clearly visible.}}
\fpkern
\nobreak
\fpCode{Program}{none}{}{\textcolor{cbtxt}{window\char95{}seg\char95{}img1\ =\ ops.\textcolor{cbcall}{find\char95{}object}(InputImages[\textcolor{cbnum}{0}],\ \textcolor{cbstr}{\char34{}window\char34{}})}}
\cbok
\fpCode{}{none}{}{\textcolor{cbtxt}{c\char95{}window\char95{}world\ =\ ops.\textcolor{cbcall}{fuse\char95{}centroid}(window\char95{}seg\char95{}img1,\ recon)\ \textcolor{fcKw}{if}\ window\char95{}seg\char95{}img1\ \textcolor{fcKw}{else}}}
\nobreak
\fpCode{}{none}{}{\textcolor{cbtxt}{\ \ \ \ \textcolor{fcKw}{None}}}
\cbok
\fpCode{}{none}{}{\textcolor{cbtxt}{glass\char95{}wall\char95{}seg\char95{}img3\ =\ ops.\textcolor{cbcall}{find\char95{}object}(InputImages[\textcolor{cbnum}{2}],\ \textcolor{cbstr}{\char34{}glass\ wall\char34{}})}}
\nobreak
\fpCode{}{none}{}{\textcolor{cbtxt}{c\char95{}glass\char95{}wall\char95{}world\ =\ ops.\textcolor{cbcall}{fuse\char95{}centroid}(glass\char95{}wall\char95{}seg\char95{}img3,\ recon)\ \textcolor{fcKw}{if}}}
\nobreak
\fpCode{}{none}{}{\textcolor{cbtxt}{\ \ \ \ glass\char95{}wall\char95{}seg\char95{}img3\ \textcolor{fcKw}{else}\ \textcolor{fcKw}{None}}}
\fcgap
\fpStep{}{Measure each option's offset again}
\nobreak
\fpCode{Program}{none}{}{\textcolor{cbtxt}{results\char95{}world\ =\ \char123{}\char125{}}}
\cbok
\fpCode{}{none}{}{\textcolor{cbtxt}{\textcolor{fcKw}{if}\ c\char95{}window\char95{}world\ \textcolor{fcKw}{is}\ \textcolor{fcKw}{not}\ \textcolor{fcKw}{None}:}}
\cbok
\fpCode{}{none}{}{\textcolor{cbtxt}{\ \ \ \ v\char95{}win\ =\ c\char95{}window\char95{}world\ -\ rugby\char95{}center}}
\cbok
\fpCode{}{cbKeyNew}{}{\textcolor{cbtxt}{\ \ \ \ results\char95{}world[\textcolor{cbstr}{\char34{}D\char34{}}]\ =\ v\char95{}win\ @\ right}}
\cbok
\fpCode{}{none}{}{\textcolor{cbtxt}{\textcolor{fcKw}{if}\ c\char95{}glass\char95{}wall\char95{}world\ \textcolor{fcKw}{is}\ \textcolor{fcKw}{not}\ \textcolor{fcKw}{None}:}}
\cbok
\fpCode{}{none}{}{\textcolor{cbtxt}{\ \ \ \ v\char95{}glass\ =\ c\char95{}glass\char95{}wall\char95{}world\ -\ rugby\char95{}center}}
\cbok
\fpCode{}{cbKeyNew}{}{\textcolor{cbtxt}{\ \ \ \ results\char95{}world[\textcolor{cbstr}{\char34{}C\char34{}}]\ =\ v\char95{}glass\ @\ right}}
\cbok
\fpCode{}{none}{}{\textcolor{cbtxt}{\textcolor{cbcall}{print}(\textcolor{cbstr}{f\char34{}World\ projections\ onto\ Image\ 2\ right\ axis:\ \char123{}results\char95{}world\char125{}\char34{}})}}
\nobreak
\fpBlockS{Output}{\fpStrip{cbBandOut}{cbout}{{\ttfamily World\ projections\ onto\ Image\ 2\ right\ axis:\ \char123{}\textquotesingle{}D\textquotesingle{}:\ -1.3277{\fontfamily{ptm}\selectfont\ldots},\ \textquotesingle{}C\textquotesingle{}:\ 1.3646{\fontfamily{ptm}\selectfont\ldots}\char125{}}}}
\fpkern
\fcgap
\fpStep{}{Answer}
\nobreak
\fpBlock{Reasoning}{\fpReason{Based on the measurements from the 3D reconstruction and the reference frame of image 2: \ldots{}}}
\fpkern
\nobreak
\fpCode{Program}{none}{}{\textcolor{cbtxt}{\textcolor{cbcall}{answer}(\textcolor{cbstr}{\textquotesingle{}C.\ Glass\ wall\textquotesingle{}})}}
\fcgap
\fpBlock{}{\fpAns{Answer: C \ding{51}}}
\fpkern
\cbflowstop

\medskip

\cbneed{409pt}\subsection{Step Removal and Step Replacement}
\label{sec:case_remove_replace}
\cbfigure{\includegraphics[width=\linewidth]{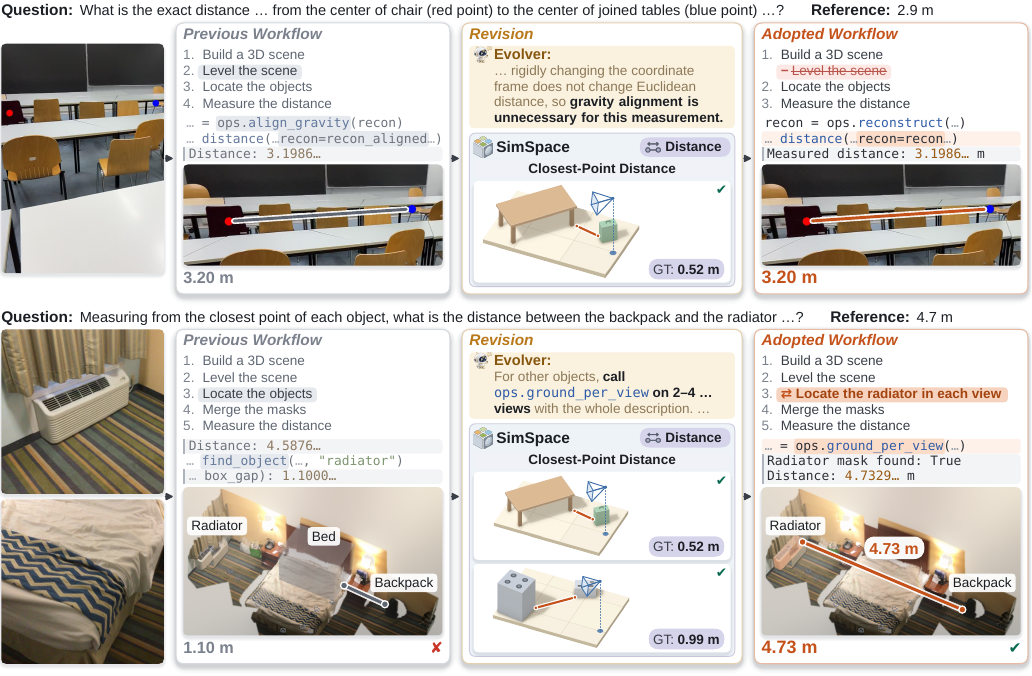}}{\textbf{Step removal and step replacement in distance workflows.} \emph{Top:} On SPAR-Bench, the revision removes the step that levels the scene and keeps the same distance with one tool call fewer. \emph{Bottom:} On SPBench, the revision has the solver locate the radiator in each view, so it measures the distance to the radiator and answers correctly.}{fig:case_F2b_remove_replace}
{\renewcommand{\fcgap}{\vskip 5.45pt}
\cbflowstart{one}{}{}
\fpCard{cbPrev}{Previous Workflow $\cdot$ SPAR-Bench}
\fcgap
\nobreak
\fpStep{\ding{172}\enspace }{Build a 3D scene}
\nobreak
\fpCode{Program}{none}{}{\textcolor{cbtxt}{recon\ =\ ops.\textcolor{cbcall}{reconstruct}([InputImages[\textcolor{cbnum}{0}]])}}
\cbok
\fpStep{\ding{173}\enspace }{Level the scene}
\nobreak
\fpCode{Program}{cbKeyOld}{}{\textcolor{cbtxt}{recon\char95{}aligned\ =\ ops.\textcolor{cbcall}{align\char95{}gravity}(recon)}}
\cbok
\fpCode{}{none}{}{\textcolor{cbtxt}{{\fontfamily{ptm}\selectfont\ldots}}}
\cbok
\fpStep{\ding{175}\enspace }{Measure the distance}
\nobreak
\fpCode{Program}{none}{}{\textcolor{cbtxt}{dist\ =\ ops.\textcolor{cbcall}{distance}(chair\char95{}seg,\ tables\char95{}seg,\ recon=recon\char95{}aligned,\ anchor=\textcolor{cbstr}{\textquotesingle{}centroid\textquotesingle{}})}}
\nobreak
\fpBlockS{Output}{\fpStrip{cbBandOut}{cbout}{{\ttfamily Distance:\ 3.198666849124976}}}
\fpkern
\cbok
\fpBlock{}{\fpAns{Answer: 3.20}}
\fpkern
\fcgap
\fpCard{cbEvo}{Evolver $\cdot$ Revision}
\nobreak
\fpBlockS{Evolver}{\fpEvo{\ldots{} rigidly changing the coordinate frame does not change Euclidean distance, so gravity alignment is unnecessary for this measurement.}}
\fpkern
\nobreak
\fpBlockS{Geometric Feedback}{\fpStrip{cbBandSim}{cbsim}{{\sffamily Distance $\cdot$ Closest-Point Distance $\cdot$ Revision 0.52 m $\cdot$ GT 0.52 m \ding{51}}}}
\fpkern
\fcgap
\fpCard{srladdmark}{Adopted Workflow}
\fcgap
\nobreak
\fpStep{\ding{172}\enspace }{Build a 3D scene}
\nobreak
\fpCode{Program}{none}{}{\textcolor{cbtxt}{recon\ =\ ops.\textcolor{cbcall}{reconstruct}([InputImages[\textcolor{cbnum}{0}]])}}
\fcgap
\fpStep{\ding{173}\enspace }{Locate the objects}
\nobreak
\fpCode{Program}{none}{}{\textcolor{cbtxt}{target\char95{}mask\ =\ ops.\textcolor{cbcall}{find\char95{}object}(InputImages[\textcolor{cbnum}{0}],\ \textcolor{cbstr}{\char34{}the\ chair\ marked\ with\ the\ red\ point\char34{}})}}
\cbok
\fpCode{}{none}{}{\textcolor{cbtxt}{ref\char95{}mask\ =\ ops.\textcolor{cbcall}{find\char95{}object}(InputImages[\textcolor{cbnum}{0}],\ \textcolor{cbstr}{\char34{}the\ joined\ tables\ marked\ with\ the\ blue}}}
\nobreak
\fpCode{}{none}{}{\textcolor{cbtxt}{\ \ \ \ \textcolor{cbstr}{point\char34{}})}}
\fcgap
\fpStep{\ding{174}\enspace }{Measure the distance}
\nobreak
\fpCode{Program}{cbKeyNew}{}{\textcolor{cbtxt}{dist\ =\ ops.\textcolor{cbcall}{distance}(target\char95{}mask,\ ref\char95{}mask,\ recon=recon,\ anchor=\textcolor{cbstr}{\textquotesingle{}centroid\textquotesingle{}})}}
\nobreak
\fpBlockS{Output}{\fpStrip{cbBandOut}{cbout}{{\ttfamily Measured\ distance:\ 3.198666849124976\ m}}}
\fpkern
\cbok
\fpBlock{}{\fpAns{Answer: 3.20}}
\fpkern
\fcgap
\fpCard{cbPrev}{Previous Workflow $\cdot$ SPBench}
\fcgap
\nobreak
\fpStep{\ding{176}\enspace }{Measure the distance}
\nobreak
\fpCode{Program}{none}{}{\textcolor{cbtxt}{dist\ =\ ops.\textcolor{cbcall}{distance}(backpack\char95{}fused,\ radiator\char95{}fused,\ recon=recon,\ anchor=\textcolor{cbstr}{\textquotesingle{}nearest\textquotesingle{}})}}
\nobreak
\fpBlockS{Output}{\fpStrip{cbBandOut}{cbout}{{\ttfamily Distance:\ 4.587689969409737}}}
\fpkern
\fcgap
\fpStep{\ding{174}\enspace }{Locate the objects}
\nobreak
\fpBlock{Reasoning}{\fpReason{The distance 4.58m seems far too large for a hotel room.}}
\fpkern
\nobreak
\fpCode{Program}{cbKeyOld}{}{\textcolor{cbtxt}{radiator\char95{}f1\ =\ ops.\textcolor{cbcall}{find\char95{}object}(InputImages[\textcolor{cbnum}{1}],\ \textcolor{cbstr}{\char34{}radiator\char34{}})}}
\cbok
\fpCode{}{none}{}{\textcolor{cbtxt}{{\fontfamily{ptm}\selectfont\ldots}}}
\cbok
\fpStep{\ding{175}\enspace }{Merge the masks}
\nobreak
\fpCode{Program}{none}{}{\textcolor{cbtxt}{rad\char95{}fused\char95{}01\ =\ ops.\textcolor{cbcall}{fuse\char95{}masks}([radiator\char95{}f0,\ radiator\char95{}f1],\ recon=recon)}}
\cbok
\fpCode{}{none}{}{\textcolor{cbtxt}{{\fontfamily{ptm}\selectfont\ldots}}}
\cbok
\fpStep{}{Measure the distance again}
\nobreak
\fpCode{Program}{none}{}{\textcolor{cbtxt}{dist\char95{}final\ =\ ops.\textcolor{cbcall}{distance}(bp\char95{}fused\char95{}01,\ rad\char95{}fused\char95{}01,\ recon=recon,\ anchor=\textcolor{cbstr}{\textquotesingle{}nearest\textquotesingle{}},}}
\nobreak
\fpCode{}{none}{}{\textcolor{cbtxt}{\ \ \ \ method=\textcolor{cbstr}{\textquotesingle{}box\char95{}gap\textquotesingle{}})}}
\nobreak
\fpBlockS{Output}{\fpStrip{cbBandOut}{cbout}{{\ttfamily Distance\ (fused\ 0,1,\ box\char95{}gap):\ 1.1000271753139372}}}
\fpkern
\cbok
\fpBlock{}{\fpAns{Answer: 1.10 \ding{55}}}
\fpkern
\fcgap
\fpCard{cbEvo}{Evolver $\cdot$ Revision}
\nobreak
\fpBlockS{Evolver}{\fpEvo{For other objects, call ops.ground\_per\_view on 2–4 \ldots{} views with the whole description. \ldots{}}}
\fpkern
\nobreak
\fpBlockS{Geometric Feedback}{\fpStrip{cbBandSim}{cbsim}{{\sffamily Distance $\cdot$ Closest-Point Distance $\cdot$ Revision 0.52 m $\cdot$ GT 0.52 m \ding{51}}\\{\sffamily Distance $\cdot$ Closest-Point Distance $\cdot$ Revision 0.99 m $\cdot$ GT 0.99 m \ding{51}}}}
\fpkern
\fcgap
\fpCard{srladdmark}{Adopted Workflow}
\fcgap
\nobreak
\fpStep{\ding{172}\enspace }{Build a 3D scene}
\nobreak
\fpCode{Program}{none}{}{\textcolor{cbtxt}{recon\ =\ ops.\textcolor{cbcall}{reconstruct}(frames)}}
\cbok
\fpStep{\ding{173}\enspace }{Level the scene}
\nobreak
\fpCode{Program}{none}{}{\textcolor{cbtxt}{recon\char95{}levelled\ =\ ops.\textcolor{cbcall}{align\char95{}gravity}(recon)}}
\fcgap
\fpStep{\textcolor{srladdmark}{$\rightleftarrows$}\,\ding{174}\enspace }{Locate the radiator in each view}
\nobreak
\fpCode{Program}{none}{}{\textcolor{cbtxt}{backpack\char95{}mask\ =\ ops.\textcolor{cbcall}{find\char95{}object}(InputImages[\textcolor{cbnum}{0}],\ \textcolor{cbstr}{\char34{}the\ backpack\char34{}})}}
\cbok
\fpCode{}{none}{}{\textcolor{cbtxt}{{\fontfamily{ptm}\selectfont\ldots}}}
\cbok
\fpCode{}{cbKeyNew}{}{\textcolor{cbtxt}{radiator\char95{}per\char95{}view\ =\ ops.\textcolor{cbcall}{ground\char95{}per\char95{}view}(radiator\char95{}views,\ \textcolor{cbstr}{\char34{}the\ radiator\char34{}},\ recon=recon)}}
\cbok
\fpStep{\ding{175}\enspace }{Merge the masks}
\nobreak
\fpCode{Program}{none}{}{\textcolor{cbtxt}{radiator\char95{}mask\ =\ ops.\textcolor{cbcall}{fuse\char95{}masks}(radiator\char95{}per\char95{}view.per\char95{}view,\ recon=recon,}}
\nobreak
\fpCode{}{none}{}{\textcolor{cbtxt}{\ \ \ \ pick=\textcolor{cbstr}{\textquotesingle{}surface\textquotesingle{}})}}
\nobreak
\fpBlockS{Output}{\fpStrip{cbBandOut}{cbout}{{\ttfamily Radiator\ mask\ found:\ True}}}
\fpkern
\fcgap
\fpStep{\ding{176}\enspace }{Measure the distance}
\nobreak
\fpCode{Program}{none}{}{\textcolor{cbtxt}{dist\ =\ ops.\textcolor{cbcall}{distance}(backpack\char95{}mask,\ radiator\char95{}mask,\ recon=recon,\ anchor=\textcolor{cbstr}{\textquotesingle{}nearest\textquotesingle{}},}}
\nobreak
\fpCode{}{none}{}{\textcolor{cbtxt}{\ \ \ \ method=\textcolor{cbstr}{\textquotesingle{}box\char95{}gap\textquotesingle{}})}}
\cbok
\fpCode{}{none}{}{\textcolor{cbtxt}{{\fontfamily{ptm}\selectfont\ldots}}}
\cbok
\fpCode{}{none}{}{\textcolor{cbtxt}{\textcolor{cbcall}{answer}(dist)}}
\nobreak
\fpBlockS{Output}{\fpStrip{cbBandOut}{cbout}{{\ttfamily Distance:\ 4.732911774675099\ m}}}
\fpkern
\cbok
\fpBlock{}{\fpAns{Answer: 4.73 \ding{51}}}
\fpkern
\cbflowstop
}
\medskip

\cbneed{408pt}\subsection{Residual Error Analysis}
\label{sec:case_errors}
\cbfigure{\includegraphics[width=\linewidth]{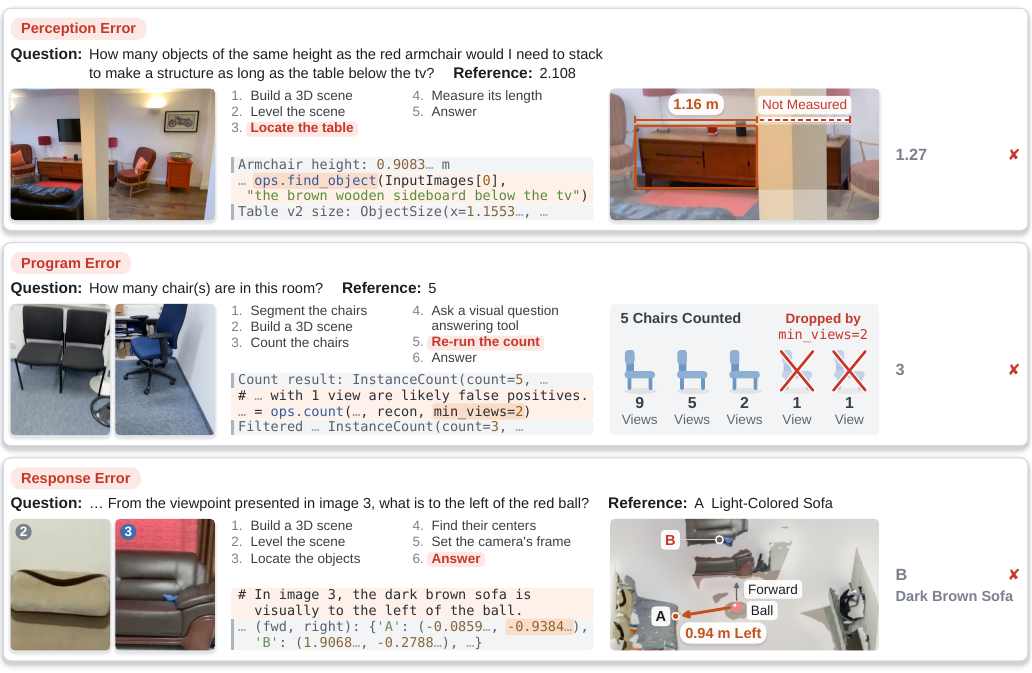}}{\textbf{Residual error analysis.} The remaining errors arise when the located table stops at a pillar (Perception Error, Omni3D-Bench), when a recount drops instances seen in one view (Program Error, VSI-U), and when the answer departs from the measured offsets (Response Error, MindCube).}{fig:case_F2c_failure}
\renewcommand{\fcgap}{\vskip 3pt}
\cbflowstart{one}{}{}
\fpCard{cbFail}{Perception Error $\cdot$ Omni3D-Bench}
\fcgap
\nobreak
\fpStep{\ding{172}\enspace }{Build a 3D scene}
\nobreak
\fpCode{Program}{none}{}{\textcolor{cbtxt}{recon\ =\ ops.\textcolor{cbcall}{reconstruct}(ops.\textcolor{cbcall}{frames}(\textcolor{cbnum}{1}))}}
\cbok
\fpStep{\ding{173}\enspace }{Level the scene}
\nobreak
\fpCode{Program}{none}{}{\textcolor{cbtxt}{g\ =\ ops.\textcolor{cbcall}{align\char95{}gravity}(recon)}}
\fcgap
\fpStep{\ding{174}\enspace }{Locate the table}
\nobreak
\fpBlock{Reasoning}{\fpReason{The ``table below the tv'' is the sideboard.}}
\fpkern
\nobreak
\fpCode{Program}{none}{}{\textcolor{cbtxt}{armchair\char95{}seg\ =\ ops.\textcolor{cbcall}{find\char95{}object}(InputImages[\textcolor{cbnum}{0}],\ \textcolor{cbstr}{\char34{}the\ red\ armchair\char34{}})}}
\cbok
\fpCode{}{none}{}{\textcolor{cbtxt}{table\char95{}seg\ =\ ops.\textcolor{cbcall}{find\char95{}object}(InputImages[\textcolor{cbnum}{0}],\ \textcolor{cbstr}{\char34{}the\ table\ below\ the\ tv\char34{}})}}
\cbok
\fpCode{}{none}{}{\textcolor{cbtxt}{{\fontfamily{ptm}\selectfont\ldots}}}
\cbok
\fpStep{\ding{175}\enspace }{Measure its length}
\nobreak
\fpCode{Program}{none}{}{\textcolor{cbtxt}{armchair\char95{}size\ =\ ops.\textcolor{cbcall}{extent}(armchair\char95{}seg,\ recon=recon,\ axis=\textcolor{cbstr}{\char34{}bbox\char34{}},\ clean=\textcolor{fcKw}{True})}}
\cbok
\fpCode{}{none}{}{\textcolor{cbtxt}{{\fontfamily{ptm}\selectfont\ldots}}}
\cbok
\fpCode{}{none}{}{\textcolor{cbtxt}{table\char95{}size\ =\ ops.\textcolor{cbcall}{extent}(table\char95{}seg,\ recon=recon,\ axis=\textcolor{cbstr}{\char34{}bbox\char34{}},\ clean=\textcolor{fcKw}{True})}}
\nobreak
\fpBlockS{Output}{\fpStrip{cbBandOut}{cbout}{{\ttfamily Armchair\ height:\ 0.9083086990101353\ m}\\{\ttfamily Table\ length:\ 0.6539028050284937\ m}}}
\fpkern
\fcgap
\fpStep{}{Locate the table again}
\nobreak
\fpBlock{Reasoning}{\fpReason{Let's try a more specific prompt for the table to ensure we get the whole object}}
\fpkern
\nobreak
\fpCode{Program}{cbTagFail}{}{\textcolor{cbtxt}{table\char95{}seg\char95{}v2\ =\ ops.\textcolor{cbcall}{find\char95{}object}(InputImages[\textcolor{cbnum}{0}],\ \textcolor{cbstr}{\char34{}the\ brown\ wooden\ sideboard\ below\ the}}}
\nobreak
\fpCode{}{cbTagFail}{}{\textcolor{cbtxt}{\ \ \ \ \textcolor{cbstr}{tv\char34{}})}}
\cbok
\fpCode{}{none}{}{\textcolor{cbtxt}{{\fontfamily{ptm}\selectfont\ldots}}}
\cbok
\fpStep{}{Measure its length again}
\nobreak
\fpCode{Program}{none}{}{\textcolor{cbtxt}{\textcolor{fcKw}{if}\ table\char95{}seg\char95{}v2:}}
\cbok
\fpCode{}{none}{}{\textcolor{cbtxt}{\ \ \ \ table\char95{}size\char95{}v2\ =\ ops.\textcolor{cbcall}{extent}(table\char95{}seg\char95{}v2,\ recon=recon,\ axis=\textcolor{cbstr}{\char34{}bbox\char34{}},\ clean=\textcolor{fcKw}{True})}}
\nobreak
\fpBlockS{Output}{\fpStrip{cbBandOut}{cbout}{{\ttfamily [extent]\ the\ object\ is\ shown\ on\ one\ view\ (frame\ 0)\ of\ the\ reconstruction:\ measured}\\{\ttfamily \ \ \ \ there\ with\ min\char95{}views=1\ (the\ near\ faces\ only;\ the\ far\ side\ is\ not\ seen),\ {\fontfamily{ptm}\selectfont\ldots}}\\{\ttfamily Table\ v2\ size:\ ObjectSize(x=1.15531109570111,\ {\fontfamily{ptm}\selectfont\ldots}}}}
\fpkern
\fcgap
\fpStep{\ding{176}\enspace }{Answer}
\nobreak
\fpCode{Program}{none}{}{\textcolor{cbtxt}{\textcolor{cbcall}{answer}(\textcolor{cbnum}{1.27})}}
\cbok
\fpBlock{}{\fpAns{Answer: 1.27 \ding{55}}}
\fpkern
\fcgap
\fpCard{cbFail}{Program Error $\cdot$ VSI-U}
\fcgap
\nobreak
\fpStep{\ding{172}\enspace }{Segment the chairs}
\nobreak
\fpCode{Program}{none}{}{\textcolor{cbtxt}{\textcolor{fcKw}{for}\ img\ \textcolor{fcKw}{in}\ frames:}}
\cbok
\fpCode{}{none}{}{\textcolor{cbtxt}{\ \ \ \ try:}}
\cbok
\fpCode{}{none}{}{\textcolor{cbtxt}{\ \ \ \ \ \ \ \ mask\ =\ ops.\textcolor{cbcall}{segment}(\textcolor{cbstr}{\char34{}chair\char34{}},\ img)}}
\cbok
\fpCode{}{none}{}{\textcolor{cbtxt}{{\fontfamily{ptm}\selectfont\ldots}}}
\cbok
\fpStep{\ding{173}\enspace }{Build a 3D scene}
\nobreak
\fpCode{Program}{none}{}{\textcolor{cbtxt}{recon\ =\ ops.\textcolor{cbcall}{reconstruct}(frames)}}
\cbok
\fpCode{}{none}{}{\textcolor{cbtxt}{{\fontfamily{ptm}\selectfont\ldots}}}
\cbok
\fpStep{\ding{174}\enspace }{Count the chairs}
\nobreak
\fpCode{Program}{none}{}{\textcolor{cbtxt}{count\char95{}result\ =\ ops.\textcolor{cbcall}{count}(per\char95{}view\char95{}masks,\ recon)}}
\nobreak
\fpBlockS{Output}{\fpStrip{cbBandOut}{cbout}{{\ttfamily Count\ result:\ InstanceCount(count=5,\ n\char95{}clusters=5,\ n\char95{}single\char95{}view=2,}\\{\ttfamily \ \ \ \ views\char95{}per\char95{}cluster=(9,\ 5,\ 2,\ 1,\ 1),\ {\fontfamily{ptm}\selectfont\ldots}}}}
\fpkern
\fcgap
\fpStep{\ding{175}\enspace }{Ask a visual question answering tool}
\nobreak
\fpCode{Program}{none}{}{\textcolor{cbtxt}{res\ =\ ops.\textcolor{cbcall}{vqa}(img,\ \textcolor{cbstr}{\char34{}How\ many\ chairs\ are\ in\ this\ room?\ {\fontfamily{ptm}\selectfont\ldots}\char34{}})}}
\cbok
\fpCode{}{none}{}{\textcolor{cbtxt}{{\fontfamily{ptm}\selectfont\ldots}}}
\cbok
\fpStep{\ding{176}\enspace }{Re-run the count}
\nobreak
\fpBlock{Reasoning}{\fpReason{count\_result.count was 5, but views\_per\_cluster was (9, 5, 2, 1, 1). The ones with 1 view are likely false positives.}}
\fpkern
\nobreak
\fpCode{Program}{cbTagFail}{}{\textcolor{cbtxt}{\textcolor{cbtxt}{\char35{}\ The\ ones\ with\ 1\ view\ are\ likely\ false\ positives.}}}
\cbok
\fpCode{}{none}{}{\textcolor{cbtxt}{{\fontfamily{ptm}\selectfont\ldots}}}
\cbok
\fpCode{}{cbTagFail}{}{\textcolor{cbtxt}{count\char95{}result\char95{}filtered\ =\ ops.\textcolor{cbcall}{count}(per\char95{}view\char95{}masks,\ recon,\ min\char95{}views=\textcolor{cbnum}{2})}}
\nobreak
\fpBlockS{Output}{\fpStrip{cbBandOut}{cbout}{{\ttfamily Filtered\ count\ result:\ InstanceCount(count=3,\ n\char95{}clusters=5,\ n\char95{}single\char95{}view=2,}\\{\ttfamily \ \ \ \ views\char95{}per\char95{}cluster=(9,\ 5,\ 2,\ 1,\ 1),\ {\fontfamily{ptm}\selectfont\ldots}}}}
\fpkern
\fcgap
\fpStep{\ding{177}\enspace }{Answer}
\nobreak
\fpCode{Program}{none}{}{\textcolor{cbtxt}{\textcolor{cbcall}{answer}(\textcolor{cbnum}{3})}}
\cbok
\fpBlock{}{\fpAns{Answer: 3 \ding{55}}}
\fpkern
\fcgap
\fpCard{cbFail}{Response Error $\cdot$ MindCube}
\fcgap
\nobreak
\fpStep{\ding{172}\enspace }{Build a 3D scene}
\nobreak
\fpCode{Program}{none}{}{\textcolor{cbtxt}{recon\ =\ ops.\textcolor{cbcall}{reconstruct}(\textcolor{cbstr}{\char34{}all\char34{}})}}
\cbok
\fpStep{\ding{173}\enspace }{Level the scene}
\nobreak
\fpCode{Program}{none}{}{\textcolor{cbtxt}{recon\ =\ ops.\textcolor{cbcall}{align\char95{}gravity}(recon)}}
\fcgap
\fpStep{\ding{174}\enspace }{Locate the objects}
\nobreak
\fpCode{Program}{none}{}{\textcolor{cbtxt}{ball\char95{}seg\ =\ ops.\textcolor{cbcall}{find\char95{}object}(ref\char95{}view,\ \textcolor{cbstr}{\char34{}red\ ball\char34{}})}}
\cbok
\fpStep{\ding{175}\enspace }{Find their centers}
\nobreak
\fpCode{Program}{none}{}{\textcolor{cbtxt}{ball\char95{}center\ =\ ops.\textcolor{cbcall}{fuse\char95{}centroid}(ball\char95{}seg,\ recon)}}
\cbok
\fpCode{}{none}{}{\textcolor{cbtxt}{{\fontfamily{ptm}\selectfont\ldots}}}
\nobreak
\fpBlockS{Output}{\fpStrip{cbBandOut}{cbout}{{\ttfamily Ball\ center:\ [\ 0.18530918\ \ 0.65957648\ -0.43921537]}}}
\fpkern
\cbok
\fpStep{}{Locate the objects again}
\nobreak
\fpCode{Program}{none}{}{\textcolor{cbtxt}{sofa\char95{}light\char95{}seg\ =\ ops.\textcolor{cbcall}{find\char95{}object}(InputImages[\textcolor{cbnum}{1}],\ \textcolor{cbstr}{\char34{}light-colored\ sofa\char34{}})}}
\cbok
\fpCode{}{none}{}{\textcolor{cbtxt}{{\fontfamily{ptm}\selectfont\ldots}}}
\cbok
\fpCode{}{none}{}{\textcolor{cbtxt}{sofa\char95{}dark\char95{}seg\ =\ ops.\textcolor{cbcall}{find\char95{}object}(ref\char95{}view,\ \textcolor{cbstr}{\char34{}dark\ brown\ sofa\char34{}})}}
\fcgap
\fpStep{\ding{176}\enspace }{Set the camera's frame}
\nobreak
\fpCode{Program}{none}{}{\textcolor{cbtxt}{axes\ =\ ops.\textcolor{cbcall}{reference\char95{}frame}(\textcolor{cbstr}{\char34{}camera\char34{}},\ recon,\ frame=ref\char95{}frame\char95{}idx)}}
\cbok
\fpCode{}{none}{}{\textcolor{cbtxt}{{\fontfamily{ptm}\selectfont\ldots}}}
\cbok
\fpCode{}{none}{}{\textcolor{cbtxt}{\textcolor{fcKw}{for}\ key,\ pos\ \textcolor{fcKw}{in}\ candidates.\textcolor{cbcall}{items}():}}
\cbok
\fpCode{}{none}{}{\textcolor{cbtxt}{\ \ \ \ \textcolor{fcKw}{if}\ pos\ \textcolor{fcKw}{is}\ \textcolor{fcKw}{not}\ \textcolor{fcKw}{None}:}}
\cbok
\fpCode{}{none}{}{\textcolor{cbtxt}{\ \ \ \ \ \ \ \ v\ =\ pos\ -\ ball\char95{}center}}
\cbok
\fpCode{}{none}{}{\textcolor{cbtxt}{\ \ \ \ \ \ \ \ dot\char95{}right\ =\ np.\textcolor{cbcall}{dot}(v,\ right\char95{}axis)}}
\nobreak
\fpBlockS{Output}{\fpStrip{cbBandOut}{cbout}{{\ttfamily Results\ (fwd,\ right):\ \char123{}\textquotesingle{}A\textquotesingle{}:\ (-0.08590803075146676,\ -0.9384649782965947),\ \textquotesingle{}B\textquotesingle{}:}\\{\ttfamily \ \ \ \ (1.9068357817832364,\ -0.2788576569074178),\ {\fontfamily{ptm}\selectfont\ldots}}}}
\fpkern
\fcgap
\fpStep{\ding{177}\enspace }{Answer}
\nobreak
\fpBlock{Reasoning}{\fpReason{Determine which one is most 'left' (most negative dot\_right)}}
\fpkern
\nobreak
\fpCode{Program}{cbTagFail}{}{\textcolor{cbtxt}{\textcolor{cbtxt}{\char35{}\ In\ image\ 3,\ the\ dark\ brown\ sofa\ is\ visually\ to\ the\ left\ of\ the\ ball.}}}
\cbok
\fpCode{}{none}{}{\textcolor{cbtxt}{\textcolor{cbcall}{answer}(\textcolor{cbstr}{\textquotesingle{}B\textquotesingle{}})}}
\cbok
\fpBlock{}{\fpAns{Answer: B  Dark Brown Sofa \ding{55}}}
\fpkern
\cbflowstop

\medskip

\phantomsection
\label{sec:appendix_runs}
\label{sec:run_F2c_failure}
\noindent The box below presents the complete code of the Perception Error case.

\smallskip
\cbflowstart{one}{}{}
\fpBlock{Question}{\fpPlain{How many objects of the same height as the red armchair would I need to stack to make a structure as long as the table below the tv?}}
\fpkern
\cbok
\fpBlock{}{\fpAns{Reference: 2.108 $\cdot$ Answer: 1.27 \ding{55}}}
\fpkern
\fcgap
\fpStep{\ding{172}\enspace }{Build a 3D scene}
\nobreak
\fpCode{Program}{none}{}{\textcolor{cbtxt}{recon\ =\ ops.\textcolor{cbcall}{reconstruct}(ops.\textcolor{cbcall}{frames}(\textcolor{cbnum}{1}))}}
\fcgap
\fpStep{\ding{173}\enspace }{Level the scene}
\nobreak
\fpBlock{Reasoning}{\fpReason{\ldots{} aligning it to gravity to ensure accurate height and length measurements.}}
\fpkern
\nobreak
\fpCode{Program}{none}{}{\textcolor{cbtxt}{g\ =\ ops.\textcolor{cbcall}{align\char95{}gravity}(recon)}}
\cbok
\fpCode{}{none}{}{\textcolor{cbtxt}{recon\ =\ g.recon}}
\fcgap
\fpStep{\ding{174}\enspace }{Locate the table}
\nobreak
\fpBlock{Reasoning}{\fpReason{The ``table below the tv'' is the sideboard.}}
\fpkern
\nobreak
\fpCode{Program}{none}{}{\textcolor{cbtxt}{armchair\char95{}seg\ =\ ops.\textcolor{cbcall}{find\char95{}object}(InputImages[\textcolor{cbnum}{0}],\ \textcolor{cbstr}{\char34{}the\ red\ armchair\char34{}})}}
\cbok
\fpCode{}{none}{}{\textcolor{cbtxt}{table\char95{}seg\ =\ ops.\textcolor{cbcall}{find\char95{}object}(InputImages[\textcolor{cbnum}{0}],\ \textcolor{cbstr}{\char34{}the\ table\ below\ the\ tv\char34{}})}}
\cbok
\fpCode{}{none}{}{\textcolor{cbtxt}{\textcolor{fcKw}{if}\ armchair\char95{}seg\ \textcolor{fcKw}{is}\ \textcolor{fcKw}{None}:}}
\cbok
\fpCode{}{none}{}{\textcolor{cbtxt}{{\fontfamily{ptm}\selectfont\ldots}}}
\fcgap
\fpStep{\ding{175}\enspace }{Measure its length}
\nobreak
\fpCode{Program}{none}{}{\textcolor{cbtxt}{armchair\char95{}size\ =\ ops.\textcolor{cbcall}{extent}(armchair\char95{}seg,\ recon=recon,\ axis=\textcolor{cbstr}{\char34{}bbox\char34{}},\ clean=\textcolor{fcKw}{True})}}
\cbok
\fpCode{}{none}{}{\textcolor{cbtxt}{armchair\char95{}height\ =\ armchair\char95{}size.height}}
\cbok
\fpCode{}{none}{}{\textcolor{cbtxt}{table\char95{}size\ =\ ops.\textcolor{cbcall}{extent}(table\char95{}seg,\ recon=recon,\ axis=\textcolor{cbstr}{\char34{}bbox\char34{}},\ clean=\textcolor{fcKw}{True})}}
\cbok
\fpCode{}{none}{}{\textcolor{cbtxt}{table\char95{}length\ =\ table\char95{}size.longest}}
\cbok
\fpCode{}{none}{}{\textcolor{cbtxt}{\textcolor{cbcall}{print}(\textcolor{cbstr}{f\char34{}Armchair\ height:\ \char123{}armchair\char95{}height\char125{}\ m\char34{}})}}
\cbok
\fpCode{}{none}{}{\textcolor{cbtxt}{\textcolor{cbcall}{print}(\textcolor{cbstr}{f\char34{}Table\ length:\ \char123{}table\char95{}length\char125{}\ m\char34{}})}}
\cbok
\fpCode{}{none}{}{\textcolor{cbtxt}{\textcolor{fcKw}{if}\ armchair\char95{}height\ \char62{}\ \textcolor{cbnum}{0}\ \textcolor{fcKw}{and}\ table\char95{}length\ \char62{}\ \textcolor{cbnum}{0}:}}
\cbok
\fpCode{}{none}{}{\textcolor{cbtxt}{\ \ \ \ ratio\ =\ table\char95{}length\ /\ armchair\char95{}height}}
\cbok
\fpCode{}{none}{}{\textcolor{cbtxt}{\ \ \ \ \textcolor{cbcall}{print}(\textcolor{cbstr}{f\char34{}Ratio:\ \char123{}ratio\char125{}\char34{}})}}
\nobreak
\fpBlockS{Output}{\fpStrip{cbBandOut}{cbout}{{\ttfamily Armchair\ height:\ 0.9083086990101353\ m}\\{\ttfamily Table\ length:\ 0.6539028050284937\ m}\\{\ttfamily Ratio:\ 0.7199125206453596}}}
\fpkern
\fcgap
\fpStep{}{Locate the table again}
\nobreak
\fpBlock{Reasoning}{\fpReason{The \`{}table\_size.longest\`{} is 0.654m. This seems too small.}}
\fpkern
\nobreak
\fpCode{Program}{none}{}{\textcolor{cbtxt}{\textcolor{cbcall}{show}(InputImages[\textcolor{cbnum}{0}],\ armchair\char95{}seg,\ label=\textcolor{cbstr}{\char34{}armchair\char34{}})}}
\cbok
\fpCode{}{none}{}{\textcolor{cbtxt}{\textcolor{cbcall}{show}(InputImages[\textcolor{cbnum}{0}],\ table\char95{}seg,\ label=\textcolor{cbstr}{\char34{}table\char34{}})}}
\cbok
\fpCode{}{cbTagFail}{}{\textcolor{cbtxt}{table\char95{}seg\char95{}v2\ =\ ops.\textcolor{cbcall}{find\char95{}object}(InputImages[\textcolor{cbnum}{0}],\ \textcolor{cbstr}{\char34{}the\ brown\ wooden\ sideboard\ below\ the}}}
\nobreak
\fpCode{}{cbTagFail}{}{\textcolor{cbtxt}{\ \ \ \ \textcolor{cbstr}{tv\char34{}})}}
\cbok
\fpCode{}{none}{}{\textcolor{cbtxt}{\textcolor{cbcall}{show}(InputImages[\textcolor{cbnum}{0}],\ table\char95{}seg\char95{}v2,\ label=\textcolor{cbstr}{\char34{}table\char95{}v2\char34{}})}}
\fcgap
\fpStep{}{Measure its length again}
\nobreak
\fpCode{Program}{none}{}{\textcolor{cbtxt}{\textcolor{fcKw}{if}\ table\char95{}seg\char95{}v2:}}
\cbok
\fpCode{}{none}{}{\textcolor{cbtxt}{\ \ \ \ table\char95{}size\char95{}v2\ =\ ops.\textcolor{cbcall}{extent}(table\char95{}seg\char95{}v2,\ recon=recon,\ axis=\textcolor{cbstr}{\char34{}bbox\char34{}},\ clean=\textcolor{fcKw}{True})}}
\cbok
\fpCode{}{none}{}{\textcolor{cbtxt}{\ \ \ \ \textcolor{cbcall}{print}(\textcolor{cbstr}{f\char34{}Table\ v2\ size:\ \char123{}table\char95{}size\char95{}v2\char125{}\char34{}})}}
\nobreak
\fpBlockS{Output}{\fpStrip{cbBandOut}{cbout}{{\ttfamily Table\ v2\ size:\ ObjectSize(x=1.15531109570111,\ {\fontfamily{ptm}\selectfont\ldots},\ longest=1.15531109570111,}\\{\ttfamily \ \ \ \ height=0.40217026557622615,\ {\fontfamily{ptm}\selectfont\ldots}}}}
\fpkern
\fcgap
\fpStep{\ding{176}\enspace }{Answer}
\nobreak
\fpBlock{Reasoning}{\fpReason{we divide the table's length by the armchair's height: 1.155 / 0.908 $\approx$ 1.27.}}
\fpkern
\nobreak
\fpCode{Program}{none}{}{\textcolor{cbtxt}{\textcolor{cbcall}{answer}(\textcolor{cbnum}{1.27})}}
\fcgap
\fpBlock{}{\fpAns{Answer: 1.27 \ding{55}}}
\fpkern
\cbflowstop

\medskip

\cbneed{391pt}\subsection{Comparison with Spatial Agents}
\label{sec:case_comparison}
\cbfigure{\includegraphics[width=\linewidth]{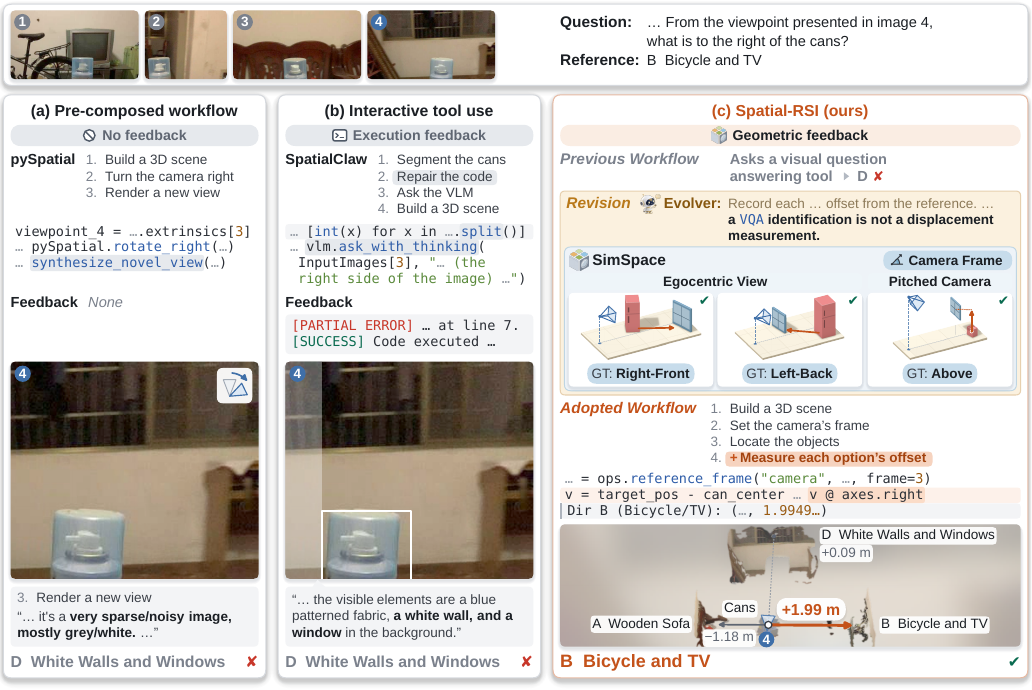}}{\textbf{Comparison with spatial agents.} Following the paradigms in \cref{fig:teaser}, pySpatial answers from a rendered view and \mbox{SpatialClaw} asks a VLM about image 4. On the same MindCube query, \SRSI uses a workflow revised with geometric feedback to measure each option's offset in the camera frame of image 4 and answers correctly.}{fig:case_F3_three_methods}
\medskip

\clearpage
\endgroup

{
    \setstretch{1.0}
    \renewcommand{\bibfont}{\fontsize{9}{10.45}\selectfont}
    \setlength{\multicolsep}{0pt}
    \begin{multicols}{2}
    \raggedcolumns

    \end{multicols}
}

\end{document}